\documentclass[10pt,twocolumn,letterpaper]{article}

\usepackage[pagenumbers]{cvpr}

\usepackage{booktabs}
\usepackage{graphicx}
\graphicspath{{figures/}}

\usepackage{colortbl}
\definecolor{abovebg}{HTML}{E3EEF9}
\definecolor{belowbg}{HTML}{FAE5E7}
\definecolor{muted}{HTML}{4A5262}
\newcommand{\groupline}{\arrayrulecolor{black!14}\midrule[0.25pt]\arrayrulecolor{black}}

\definecolor{cvprblue}{rgb}{0.21,0.49,0.74}
\usepackage[pagebackref,breaklinks,colorlinks,allcolors=cvprblue]{hyperref}

\title{Do Vision-Language Models Already Know When They Need More Pixels?}

\author{Guanren Zhou \qquad Xiaolei Chu \qquad Ziqi Wang \qquad Khalid M. Mosalam\\
University of California, Berkeley\\
{\tt\small \{guanren\string_zhou, xiaoleichu, ziqiwang, mosalam\}@berkeley.edu}
}

\begin{document}
\maketitle
\begin{abstract}
Adaptive resolution methods aim to reduce the inference cost of vision-language models (VLMs) by processing at high resolution only when more details are needed. This decision rests on signals available at low resolution, such as the model's confidence or hidden states, an external router's prediction, or a policy's request. However, we argue that such signals may only flag low-resolution answers that are likely wrong, not predict which of them more pixels would fix. Because only wrong answers can improve, a method that merely detects errors can appear to know when more pixels help. To study this, we introduce an evaluation that separates error detection from fixability prediction, comparing each method with random resolution mixing at equal average cost. On four text-rich benchmarks, we also test whether fixes need finer native pixels by upsampling the low-resolution image to the high-resolution token budget. Across four VLMs and ten benchmarks, confidence identifies wrong free-form answers well, but predicts only weakly which ones higher resolution fixes. Hidden-state probes and gates improve this ranking modestly, yet along with external routers and policy requests, they offer little transferable gain over confidence at equal cost. The upsampled image recovers most high-resolution fixes without adding native pixel detail, yet low-resolution confidence ranks those upsampled fixes just as weakly. The gains of escalating uncertain answers appear mostly where error rates are low enough, and can come from detecting errors alone without knowing when more pixels help.
\end{abstract}
\section{Introduction}
\label{sec:intro}

\begin{figure}[t]
  \centering
  \includegraphics[width=\columnwidth]{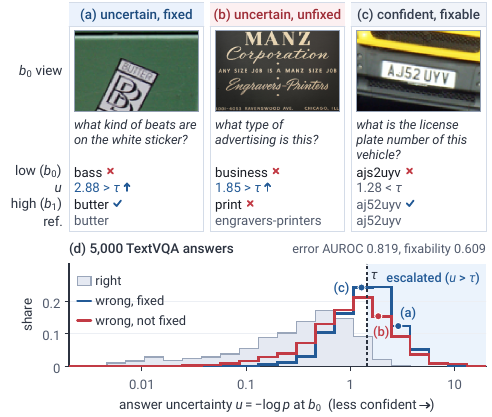}
  \caption{\textbf{Low-resolution answer confidence flags wrong answers far better than which ones higher resolution will fix.} (a)--(c) Qwen3.5-9B examples on TextVQA at low (\(b_0\)) and high (\(b_1\)) resolution, scored by uncertainty \(u = -\log p\) (higher \(u\) means lower confidence). Escalating low-confidence answers (\(u > \tau\)) fixes (a) but not (b), and misses the confident error in (c) (\(u < \tau\)). (d) Across all 5,000 validation questions, \(u\) separates wrong from right answers (error AUROC 0.819), whereas fixed and unfixed wrong answers largely overlap (fixability AUROC 0.609).}
  \label{fig:teaser}
\end{figure}

Processing images at high resolution improves vision-language models (VLMs) on fine-grained queries, but sharply increases visual token count and inference cost. In practice, low-resolution inputs already suffice for many questions \cite{visionthink2025,cares2026}. On TextVQA \cite{textvqa2019}, raising resolution improves the score on only 13\% to 23\% of questions across the four VLMs we evaluate. To reduce this cost, adaptive resolution methods allocate extra pixels selectively, using an external router before generation \cite{cares2026,tcrr2026}, confidence or hidden-state gates \cite{qzoom2026,uizoomer2026}, or reinforcement learning (RL) policies that request sharper views while answering \cite{visionthink2025,adaptvision2025}. All of these approaches assume that low-resolution cues can reveal when extra pixels will improve the answer.

Testing this assumption faces a confound between two questions: whether a low-resolution answer is wrong, and whether higher resolution will repair it. Right answers already receive full credit, so any gain from escalation comes from low-resolution mistakes. Among those mistakes, higher resolution fixes some uncertain answers (\cref{fig:teaser}a), leaves others wrong (\cref{fig:teaser}b), and repairs confident errors left unescalated (\cref{fig:teaser}c). Filtering out right answers therefore concentrates extra tokens on errors and mimics selective pixel allocation, even when fixed and unfixed errors largely overlap (\cref{fig:teaser}d). Seeing whether a signal truly anticipates resolution gains thus requires disentangling \emph{error detection} from \emph{fixability prediction}, and comparing against a baseline that randomly mixes fixed resolutions at equal average visual token cost \cite{routerbench2024}.

Across four open-weight VLMs and ten benchmarks (six free-form and four multiple-choice), we start with the simplest low-resolution cue a VLM produces, the confidence of its generated answer from token probabilities. On all six free-form benchmarks, answer confidence identifies wrong answers reliably (0.76 to 0.88 AUROC), but predicts which of them higher resolution fixes far more weakly (0.43 to 0.63 AUROC, where 0.5 is chance).

Even without predicting fixability, re-running low-confidence answers at higher resolution in a training-free \emph{confidence cascade} \cite{chow1970,wisdomcommittees2022} can still beat this equal-cost random baseline when low-resolution errors are rare. An idealized error detector that escalates only wrong answers shows why, since it scores at least as well as uniform high resolution while paying for a second pass only on errors. Such a detector beats this baseline whenever the low-resolution error rate stays below the share of visual tokens saved at low resolution, a sufficient \emph{break-even} condition (50\% when higher resolution doubles token cost). Across the five free-form benchmarks in \cref{tab:main}, our cascade clears this baseline where errors sit well below break-even (TextVQA, ChartQA, and DocVQA for all four models), but not where they approach or exceed it (ChartQAPro and three of four InfographicVQA runs). It also fails to beat random mixing on high-resolution multiple-choice benchmarks, where wrong option letters often keep high confidence.

A natural explanation for why low-resolution confidence predicts fixability so weakly is that fixable errors depend on fine visual details missing from the low-resolution image. However, raising resolution changes two factors at once, adding finer native pixel detail while encoding the image into a larger visual token budget. Following Zhao et al.\ \cite{scalingstops2026}, we test whether these fixes actually require finer pixel detail on four text-rich benchmarks by upsampling each low-resolution image to match the higher resolution's visual token budget without adding native detail. Across all four models, this upsampled image alone reproduces 62\% to 90\% of the answers fixed by higher resolution, even though native high-resolution pixels still add further gains on most model-benchmark pairs. Thus, missing native pixel detail alone does not explain this gap between error detection and fixability, as low-resolution confidence ranks these upsampled fixes at only 0.46 to 0.63 AUROC.

Beyond answer confidence, we also test whether richer low-resolution signals can do better at equal cost across external image features, internal hidden states, verbal self-reports, and RL escalation policies. Image-level cues and a CARES-style external router \cite{cares2026} do not clearly rank fixes better than confidence, and once the router's own compute is counted, it falls below the equal-cost random baseline on nearly every tested model-benchmark pair. Predictors on internal hidden states improve fixability ranking modestly, as does a learned zoom gate \cite{qzoom2026} on documents, but neither adds much transferable gain over the confidence cascade at equal cost on free-form benchmarks. Directly asking Qwen3.5-9B whether higher resolution would change its answer yields ``no'' on every tested question. Finally, RL-trained VisionThink \cite{visionthink2025} learns to request a sharper image and answer again from both views, often outperforming a confidence cascade within its own system. Still, replaying its recorded requests on its base model yields little to no gain over the base model's own answer confidence.

Overall, we reframe adaptive resolution evaluation from a pure accuracy-cost trade-off to asking what low-resolution signals measure, making three contributions:
\begin{itemize}
  \item \textbf{Decoupled equal-cost evaluation.} We evaluate adaptive policies against random resolution mixing at equal cost and separate error detection from fixability prediction. Across four VLMs and ten benchmarks, answer confidence reliably flags wrong free-form answers, while only weakly predicting which ones higher resolution fixes.
  \item \textbf{Token-matched upsampling control.} On four text-rich benchmarks, upsampling the low-resolution image to the higher resolution's token budget recovers most high-resolution fixes without new native pixels, yet those fixes remain hard for low-resolution confidence to anticipate.
  \item \textbf{Equal-cost comparison of richer signals.} Across image cues, external routers, hidden-state probes and gates, verbal self-reports, and RL policies, we find little transferable equal-cost gain over a training-free confidence cascade. Equal-cost random mixing and confidence cascades thus serve as essential baselines for adaptive resolution.
\end{itemize}

\section{Related work}
\label{sec:related}

\textbf{Adaptive resolution in VLMs.} Multi-stage VLM methods use a coarse pass or generation states to guide higher-resolution processing, to either reduce inference cost or improve fine-grained perception. Before VLM inference, CARES \cite{cares2026} and TCRR \cite{tcrr2026} run external networks on a low-resolution view to predict the resolution each query needs. From a coarse VLM pass, learned gates read hidden states to trigger zooming in Q-Zoom \cite{qzoom2026} or predict whether cropping helps in GapSight \cite{gapsight2026}. Training-free rules trigger high-resolution views from token-confidence or consistency cues \cite{uizoomer2026,song2025collaborative} or crop attention peaks on every query \cite{vicrop2025}. During generation, RL policies learn either to request the full-resolution image in VisionThink \cite{visionthink2025} or where to crop or zoom in AdaptVision \cite{adaptvision2025}, AwaRes \cite{awares2026}, and DeepEyes \cite{deepeyes2026}. Selective methods assume low-resolution cues reveal when extra pixels help. We test a CARES-style router, Q-Zoom, and VisionThink alongside a confidence cascade at equal cost, separating error detection from fixability.

\textbf{Equal-cost routing and cascades.} Testing whether an adaptive policy genuinely uses input cues requires input-blind baselines at equal cost. In LLM routing, RouterBench \cite{routerbench2024} uses the upper convex hull reached by randomly choosing among fixed models. We construct the analogous equal-cost hull across one VLM's resolution ladder, as even learned high-resolution token selection can trail uniform downsampling at matched token counts \cite{foveated2026}. Our confidence cascade builds on Chow's rule for rejecting low-probability predictions \cite{chow1970,hendrycks2017msp}, used in multi-resolution image classification \cite{wisdomcommittees2022}. Autoregressive cascades for LLMs \cite{frugalgpt2023,gupta2024cascades} and VLMs \cite{sgl2025} defer to a larger model on a score of the first answer, whereas recent work predicts the benefit of extra compute per input \cite{manvi2024,damani2024}. Jitkrittum et al.\ \cite{jitkrittum2023} show that confidence-based deferral is optimal when lower confidence implies a larger expected gain from deferring. Resolution escalation breaks this link because equally uncertain errors fare differently at higher resolution: extra pixels fix some and leave others wrong. Even when this condition fails, our break-even analysis shows when idealized error detection alone beats the equal-cost hull.

\textbf{Visual token budget versus native pixel detail.} A related line of work asks whether resolution gains come from finer native pixels or from encoding the image into more tokens at a larger scale. Even from the same input image, multi-scale encoding strengthens vision backbones without larger encoders \cite{s2scaling2024}, and small resizes alone can flip VLM answers when tiling changes \cite{readingright2026}. To separate native detail from token budget on high-resolution perception benchmarks, Zhao et al.\ \cite{scalingstops2026} downsample images and restore them to the native canvas, finding far smaller gains than from native pixels. Adopting their control on four text-rich benchmarks, we find that at our low-resolution budget, most resolution fixes require no new native pixel detail.

\textbf{Uncertainty and correctness signals.} Self-evaluation and selective prediction ask whether models can tell when their own answers are wrong. Beyond token probabilities, LLMs can be fine-tuned or prompted to estimate correctness \cite{kadavath2022}, hidden-state probes can route multimodal queries to larger models \cite{relope2026}, and selective VLM prediction abstains on likely errors \cite{whitehead2022reliable}. Whereas these works target error detection, we test whether hidden states and verbal self-reports also predict which errors higher resolution fixes.

\section{Diagnostic evaluation framework}
\label{sec:method}

Testing whether a VLM knows when more pixels help requires an equal-cost baseline and metrics that separate error detection from fixability prediction. We define the equal-cost convex hull and cascade margin (\cref{sec:hull}), our confidence cascade and decoupled AUROCs (\cref{sec:cascade}), and our models, benchmarks, and cost protocol (\cref{sec:setup}).

\subsection{Equal-cost convex hull and cascade margin}
\label{sec:hull}

\begin{figure}[t]
  \centering
  \includegraphics[width=\columnwidth]{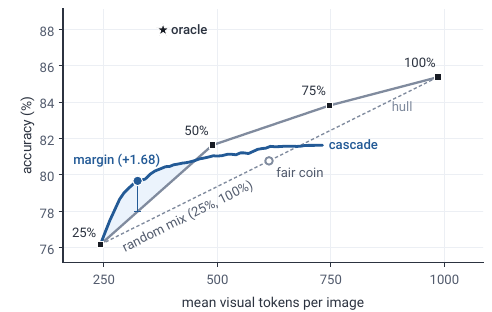}
  \caption{\textbf{Randomly mixing fixed resolutions traces the equal-cost convex hull.} Squares show Qwen2.5-VL-7B on TextVQA val at fixed percentages of native pixels, where randomly choosing between two resolutions reaches every point on the segment between them. The blue curve traces our confidence cascade across thresholds, with the dot marking the calibrated threshold \(\tau\).}
  \label{fig:hull}
\end{figure}

Consider a VLM evaluated across a ladder of fixed resolution budgets \(b_0 < b_1 < \dots < b_{\max}\), specified by pixel caps, tile limits, or native-pixel percentages. Running every question \(x\) at budget \(b\) yields score \(s_b(x)\) and operating point \((c_b, s_b)\) (\cref{fig:hull}), with mean visual token cost \(c_b\) per image and mean score \(s_b\). Sending a random fraction \(\lambda\) of questions directly to \(b_k\) and \(1 - \lambda\) to \(b_j\) (\emph{random mixing}) achieves mean cost \((1 - \lambda) c_{b_j} + \lambda c_{b_k}\) and expected score \((1 - \lambda) s_{b_j} + \lambda s_{b_k}\) without inspecting any input. Taking the envelope over these mixtures defines the upper convex hull \(H(c)\) \cite{routerbench2024}. An adaptive policy with mean cost \(\bar{c}\) and score \(\bar{s}\) beats random mixing only when its \emph{margin} \(M = \bar{s} - H(\bar{c})\) is positive. As a reference, a two-resolution \emph{oracle} picks the better answer between \(b_0\) and \(b_{\max}\) on each question.

Beating \(H(c)\) is demanding for a two-pass cascade because escalated queries pay for both passes, whereas random mixing routes directly to \(b_1\) in one pass. Suppose all images cost \(c_{b_0}\) at \(b_0\) and \(c_{b_1}\) at an adjacent hull vertex \(b_1\). Writing \(g(x) = s_{b_1}(x) - s_{b_0}(x)\) for per-query score change, with population mean \(\Delta = s_{b_1} - s_{b_0}\), escalating a fraction \(r\) of queries with mean gain \(\bar{g}\) yields cost \(\bar{c} = c_{b_0} + r\,c_{b_1}\) and score \(\bar{s} = s_{b_0} + r\, \bar{g}\). While \(\bar{c} \le c_{b_1}\), its margin is
\begin{equation}
  M = r\,(\bar{g} - \kappa \Delta), \qquad \kappa = \frac{c_{b_1}}{c_{b_1} - c_{b_0}},
  \label{eq:margin}
\end{equation}
as derived in \cref{sec:app_tables}. Because escalated queries pay \(c_{b_0} + c_{b_1}\), the overhead factor \(\kappa\) strictly exceeds 1. For example, \(\kappa = 2\) when \(b_1\) doubles token cost, so escalated queries must gain more than \(2\Delta\) on average to beat the hull. Random escalation gives \(\bar{g} = \Delta\) and falls below \(H(c)\), so beating the hull requires routing with \(\bar{g} > \kappa \Delta\).

\subsection{Confidence cascade and decoupled metrics}
\label{sec:cascade}

To score low-resolution answer reliability at no extra cost, we use sequence negative log-likelihood (NLL) \cite{malinin2021,gupta2024cascades}, extending Chow's maximum-probability rule \cite{chow1970,hendrycks2017msp}. For an image-question pair \(x\) at budget \(b\), the VLM greedily decodes an answer \(a = (a_1, \dots, a_T)\) from next-token distributions \(p_t\), giving \emph{answer uncertainty}
\begin{equation}
  u_b(x) = -\sum_{t=1}^{T} \log p_t(a_t \mid x, b, a_{<t}),
  \label{eq:confidence}
\end{equation}
summed over answer tokens without end-of-sequence, so larger \(u_b(x)\) means lower confidence. Summing rather than averaging token NLLs tracks joint answer probability, so confident tokens do not dilute an uncertain one. While longer answers raise \(u_b\), length-normalized, token-level, and beam alternatives offer no consistent ranking or cascade advantage over \(u_b\) (\cref{sec:app_signals}).

Our \emph{confidence cascade} evaluates every question \(x\) at \(b_0\), and if \(u_{b_0}(x) > \tau\), re-evaluates \(x\) at \(b_1\) and returns the \(b_1\) answer at cost \(c_{b_0} + c_{b_1}\) (\cref{fig:teaser}a--c). We select \(b_1\), \(r^\star\), and \(\tau\) once on a calibration set of 3,000 labeled TextVQA training images and freeze them across benchmarks (\cref{tab:main}). Here \(b_1\) is the next calibration-hull vertex above \(b_0\), \(r^\star \in \{0.05, 0.10, \dots, 0.50\}\) is the escalation rate maximizing calibration margin, and \(\tau\) is the \(1 - r^\star\) quantile of calibration \(u_{b_0}\). On TextVQA val, escalating directly to \(b_{\max}\) offers no advantage on Qwen3.5 and hurts efficiency on InternVL3.5-8B, while a second stage past \(b_1\) adds no gain (\cref{sec:app_tables}). Freezing \(\tau\) produces escalation rates ranging from 5.5\% to 74\% across the 20 main pairs, so realized token cost varies across benchmarks.

\textbf{Error detection versus fixability.} We call an answer \emph{wrong} when \(s_{b_0}(x) < 1\) (below full credit, partial credit included) and \emph{fixed} when \(s_{b_1}(x) > s_{b_0}(x)\) (any score gain). \emph{Error AUROC} is the probability that a random wrong \(b_0\) answer has higher \(u_{b_0}\) than a random right one. Among wrong \(b_0\) answers, \emph{fixability AUROC} is the probability that a fixed error has higher \(u_{b_0}\) (or routing score) than an unfixed one, with ties counted as 0.5. Both require reference answers, so they serve only for offline diagnosis instead of live routing.

\subsection{Experimental testbed and cost protocol}
\label{sec:setup}

\begin{table*}[t]
  \caption{\textbf{The confidence cascade beats the equal-cost hull on TextVQA, ChartQA, and DocVQA across all four VLMs, stays level on ChartQAPro, and beats it on InfographicVQA only under the percentage ladder.} Headers list \(b_0 \to b_1\), calibrated rate \(r^\star\), and threshold \(\tau\). Cells show hull margin in points (95\% intervals), shaded blue (bold) above zero and red below (\cref{sec:app_tables}).}
  \label{tab:main}
  \centering\footnotesize
  \begin{tabular}{@{}l@{\hspace{1.7em}}>{\columncolor{white}[2pt][3pt]}r@{\hspace{3pt}}>{\columncolor{white}[0pt][5pt]}l@{\hspace{2.05em}}>{\columncolor{white}[2pt][3pt]}r@{\hspace{3pt}}>{\columncolor{white}[0pt][5pt]}l@{\hspace{2.05em}}>{\columncolor{white}[2pt][3pt]}r@{\hspace{3pt}}>{\columncolor{white}[0pt][5pt]}l@{\hspace{2.05em}}>{\columncolor{white}[2pt][3pt]}r@{\hspace{3pt}}>{\columncolor{white}[0pt][4pt]}l@{\hspace{4pt}}@{}}
\toprule
\textbf{Benchmark} & \multicolumn{2}{c@{\hspace{2.05em}}}{\textbf{Qwen3.5-9B}} & \multicolumn{2}{c@{\hspace{2.05em}}}{\textbf{Qwen3.5-4B}} & \multicolumn{2}{c@{\hspace{2.05em}}}{\textbf{InternVL3.5-8B}} & \multicolumn{2}{c}{\textbf{Qwen2.5-VL-7B}} \\
\cmidrule(r{2.05em}){2-3} \cmidrule(r{2.05em}){4-5} \cmidrule(r{2.05em}){6-7} \cmidrule{8-9}
 & \multicolumn{2}{c@{\hspace{2.05em}}}{\textcolor{muted}{\scriptsize 262,144 $\to$ 524,288 pixels}} & \multicolumn{2}{c@{\hspace{2.05em}}}{\textcolor{muted}{\scriptsize 262,144 $\to$ 524,288 pixels}} & \multicolumn{2}{c@{\hspace{2.05em}}}{\textcolor{muted}{\scriptsize 1 $\to$ 4 tiles}} & \multicolumn{2}{c}{\textcolor{muted}{\scriptsize 25\% $\to$ 50\% of native pixels}}  \\[-1.5pt]
 & \multicolumn{2}{c@{\hspace{2.05em}}}{\textcolor{muted}{\scriptsize ($r^\star\!=0.15$, $\tau\!=1.446$)}} & \multicolumn{2}{c@{\hspace{2.05em}}}{\textcolor{muted}{\scriptsize ($r^\star\!=0.15$, $\tau\!=1.540$)}} & \multicolumn{2}{c@{\hspace{2.05em}}}{\textcolor{muted}{\scriptsize ($r^\star\!=0.30$, $\tau\!=0.574$)}} & \multicolumn{2}{c}{\textcolor{muted}{\scriptsize ($r^\star\!=0.15$, $\tau\!=1.337$)}} \\
\midrule
TextVQA & \cellcolor{abovebg}\textbf{\boldmath $+$1.30} & \cellcolor{abovebg}{\scriptsize [$+$0.73, $+$1.85]} & \cellcolor{abovebg}\textbf{\boldmath $+$1.34} & \cellcolor{abovebg}{\scriptsize [$+$0.73, $+$1.95]} & \cellcolor{abovebg}\textbf{\boldmath $+$3.51} & \cellcolor{abovebg}{\scriptsize [$+$2.81, $+$4.22]} & \cellcolor{abovebg}\textbf{\boldmath $+$1.68} & \cellcolor{abovebg}{\scriptsize [$+$1.21, $+$2.14]} \\
\addlinespace[0.4pt]
ChartQA & \cellcolor{abovebg}\textbf{\boldmath $+$0.53} & \cellcolor{abovebg}{\scriptsize [$+$0.02, $+$1.05]} & \cellcolor{abovebg}\textbf{\boldmath $+$0.59} & \cellcolor{abovebg}{\scriptsize [$+$0.04, $+$1.15]} & \cellcolor{abovebg}\textbf{\boldmath $+$3.28} & \cellcolor{abovebg}{\scriptsize [$+$2.28, $+$4.30]} & \cellcolor{abovebg}\textbf{\boldmath $+$1.26} & \cellcolor{abovebg}{\scriptsize [$+$0.36, $+$2.14]} \\
\addlinespace[0.4pt]
ChartQAPro & $-$0.16 & {\scriptsize [$-$0.92, $+$0.59]} & $-$0.26 & {\scriptsize [$-$1.13, $+$0.57]} & $+$0.08 & {\scriptsize [$-$0.60, $+$0.77]} & $-$0.46 & {\scriptsize [$-$1.26, $+$0.36]} \\
\addlinespace[0.4pt]
DocVQA & \cellcolor{abovebg}\textbf{\boldmath $+$1.44} & \cellcolor{abovebg}{\scriptsize [$+$0.99, $+$1.91]} & \cellcolor{abovebg}\textbf{\boldmath $+$1.77} & \cellcolor{abovebg}{\scriptsize [$+$1.21, $+$2.31]} & \cellcolor{abovebg}\textbf{\boldmath $+$0.80} & \cellcolor{abovebg}{\scriptsize [$+$0.25, $+$1.32]} & \cellcolor{abovebg}\textbf{\boldmath $+$0.24} & \cellcolor{abovebg}{\scriptsize [$+$0.03, $+$0.46]} \\
\addlinespace[0.4pt]
InfographicVQA & \cellcolor{belowbg}$-$1.09 & \cellcolor{belowbg}{\scriptsize [$-$2.11, $-$0.06]} & \cellcolor{belowbg}$-$1.72 & \cellcolor{belowbg}{\scriptsize [$-$2.71, $-$0.74]} & \cellcolor{belowbg}$-$2.54 & \cellcolor{belowbg}{\scriptsize [$-$3.46, $-$1.67]} & \cellcolor{abovebg}\textbf{\boldmath $+$1.76} & \cellcolor{abovebg}{\scriptsize [$+$1.13, $+$2.41]} \\
\bottomrule
\end{tabular}

\end{table*}

\textbf{Models and resolution ladders.} We test four open-weight VLMs from two families (\cref{tab:main}), three on capped ladders and one on a percentage ladder. Qwen3.5-9B and Qwen3.5-4B \cite{qwen35_2026} cap image pixels, while InternVL3.5-8B \cite{internvl35_2025} splits images into \(448 \times 448\) tiles of 256 tokens under a tile cap. Qwen2.5-VL-7B-Instruct \cite{qwen25vl2025} scales images to fixed native-pixel percentages as in VisionThink \cite{visionthink2025}. Because caps bound token cost on large images whereas percentage scaling grows with native size, we report the two separately. All models decode greedily from short-answer prompts, whose wording differs for Qwen2.5-VL-7B (\cref{sec:app_protocol}).

\textbf{Benchmarks.} Our ten benchmarks span six free-form VQA tasks and four multiple-choice suites (\cref{sec:app_protocol}). Five free-form tasks across all four VLMs form our 20 main pairs (\cref{tab:main}): TextVQA \cite{textvqa2019}, ChartQA \cite{chartqa2022}, ChartQAPro \cite{chartqapro2025}, DocVQA \cite{docvqa2021}, and InfographicVQA (InfoVQA) \cite{infographicvqa2022}. To probe boundary conditions on the three capped models (\cref{sec:failures}), we assess free-form ST-VQA \cite{stvqa2019} (23 free-form pairs in total) and diagram multiple-choice AI2D \cite{ai2d2016}, alongside high-resolution multiple-choice V*Bench \cite{vstar2024}, HR-Bench 4K, and HR-Bench 8K \cite{hrbench2025}.

\textbf{Cost accounting and statistical testing.} Cost counts total visual input tokens across passes, so escalated queries pay for both views. This compute proxy omits prompt and generated text tokens, which favors verbose policies such as VisionThink, with wall-clock latency timed separately (\cref{sec:analysis}). Paired score and margin differences carry 95\% confidence intervals from 5,000 cluster-bootstrap draws by image (or document on DocVQA), classifying a policy as \emph{above}, \emph{level with}, or \emph{below} the hull when its margin interval lies above, spans, or lies below zero (\cref{sec:app_tables,sec:app_robust}).

\section{Error detection, fixability, and cascade gains}
\label{sec:results}

Using this framework, we first show on free-form tasks that uncertainty flags wrong answers far better than which errors higher resolution fixes (\cref{sec:split}). We then test when the confidence cascade beats the hull (\cref{tab:main,sec:analysis}) and study failure modes beyond error rate (\cref{sec:failures}).

\subsection{Uncertainty flags errors better than fixability}
\label{sec:split}

\begin{figure}[t]
  \centering
  \includegraphics[width=\columnwidth]{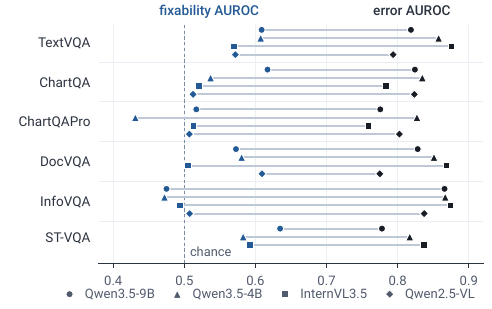}
  \caption{\textbf{Across all 23 free-form pairs, low-resolution uncertainty strongly flags wrong answers but only weakly ranks fixes.} Each row links one pair's fixability AUROC among wrong answers (blue) to its error AUROC across all answers (dark).}
  \label{fig:split}
\end{figure}

We first evaluate \(u_{b_0}\) on all 23 free-form pairs, combining the 20 main pairs with three on ST-VQA (\cref{fig:split,sec:app_mechanism}). On every pair, \(u_{b_0}\) separates wrong from right answers at 0.76--0.88 AUROC, but ranks fixed ahead of unfixed errors at only 0.43--0.63 AUROC, near the 0.5 chance line. All 23 gaps have 95\% intervals above zero, with a smallest gap of 0.14 [0.09, 0.19]. This weak ranking is not an artifact of counting small partial-credit gains on TextVQA and DocVQA, where 24\% to 58\% of wrong \(b_0\) answers carry partial credit. Requiring full repair (\(s_{b_1}(x) = 1\)) or a gain of at least 0.5 keeps fixability AUROC within 0.40 to 0.62, below error AUROC on all 23 pairs.

The same split holds when scaling model size or enabling reasoning (\cref{sec:app_mechanism}). Uncertainty \(u_{b_0}\) stays near chance when ranking Qwen3.5-4B errors improved by Qwen3.5-9B at \(b_0\) across the five main tasks (0.42--0.53 AUROC) or Qwen3.5-9B ChartQAPro errors fixed by reasoning (0.51). A 3\(\times\) larger, newer FP8 model (Qwen3.8-27B-FP8 \cite{qwen38_2026}) on TextVQA and DocVQA likewise raises error AUROC slightly without improving pixel fixability. Across these models and repair modes, \(u_{b_0}\) indicates whether the \(b_0\) answer is wrong, and only weakly whether adding pixels, model size, or reasoning will fix that error.

\subsection{When the confidence cascade beats the hull}
\label{sec:analysis}

\begin{figure}[t]
  \centering
  \includegraphics[width=\columnwidth]{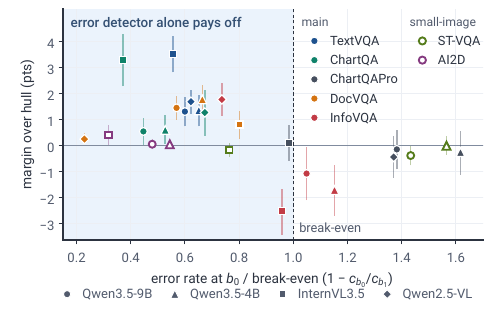}
  \caption{\textbf{Across the 20 main pairs, the confidence cascade beats the hull where the \(b_0\) error rate sits well below break-even.} Hull margin (with 95\% bootstrap intervals) against \(b_0\) error rate \(e\) over break-even \(1 - c_{b_0}/c_{b_1}\) on the main pairs (solid) and small-image ST-VQA and AI2D (open, \cref{sec:failures}).}
  \label{fig:errorrate}
\end{figure}

Even with weak fixability ranking, error detection alone can lift a cascade above the hull when low-resolution errors are rare. Under the cost model of \cref{eq:margin}, suppose an idealized error detector escalates only wrong \(b_0\) answers (fraction \(e\)) and keeps right ones. Wrong answers get \(b_1\)'s score while right answers keep the maximum score of 1, so the detector matches or exceeds uniform \(b_1\) score at mean cost \(c_{b_0} + e\,c_{b_1}\). That cost sits strictly below \(c_{b_1}\) whenever
\begin{equation}
  e < 1 - \frac{c_{b_0}}{c_{b_1}}.
  \label{eq:breakeven}
\end{equation}
The right-hand side is the \emph{break-even error rate}, the share of tokens saved at \(b_0\) over \(b_1\) (50\% when \(b_1\) doubles cost). Below break-even, enough \(b_0\) answers are right to pay for running \(b_0\) on every query. Near or above it, frequent \(b_0\) errors turn the first pass into unrecovered overhead unless the policy targets fixable errors. Thus \cref{eq:breakeven} is sufficient for an idealized error detector to beat the hull, not a guarantee for an imperfect cascade (\cref{sec:app_mechanism}).

Empirically, our 20 main pairs separate near \cref{eq:breakeven} (\cref{tab:main,fig:errorrate,sec:app_tables}). All 13 above-hull pairs lie well left of break-even (ratios 0.23--0.80), spanning all 12 pairs on TextVQA, ChartQA, and DocVQA (+0.24 to +3.51 points) plus Qwen2.5-VL-7B InfographicVQA (+1.76). For example, on Qwen3.5-9B TextVQA, escalating 15.1\% of queries reaches 80.36 accuracy versus 81.74 for uniform \(b_1\) while cutting mean tokens by 35\% (315 vs.\ 488, +1.30 over the hull). Margins peak on InternVL3.5-8B TextVQA (+3.51, 43\% fewer tokens than \(b_1\)) and ChartQA (+3.28), where stepping from 1 to 4 tiles more than quadruples \(b_0\) tokens and widens break-even.

Near or right of break-even (ratios 0.96--1.62, with 53\%--73\% wrong \(b_0\) answers), none of the remaining seven pairs beat the hull. All four ChartQAPro pairs stay level (only 8\%--14\% of errors fixed), and the three capped InfographicVQA pairs fall below ($-$1.09 to $-$2.54 points). By contrast, Qwen2.5-VL-7B has only 36\% wrong \(b_0\) answers at 25\% pixels and beats its hull (+1.76).

Even where it misses the hull, the cascade beats expected random escalation at matched counts on 19 of 20 main pairs (95\% intervals above zero, level on Qwen3.5-9B ChartQAPro). Error detection accounts for that entire advantage (+2.94 points pooled across the 20 pairs versus $-$0.27 from ranking within right and wrong answers, share 1.10 [1.05, 1.16]), yet frequent \(b_0\) errors above break-even outweigh those gains. Across 55 further ordered ladder pairs, an empirical 0.88 break-even cutoff still captures 20 of the 22 above-hull pairs, though nearly half of the pairs below that cutoff miss the hull, sitting level with it or falling below across an intermediate hull vertex (\cref{sec:app_mechanism}).

\textbf{Wall-clock latency.} Token savings become wall-clock speedups once escalations are batched (\cref{sec:app_cost}). Across 2,000 timed questions each on DocVQA and TextVQA at batch size 8, the cascade cuts Qwen3.5-9B's mean time per image by 13\% to 20\% against uniform \(b_1\). In 512-question sweeps, it beats a time-axis hull in point estimates from batch size 4 on TextVQA and 16 on DocVQA, while at batch size 1 it runs slower than uniform \(b_1\).

\textbf{Bootstrap and threshold checks.} Our positive verdicts survive hull re-estimation, and no grid threshold lifts our non-winning pairs above the hull (\cref{sec:app_tables,sec:app_robust}). Re-estimating the hull inside every bootstrap draw preserves all 13 above-hull verdicts, and resampling the calibration set retains 11. Setting thresholds without labels to match each model's calibration rate \(r^\star\) lifts the three capped InfographicVQA pairs to level, but downgrades four others. Even per-benchmark oracle grid rates leave capped InfographicVQA and ChartQAPro level with or below the hull.

\subsection{Failure modes beyond error rate}
\label{sec:failures}

\begin{figure}[t]
  \centering
  \includegraphics[width=\columnwidth]{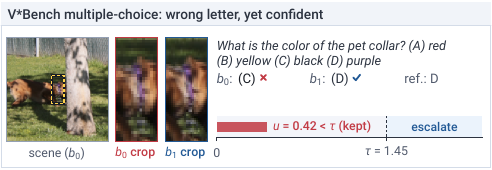}
  \caption{\textbf{Wrong multiple-choice option letters often retain low uncertainty, suppressing escalation.} A Qwen3.5-9B V*Bench query with \(u < \tau\) stays at a wrong \(b_0\) answer that \(b_1\) fixes.}
  \label{fig:examples}
\end{figure}

\textbf{Small images under capped ladders.} Outside the 20 main pairs (\cref{fig:errorrate,sec:app_more}), images below a pixel or tile cap \(b_0\) nearly always get identical visual tokens at \(b_1\), so escalating them reruns the pass at double cost. On five of the six ST-VQA and AI2D pairs, only 43\%--44\% of questions exceed the \(b_0\) cap, and all five sit level with or below the hull ($-$0.40 on Qwen3.5-9B ST-VQA). Only InternVL3.5-8B AI2D exceeds that cap on over half its questions (56\%) and beats the hull (+0.39). An ablation skipping token-unchanged escalations lifts Qwen3.5-9B ST-VQA to level and the other two ST-VQA pairs above the hull.

\textbf{Overconfident letters in multiple choice.} Wrong option letters often keep high probability, leaving \(u_{b_0}\) small and curbing escalation (\cref{fig:examples}). On AI2D (0.74--0.88 error vs.\ 0.62--0.68 fixability AUROC), Qwen3.5's gap narrows and its wrong letters rarely cross \(\tau\). Across the nine V*Bench and HR-Bench 4K/8K pairs (three capped models), \(b_{\max}\) boosts accuracy by 17 to 29 points and puts the oracle 8 to 15 points above the hull (\cref{sec:app_more}). Even with that headroom, escalating to \(b_1\) stays level with the hull and escalating straight to \(b_{\max}\) sits level or below. At calibrated \(\tau\), Qwen3.5 escalates at most 5\% of queries despite 39\% to 51\% wrong \(b_0\) answers, while InternVL3.5-8B escalates 26\% to 33\% but ranks \(b_{\max}\) fixes overall at only 0.57 to 0.66 AUROC. Adjusting \(\tau\) does not help, as sweeping 5\% to 50\% rates never beats the hull.

\section{What higher resolution actually changes}
\label{sec:why}

Weak fixability ranking could stem from missing native detail at \(b_0\) or from answer instability under re-encoding. To test both accounts, we separate token budget from native detail via upsampling (\cref{sec:upsampled}) and measure how resampling alone flips fragile answers (\cref{sec:flips}).

\subsection{Upsampling recovers most text-rich gains}
\label{sec:upsampled}

\begin{figure}[t]
  \centering
  \includegraphics[width=\columnwidth]{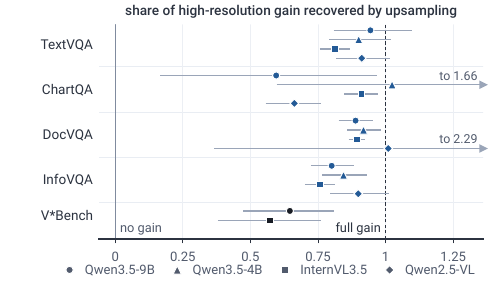}
  \caption{\textbf{Across four text-rich benchmarks, upsampling the \(b_0\) image recovers most \(b_0\)-to-\(b_1\) accuracy gains without new native detail.} Points plot upsampled gain over \(b_0\) divided by \(b_1\)'s gain over \(b_0\) (95\% intervals, V*Bench at \(b_{\max}\)).}
  \label{fig:why}
\end{figure}

One natural explanation is that fixable errors need fine detail absent at \(b_0\), which no \(b_0\) signal can see. Still, going from \(b_0\) to \(b_1\) raises both native pixels and tokens. Following Zhao et al.\ \cite{scalingstops2026}, we separate them by downsampling each image to \(b_0\)'s pixels, upsampling to native size, and running the \(b_1\) processor (\cref{sec:app_pixels}). This \emph{upsampled low-resolution image} matches \(b_1\)'s token count with only \(b_0\)'s native detail while preserving aspect ratio.

Across 16 pairs on TextVQA, ChartQA, DocVQA, and InfographicVQA, upsampled accuracy gain over \(b_0\) reaches 0.60 to 1.02 of \(b_1\)'s gain, clustering near the dashed full-gain line in \cref{fig:why} (ratios above 1 match \(b_1\) within noise). The same overlap holds per question, as the upsampled low-resolution image reaches at least \(b_1\)'s score on 62\% to 90\% of the questions that \(b_1\) improves. Native \(b_1\) detail still adds +0.77 to +6.61 points over the upsampled image on 10 of the 16 pairs (95\% intervals above zero), and native \(b_{\max}\) detail adds +8.90 and +12.57 points on V*Bench. Most \(b_1\) fixes on these four benchmarks therefore require no new native pixels, even though this control varies token count, rendered scale, and patch alignment together without isolating a single factor. Rebuilding InternVL3.5-8B's control directly from its aspect-squashed \(448 \times 448\) \(b_0\) tile matches within 0.42 points on TextVQA, ChartQA, and DocVQA, while distortion on elongated InfographicVQA images lowers the recovered gain share to 0.51 [0.45, 0.57] (47\% of fixes reproduced). Even where upsampling recovers most \(b_1\) gains, \(u_{b_0}\) ranks upsampled fixes as weakly as native \(b_1\) fixes (0.46--0.63 vs.\ 0.47--0.62 AUROC), so missing native detail alone cannot explain weak fixability ranking.

\subsection{Resolution changes also trigger answer flips}
\label{sec:flips}

Not every \(b_1\) gain reflects cleaner visual evidence, as re-encoding an image also flips fragile VLM predictions between right and wrong \cite{readingright2026}. Across the 20 main pairs, \(b_1\) lowers the score on 8 to 67 other answers for every 100 it fixes (\cref{sec:app_pixels}). Even at fixed budget \(b_0\), switching the resampling filter (bicubic vs.\ Lanczos) reproduces 5\% to 25\% of \(b_1\)'s fixes across TextVQA, DocVQA, and InfographicVQA for all four models. Part of what \(b_1\) repairs thus reflects rendering sensitivity at the same pixel budget. Filtering out flips still does not unlock confidence ranking, as \(u_{b_0}\) does not rank the remaining \(b_1\) fixes clearly better than filter flips. Even on fixes strictly stable across four \(b_0\) and three \(b_1\) resampling views on Qwen3.5-9B TextVQA and DocVQA (51\% and 61\% of fixes), \(u_{b_0}\) reaches only 0.61 AUROC. Illustrative flip bounds place the fixability AUROC ceiling across the main pairs at 0.67 to 0.96 under equal flip counts or 0.50 to 0.97 under equal flip rates. That leaves clear headroom above \(u_{b_0}\)'s 0.43 to 0.62 AUROC on most of the 20 main pairs, though little to none under equal flip rates on ChartQAPro.

\section{Limits of richer and learned signals}
\label{sec:learned}

Given that remaining headroom on most pairs, we next test whether richer cues, internal states, or learned policies beat the cascade at equal cost. After setting a 1-point reference bar via simulation (\cref{sec:value}), we evaluate image cues, hidden states, and verbal self-reports (\cref{sec:probes}), followed by RL escalation in VisionThink (\cref{sec:rl}).

\subsection{Reference bar for fixability signals}
\label{sec:value}

\begin{figure}[t]
  \centering
  \includegraphics[width=\columnwidth]{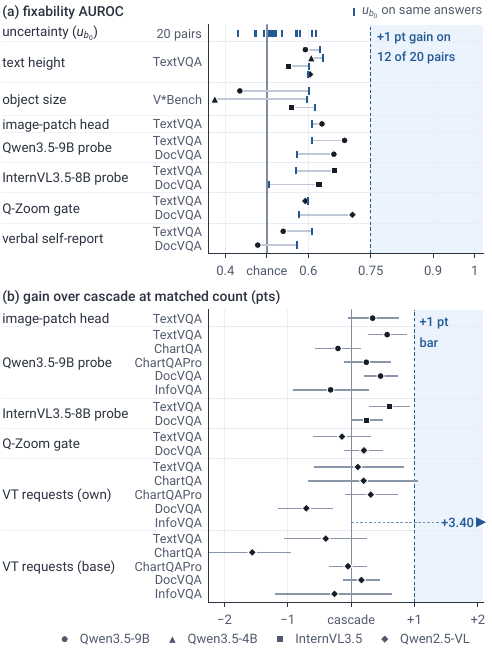}
  \caption{\textbf{Hidden-state signals lift fixability AUROC modestly while other cues do not clearly beat \(u_{b_0}\) (a), and the patch head, fixability probes, and zoom gate in (b) stay under +1 point on free-form tasks.} Fixability probes add small gains on three TextVQA and DocVQA pairs, all-query net-gain ridge clears +1 point only in domain (\cref{sec:probes}), and VisionThink's requests clear +1 point only on its own InfographicVQA runs (95\% intervals).}
  \label{fig:signals}
\end{figure}

A matched-count oracle picking the largest true \(b_1\) gains beats the hull on all 20 main pairs (\cref{sec:app_fixability}). To see what a stronger signal would buy, we run a what-if simulation combining \(u_{b_0}\) with a synthetic binormal fixability score. At 0.75 AUROC, cascade margin rises by at least 1 point on 12 of the 20 pairs (95\% intervals above zero), even under the most conservative of four score shapes (\cref{fig:signals}a, shaded region). We therefore test alternative signals against a reference bar of a +1-point margin gain over the cascade at matched escalation counts (\cref{fig:signals}b, shaded region). Unless noted otherwise, each signal routes between the same frozen \(b_0\) and \(b_1\) passes to isolate routing from generation.

\subsection{Image cues, hidden states, and self-reports}
\label{sec:probes}

\textbf{Image cues and feature routers.} Image cues offer no clear fixability gain over answer uncertainty: in \cref{fig:signals}a, their markers sit near or left of their blue \(u_{b_0}\) ticks. Even using oracle target boxes, neither answer text height on TextVQA nor target object scale on V*Bench ranks fixes clearly better than \(u_{b_0}\). On Qwen3.5-9B TextVQA, we train a cross-attention head on 20,000 examples combining frozen SigLIP2 \cite{siglip2_2025} patch and question features with \(u_{b_0}\) (\cref{sec:app_learned}). It reaches 0.632 fixability AUROC versus 0.609 for \(u_{b_0}\) alone, with no clear cascade gain. A CARES-style router \cite{cares2026} trained on frozen SigLIP2 image-question features and calibration labels ranks fixes below \(u_{b_0}\) across all answers and falls below the hull on 18 of 19 pairs once its encoder compute is charged.

\textbf{Hidden-state probes and regressions.} Internal VLM states can carry more fixability signal than external image cues, as our TextVQA and DocVQA probe markers in \cref{fig:signals}a lie to the right of their blue \(u_{b_0}\) ticks. Linear probes trained on mid-layer hidden states of \(b_0\) errors raise fixability AUROC to 0.687 versus 0.609 on Qwen3.5-9B TextVQA and 0.663 versus 0.570 on InternVL3.5-8B TextVQA (\cref{sec:app_learned}). Paired with \(u_{b_0}\) during live decoding to avoid escalating right answers, these probes add +0.46 to +0.60 margin points over the cascade on three TextVQA and DocVQA pairs at matched counts and sit level on four others (\cref{fig:signals}b). Freezing their thresholds on the calibration set instead (as in \cref{tab:main}) gains at most +0.60 points and loses over 1 point on two pairs. To test whether fitting the probe only on errors and pairing it with \(u_{b_0}\) caps those gains, we also fit a ridge regression directly to signed gain \(s_{b_1}(x) - s_{b_0}(x)\) across all 20,000 TextVQA training items. At matched counts, net-gain ridge beats the cascade on all four TextVQA and DocVQA pairs (+0.45 to +1.12). Its point estimate clears our +1-point bar in domain on Qwen3.5-9B TextVQA (+1.12 [+0.69, +1.58], or +1.13 at equal visual tokens) while staying under +1 point on the other six pairs. Under frozen calibration thresholds, however, escalation-rate drift erases both out-of-domain DocVQA gains, leaving gains over the cascade only on TextVQA (+1.09 and +0.83).

\textbf{Learned zoom gate.} Even without charging gate or proposal compute, Q-Zoom's \cite{qzoom2026} released gate on Qwen2.5-VL-7B stays within 1 point of answer uncertainty \(u\) on TextVQA and DocVQA at its designed rate (\cref{fig:signals}b). It raises fixability AUROC only on DocVQA, which belongs to Q-Zoom's training mix along with TextVQA.

\textbf{Verbalized self-reports.} Prompting Qwen3.5-9B after its \(b_0\) answer to judge whether a higher-resolution image would change its answer yields ``no'' on all 10,349 TextVQA and DocVQA questions (\cref{sec:app_learned}). Its ``yes'' log-odds also rank fixes below \(u_{b_0}\) (\cref{fig:signals}a). Across this prompt and three second-turn variants (blurriness, A/B action, and 1--5 rating), continuous scores rank fixes below \(u_{b_0}\) on seven of eight prompt-task pairs (level on one).

\subsection{VisionThink's RL requests do not transfer}
\label{sec:rl}

End-to-end RL systems such as VisionThink \cite{visionthink2025} jointly adapt weights, reasoning, and multi-turn answering, coupling pixel requests with generation (\cref{sec:visionthink}).

\textbf{Gains on VisionThink's own weights.} On its own weights, VisionThink's two-pass protocol beats a calibrated cascade by 1.35 to 3.85 official points across four benchmarks, with leads holding at matched counts on TextVQA and InfographicVQA. Because it both chooses escalations and re-answers from both images, we separate the two post hoc by replaying its recorded requests between fixed low- and high-resolution runs, where denied low-resolution tool calls receive an error turn. Comparing routed and two-pass runs attributes most of TextVQA's official lead to two-image re-answering, whereas InfographicVQA's lead comes from image selection. Against \(u\) on those fixed runs at matched counts, VisionThink's requests add +3.40 [+2.09, +4.71] margin points on InfographicVQA (+2.90 [+1.64, +4.15] at equal visual tokens) and stay within 1 point on the other four tasks (\cref{fig:signals}b).

\textbf{No transfer to the base model.} Evaluated against its Qwen2.5-VL-7B base hull, VisionThink's sentence-style answers depress official benchmark scores, whereas format-tolerant scoring narrows those deficits. Under both scorings, replaying VisionThink's recorded requests on the base model's passes at matched rates or equal visual tokens adds at most +0.16 official margin points over \(u_{b_0}\) (+0.30 format-tolerant) and trails on ChartQA (\cref{fig:signals}b). VisionThink's learned pixel requests therefore do not transfer to its base model as a standalone signal of when more pixels help.

\section{Limitations}
\label{sec:limitations}

Our main evaluation covers four open-weight VLMs from two model families across ten benchmarks under greedy short-answer decoding, adding Qwen3.8-27B-FP8, Q-Zoom, and VisionThink in targeted comparisons. Cluster-bootstrap intervals reflect image or document sampling within each benchmark instead of variation across model families, training seeds, or prompt templates. Because pairs also share models, thresholds, and images, their verdicts are correlated, with 10 of the 13 above-hull margins remaining significant under a 20-pair Holm correction (\cref{sec:app_robust}).

Freezing a single TextVQA-calibrated threshold \(\tau\) avoids per-benchmark tuning, though it produces escalation rates from 5.5\% to 74\% across the 20 main pairs. Under Qwen3.5-9B's reasoning mode on ChartQAPro, this calibration rule escalates only 1.5\% of questions because longer calibration answers inflate summed NLL (\cref{sec:app_reasoning}). In our external policy comparisons, VisionThink's released training data \cite{visionthink2025} do not name their source benchmarks and may overlap our evaluation splits, while Q-Zoom's training mix \cite{qzoom2026} includes four of our main benchmarks (\cref{sec:app_learned}). Net-gain probes trained across broader benchmark mixes, richer prompting or reasoning-based self-evaluation, spectral image statistics, and routing distributions beyond our binormal simulation also remain open.

\section{Conclusion}
\label{sec:conclusion}

Across four VLMs and ten benchmarks, low-resolution confidence identifies wrong free-form answers well, but only weakly predicts which ones higher resolution fixes. Where tested, it also struggles to rank fixes from a larger model or reasoning. Still, because only wrong answers can gain, error detection alone can let a training-free cascade beat the equal-cost hull on free-form tasks well below break-even, such as TextVQA, ChartQA, and DocVQA.

Missing native detail alone cannot explain this gap on four text-rich benchmarks, where upsampling the low-resolution image recovers most high-resolution gains without new native pixels and confidence ranks those upsampled fixes just as weakly. Changing the resampling filter at fixed low resolution also reproduces part of what higher resolution fixes. Oracle scale cues, verbal self-reports, and compute-charged feature routers do not clearly beat confidence, while hidden-state probes raise fixability ranking modestly. On free-form tasks, fixability probes, a patch head, and a zoom gate stay within 1 point of the cascade at matched counts, whereas all-query net-gain ridge clears +1 point only on in-domain Qwen3.5-9B TextVQA and loses out-of-domain gains under frozen thresholds. VisionThink's RL requests likewise clear +1 point only on its InfographicVQA runs without transferring to its base model.

In our study, equal-cost routing gains can come from flagging uncertain low-resolution mistakes below break-even, while low-resolution signals show only weakly when more pixels help. Adaptive resolution evaluations should thus pair equal-cost hulls with confidence cascades and separate fixability from error detection to test when routing goes beyond catching low-resolution errors.

\section*{LLM Usage Statement}
\label{sec:llm_usage}

We used Claude in interactive sessions for brainstorming, literature review, and experiment design. Coding agents (Claude Code and Gemini in Antigravity) implemented the codebase and statistical analyses, including figure and table scripts, and Qwen3.5-9B generated the paraphrased TextVQA questions in \cref{sec:app_reasoning}. Claude and Gemini also wrote a first draft, which we rewrote and refined with their assistance. OpenAI GPT, Gemini, and Claude reviewed and verified the manuscript. We directed and reviewed all of this work and take full responsibility for the paper.
{
    \small
    \bibliographystyle{ieeenat_fullname}
    \bibliography{main}
}

\newif\ifsuppl
\suppltrue
\ifsuppl
\clearpage
\appendix
\crefalias{section}{appendix}
\crefalias{subsection}{appendix}
\clearpage
\maketitlesupplementary

\subsection*{Contents}
{\small\noindent
\rule{\columnwidth}{0.6pt}\par\smallskip
\noindent\hyperref[sec:app_protocol]{\textbf{A.\ Prompts and benchmarks}}\hfill\textbf{\pageref{sec:app_protocol}}\par
\noindent\hspace*{1.1em}\hyperref[sec:app_prompts]{A.1.\ Prompt templates and decoding}\dotfill\pageref{sec:app_prompts}\par
\noindent\hspace*{1.1em}\hyperref[sec:app_addproto]{A.2.\ Additional and high-resolution protocols}\dotfill\pageref{sec:app_addproto}\par
\noindent\hspace*{1.1em}\hyperref[sec:app_conventions]{A.3.\ Evaluation and comparison conventions}\dotfill\pageref{sec:app_conventions}\par\smallskip
\noindent\hyperref[sec:app_signals]{\textbf{B.\ Alternative uncertainty scores}}\hfill\textbf{\pageref{sec:app_signals}}\par\smallskip
\noindent\hyperref[sec:app_tables]{\textbf{C.\ Hull margin, main results, and latency}}\hfill\textbf{\pageref{sec:app_tables}}\par
\noindent\hspace*{1.1em}\hyperref[app:c1]{C.1.\ Hull-margin derivation and 20-pair results}\dotfill\pageref{app:c1}\par
\noindent\hspace*{1.1em}\hyperref[sec:app_robust]{C.2.\ Statistical, design, and threshold robustness}\dotfill\pageref{sec:app_robust}\par
\noindent\hspace*{1.1em}\hyperref[sec:app_cost]{C.3.\ Wall-clock latency}\dotfill\pageref{sec:app_cost}\par\smallskip
\noindent\hyperref[sec:app_mechanism]{\textbf{D.\ Error detection, fixability, and break-even}}\hfill\textbf{\pageref{sec:app_mechanism}}\par
\noindent\hspace*{1.1em}\hyperref[sec:app_breakeven]{D.1.\ Break-even derivation and empirical checks}\dotfill\pageref{sec:app_breakeven}\par
\noindent\hspace*{1.1em}\hyperref[sec:app_decomp]{D.2.\ Gain decomposition and range restriction}\dotfill\pageref{sec:app_decomp}\par
\noindent\hspace*{1.1em}\hyperref[sec:app_fixdefs]{D.3.\ Stricter fix definitions, 27B model, and rungs}\dotfill\pageref{sec:app_fixdefs}\par\smallskip
\noindent\hyperref[sec:app_more]{\textbf{E.\ Additional and high-resolution benchmarks}}\hfill\textbf{\pageref{sec:app_more}}\par
\noindent\hspace*{1.1em}\hyperref[sec:app_stvai2d]{E.1.\ ST-VQA and AI2D scope and token growth}\dotfill\pageref{sec:app_stvai2d}\par
\noindent\hspace*{1.1em}\hyperref[sec:app_hrmc]{E.2.\ High-resolution multiple-choice ablations}\dotfill\pageref{sec:app_hrmc}\par\smallskip
\noindent\hyperref[sec:app_reasoning]{\textbf{F.\ Reasoning mode and question paraphrases}}\hfill\textbf{\pageref{sec:app_reasoning}}\par
\noindent\hspace*{1.1em}\hyperref[sec:app_cot]{F.1.\ Chain-of-thought reasoning mode}\dotfill\pageref{sec:app_cot}\par
\noindent\hspace*{1.1em}\hyperref[sec:app_paraphrase]{F.2.\ Question paraphrases}\dotfill\pageref{sec:app_paraphrase}\par\smallskip
\noindent\hyperref[sec:app_pixels]{\textbf{G.\ Upsampled and preprocessing controls}}\hfill\textbf{\pageref{sec:app_pixels}}\par
\noindent\hspace*{1.1em}\hyperref[sec:app_upsampled]{G.1.\ Aspect-preserving and squashed controls}\dotfill\pageref{sec:app_upsampled}\par
\noindent\hspace*{1.1em}\hyperref[sec:app_redraws]{G.2.\ Flip bounds and same-budget filter redraws}\dotfill\pageref{sec:app_redraws}\par
\noindent\hspace*{1.1em}\hyperref[sec:app_multiview]{G.3.\ Multi-perturbation stable fixes}\dotfill\pageref{sec:app_multiview}\par\smallskip
\noindent\hyperref[sec:app_fixability]{\textbf{H.\ Simulated fixability value and required gain}}\hfill\textbf{\pageref{sec:app_fixability}}\par
\noindent\hspace*{1.1em}\hyperref[sec:app_simval]{H.1.\ Synthetic fixability simulation}\dotfill\pageref{sec:app_simval}\par
\noindent\hspace*{1.1em}\hyperref[sec:app_reqgain]{H.2.\ Per-escalation gain accounting}\dotfill\pageref{sec:app_reqgain}\par\smallskip
\noindent\hyperref[sec:app_learned]{\textbf{I.\ Image cues, routers, probes, and self-reports}}\hfill\textbf{\pageref{sec:app_learned}}\par
\noindent\hspace*{1.1em}\hyperref[sec:app_proxy]{I.1.\ Scale cues and CARES-style feature router}\dotfill\pageref{sec:app_proxy}\par
\noindent\hspace*{1.1em}\hyperref[sec:app_probes]{I.2.\ Factorized hidden-state probes}\dotfill\pageref{sec:app_probes}\par
\noindent\hspace*{1.1em}\hyperref[sec:app_netgain]{I.3.\ Net-gain regression and threshold transfer}\dotfill\pageref{sec:app_netgain}\par
\noindent\hspace*{1.1em}\hyperref[sec:app_selfreport]{I.4.\ Q-Zoom gate and verbalized self-reports}\dotfill\pageref{sec:app_selfreport}\par\smallskip
\noindent\hyperref[sec:visionthink]{\textbf{J.\ Comparisons with VisionThink}}\hfill\textbf{\pageref{sec:visionthink}}\par
\noindent\hspace*{1.1em}\hyperref[sec:app_vt_base]{J.1.\ Base-hull scores and request replay}\dotfill\pageref{sec:app_vt_base}\par
\noindent\hspace*{1.1em}\hyperref[sec:app_vt_own]{J.2.\ Two-pass gains on VisionThink's checkpoint}\dotfill\pageref{sec:app_vt_own}\par
\noindent\hspace*{1.1em}\hyperref[sec:app_vt_tokens]{J.3.\ Equal-token replay and tool-disabled controls}\dotfill\pageref{sec:app_vt_tokens}\par
\noindent\hspace*{1.1em}\hyperref[sec:app_vtprotocol]{J.4.\ Off-the-shelf prompting and parity}\dotfill\pageref{sec:app_vtprotocol}\par\smallskip
\noindent\hyperref[sec:app_repro]{\textbf{K.\ Reproducibility}}\hfill\textbf{\pageref{sec:app_repro}}\par\smallskip
\noindent\rule{\columnwidth}{0.6pt}\par}

\section{Prompts and benchmarks}
\label{sec:app_protocol}

\begin{table}[!t]
  \caption{Summary of all ten benchmarks, reporting total questions, bootstrap clusters (images, or source documents on DocVQA), evaluation metric, and benchmark role (on the three capped models, \emph{dev.} marks where cascade design choices were selected and \emph{held-out} marks benchmarks untouched until design and calibration were frozen, while all Qwen2.5-VL-7B runs were untouched).}
  \label{tab:newbench}
  \centering\scriptsize
  \setlength{\tabcolsep}{2pt}
  \begin{tabular*}{\columnwidth}{@{\extracolsep{\fill}}lrrll@{}}
\toprule
Benchmark & Questions & Clusters & Metric & Role \\
\midrule
TextVQA val & 5,000 & 3,166 & soft accuracy & main (dev.) \\
ChartQA & 1,920 & 1,055 & relaxed accuracy & main (dev.) \\
ChartQAPro & 1,948 & 1,252 & official scorer & main (dev.) \\
DocVQA val & 5,349 & 938 & ANLS & main (held-out) \\
InfographicVQA val & 2,801 & 500 & ANLS & main (held-out) \\
ST-VQA & 4,157 & 3,000 & ANLS & additional (held-out) \\
AI2D & 3,088 & 814 & accuracy (letter) & additional (held-out) \\
V*Bench & 191 & 191 & accuracy (letter) & high-res. (held-out) \\
HR-Bench 4K & 800 & 177 & accuracy (letter) & high-res. (held-out) \\
HR-Bench 8K & 800 & 151 & accuracy (letter) & high-res. (held-out) \\
\bottomrule
\end{tabular*}

\end{table}

\Cref{tab:newbench} summarizes the ten benchmarks, metrics, and split roles of \cref{sec:setup}, using full validation splits of TextVQA, ChartQA, DocVQA, and InfographicVQA alongside the public test split of ChartQAPro. Budget and threshold \((b_1, \tau)\) are calibrated solely on the 3,000-image TextVQA calibration split. Cascade design choices such as summed negative log-likelihood (NLL) and single-step escalation were selected on the three capped models across TextVQA val, ChartQA, and ChartQAPro before evaluating the rest. On the other 11 main pairs, covering DocVQA and InfographicVQA on the three capped models plus all five Qwen2.5-VL-7B runs (\cref{tab:main_full,tab:mechanism}), the cascade still beats the hull on 7, and break-even ratios cleanly separate all 7 winners (0.23--0.80) from the other 4 (0.96--1.37).

\subsection{Prompt templates and decoding}
\label{sec:app_prompts}
Qwen3.5 and InternVL3.5 receive a single user turn containing the image followed by three lines: ``Answer the visual question using the full image.'', ``Question: \{question\}'', and ``Give a short answer.'', formatted with each model's chat template. Thinking mode is disabled for Qwen3.5, and InternVL3.5 appends a 256-token thumbnail tile whenever an image spans multiple tiles. To match VisionThink's \cite{visionthink2025} base-model evaluation, Qwen2.5-VL-7B-Instruct receives the question followed by the lmms-eval \cite{lmmseval2025} instruction ``Answer the question using a single word or phrase.'' on TextVQA, DocVQA, and InfographicVQA, and ``Answer the question with a single word.'' on ChartQA. ChartQAPro uses its official direct-answer prompt across all four models. Every model decodes greedily in bfloat16 at batch size 1 with a limit of 32 new tokens, raised to 512 on ChartQAPro because its answers can be lists.

\subsection{Additional and high-resolution protocols}
\label{sec:app_addproto}

\begin{table*}[t]
  \caption{Low-resolution uncertainty readouts on TextVQA val and ChartQAPro. Left columns report overall fix AUROC across all answers for summed NLL \(u\), mean NLL, maximum token NLL, maximum next-token entropy, \(u\) with end-of-sequence, and answer length. Middle and right columns stratify \(u\) by length (1, 2, 3, $\ge$4 tokens) with Spearman correlation and compare matched-rate cascade accuracy.}
  \label{tab:signals}
  \centering\scriptsize
  \begin{tabular*}{\textwidth}{@{\extracolsep{\fill}}lcccccccccccccc@{}}
\toprule
 & \multicolumn{6}{c}{AUROC for an answer that $b_1$ fixes} & \multicolumn{4}{c}{AUROC of $u$ by answer length} &  & \multicolumn{3}{c}{Cascade accuracy} \\
\cmidrule(lr){2-7} \cmidrule(lr){8-11} \cmidrule(lr){13-15}
Model & $u$ & mean & max NLL & max entropy & $u$ + EOS & length & 1 & 2 & 3 & 4+ & \begin{tabular}{@{}c@{}}Spearman \\ $\rho(u, \text{length})$\end{tabular} & by $u$ & by mean & rate \\
\midrule
\multicolumn{15}{l}{\textbf{\textit{TextVQA val}}} \\
Qwen3.5-9B & 0.821 & 0.788 & 0.804 & 0.782 & 0.826 & 0.556 & 0.85 & 0.84 & 0.80 & 0.80 & 0.32 & 80.36 & 80.10 & 0.151 \\
Qwen3.5-4B & 0.835 & 0.818 & 0.829 & 0.808 & 0.841 & 0.568 & 0.86 & 0.86 & 0.84 & 0.79 & 0.36 & 78.15 & 77.84 & 0.148 \\
InternVL3.5-8B & 0.805 & 0.794 & 0.801 & 0.802 & 0.809 & 0.581 & 0.83 & 0.82 & 0.81 & 0.74 & 0.32 & 73.02 & 72.65 & 0.345 \\
Qwen2.5-VL-7B & 0.779 & 0.760 & 0.775 & 0.776 & 0.792 & 0.539 & 0.79 & 0.81 & 0.78 & 0.76 & 0.33 & 79.68 & 79.57 & 0.174 \\
\groupline
\multicolumn{15}{l}{\textbf{\textit{ChartQAPro}}} \\
Qwen3.5-9B & 0.639 & 0.639 & 0.650 & 0.622 & 0.648 & 0.493 & 0.69 & 0.56 & 0.78 & 0.56 & 0.27 & 43.93 & 44.02 & 0.237 \\
Qwen3.5-4B & 0.557 & 0.617 & 0.554 & 0.529 & 0.564 & 0.482 & 0.55 & 0.60 & 0.80 & 0.35 & 0.58 & 34.07 & 33.47 & 0.396 \\
InternVL3.5-8B & 0.607 & 0.582 & 0.598 & 0.582 & 0.609 & 0.538 & 0.62 & 0.47 & 0.70 & 0.53 & 0.53 & 36.47 & 36.15 & 0.674 \\
Qwen2.5-VL-7B & 0.626 & 0.583 & 0.607 & 0.555 & 0.622 & 0.551 & 0.65 & 0.60 & 0.73 & 0.42 & 0.49 & 37.02 & 36.59 & 0.356 \\
\bottomrule
\end{tabular*}

\end{table*}

Because official ST-VQA test labels are not public, we sample 3,000 images with a fixed seed from its training split, exclude any image shared with TextVQA, and score answers by average normalized Levenshtein similarity (ANLS). Open-weight models may have encountered this training split during pretraining or instruction tuning. On the public test splits of AI2D and V*Bench and on HR-Bench, we append option letters to each question and evaluate single-letter accuracy. On V*Bench, we shuffle options with a fixed seed instead of scoring choices by log-likelihood as in the original benchmark, and accuracies under the unshuffled option order agree within bootstrap intervals. With 191 questions, V*Bench hull margins carry 95\% intervals of up to $\pm$5.6 points (\cref{tab:highresfull}). HR-Bench evaluates each of its 200 questions across four cyclic option permutations, and we report its official mean accuracy across all 800 queries.

\subsection{Evaluation and comparison conventions}
\label{sec:app_conventions}

\paragraph{Error and fixability rankings.}
Throughout this supplement, \emph{fixability AUROC} evaluates how a low-resolution signal ranks \(b_1\)-improved queries (\(s_{b_1}(x) > s_{b_0}(x)\)) among wrong \(b_0\) answers (\(s_{b_0}(x) < 1\), as in \cref{fig:split,fig:signals}a). By contrast, \emph{overall fix AUROC} evaluates that ranking across all queries, combining error detection with fixability (\cref{tab:signals,tab:highresfull,tab:proxyfull}).

\paragraph{Cost alignments against the hull.}
Policy comparisons use three visual-token alignments against the fixed-resolution convex hull \(H(c)\). \emph{Calibrated threshold} applies a single threshold fixed on the calibration set and evaluates the policy at its realized token cost. \emph{Matched count} escalates the same number of queries \(K\) as the reference policy and evaluates each against \(H(c)\) at its own realized tokens. \emph{Equal visual tokens} interpolates along a policy's ranking so both policies spend identical mean visual tokens per query. Visual tokens serve as an analytical prefill proxy that omits decoding and scheduling overhead, and \cref{sec:app_cost,tab:clock} measure end-to-end wall-clock latency across batch sizes.

\paragraph{Fixed-pass isolation.}
Routing alternative signals between fixed passes holds answer generation constant so differences reflect \emph{routing-signal quality} alone. This setup compares Q-Zoom's gate against \(u\) on Q-Zoom's own coarse and regional-zoomed passes (\cref{tab:qzoom}). Our \((b_0, b_1)\) evaluations likewise omit CARES's 80K SmolVLM training setup and VisionThink's RL-adapted weights and two-view re-answering (\cref{sec:app_learned,sec:visionthink}), isolating standalone routing transfer from full-system gains.

\section{Alternative uncertainty scores}
\label{sec:app_signals}

Because summed NLL \(u\) accumulates across generated tokens (\cref{sec:cascade}), we test whether answer length drives its routing signal or whether length-normalized, token-extremum, beam, or pre-decoding readouts rank fixes better. Across TextVQA val and ChartQAPro (\cref{tab:signals}), alternative readouts offer no consistent ranking advantage over \(u\) and add no cascade gain.

\paragraph{Length normalization and token extrema rarely beat summed NLL.}
Every AUROC in \cref{tab:signals} measures overall fix ranking across all queries. Mean NLL, maximum token NLL, maximum next-token entropy, and \(u\) with end-of-sequence stay within 0.014 of \(u\) or fall below it, except mean NLL on Qwen3.5-4B ChartQAPro (+0.060). Answer length alone ranks near chance. Stratifying by generated token count leaves \(u\)'s AUROC steady on TextVQA val, where token probabilities supply its signal, whereas multi-token list answers on ChartQAPro weaken \(u\) in the longest stratum.

\paragraph{Mean-NLL routing, beam search, and prefill probes add no cascade gain.}
Routing by mean NLL at matched escalation rates lowers cascade accuracy on seven of eight rows in \cref{tab:signals}, including Qwen3.5-4B ChartQAPro where mean NLL led in AUROC. On Qwen2.5-VL-7B across both tasks, beam-5 log-probability and answer entropy likewise add no cascade gain over greedy \(u\). A pre-decoding linear probe on Qwen3.5-9B's final prompt token reaches 0.723 overall fix AUROC on TextVQA val and 0.530 on ChartQAPro (\cref{sec:app_proxy}), well below \(u\) at 0.821 and 0.639.

\section{Hull margin, main results, and latency}
\label{sec:app_tables}

This appendix derives the equal-cost hull margin in \cref{eq:margin}, reports full 20-pair metrics (\cref{tab:main_full}), and tests sensitivity to resampling, multi-stage schedules, threshold rules, and wall-clock runtime (\cref{tab:negative,tab:labelfree,tab:clock}). Across these checks, all 20 hull verdicts survive hull re-estimation within each bootstrap draw, single-step routing matches or beats multi-stage variants, and batched execution turns visual-token savings into wall-clock speedups.

\phantomsection
\subsection*{C.1.~Hull-margin derivation and 20-pair results}
\label{app:c1}

\begin{table*}[t]
  \caption{Expanded metrics for all 20 main pairs of \cref{tab:main}, grouped by benchmark (95\% bootstrap intervals, shaded blue above zero and red below zero throughout the supplement). Columns report accuracy and mean visual tokens at \(b_0\), \(b_1\), and \(b_{\max}\), cascade accuracy, tokens, and escalation rate ($\dagger$ above 0.60), hull margin with fixed and broken answer counts, and two-resolution oracle headroom over the hull (charging \(b_0 + b_{\max}\) on escalations). Ladder budgets between \(b_0\), \(b_1\), and \(b_{\max}\), listed in the table note, also enter the hull.}
  \label{tab:main_full}
  \centering\scriptsize
  \begin{tabular*}{\textwidth}{@{\extracolsep{\fill}}lcccrrrcrc>{\columncolor{white}[2pt][3pt]}r@{\extracolsep{0pt}\hspace{3pt}}>{\columncolor{white}[0pt][2pt]}l@{\extracolsep{\fill}\hspace{\tabcolsep}}rrr@{}}
\toprule
 & \multicolumn{3}{c}{Accuracy} & \multicolumn{3}{c}{Visual tokens} & \multicolumn{3}{c}{Cascade} & \multicolumn{2}{c}{Margin} & \multicolumn{2}{c}{Answers} & Oracle \\
\cmidrule(lr){2-4} \cmidrule(lr){5-7} \cmidrule(lr){8-10} \cmidrule(lr){11-12} \cmidrule(lr){13-14}
Model & $b_0$ & $b_1$ & $b_{\max}$ & $b_0$ & $b_1$ & $b_{\max}$ & acc. & tokens & rate & \multicolumn{2}{c}{over hull} & fixed & broken & $-$ hull \\
\midrule
\multicolumn{15}{l}{\textbf{\textit{TextVQA val}}\quad\textcolor{muted}{$n$ = 5,000}} \\
Qwen3.5-9B & 77.65 & 81.74 & 83.27 & 241 & 488 & 742 & 80.36 & 315 & 0.151 & \cellcolor{abovebg}\textbf{\boldmath $+$1.30} & \cellcolor{abovebg}{\scriptsize [$+$0.73, $+$1.85]} & 225 & 76 & 7.13 \\
Qwen3.5-4B & 74.62 & 79.86 & 82.10 & 241 & 488 & 742 & 78.15 & 314 & 0.148 & \cellcolor{abovebg}\textbf{\boldmath $+$1.34} & \cellcolor{abovebg}{\scriptsize [$+$0.73, $+$1.95]} & 258 & 59 & 7.69 \\
InternVL3.5-8B & 63.29 & 75.33 & 77.42 & 256 & 1,131 & 2,497 & 73.02 & 646 & 0.345 & \cellcolor{abovebg}\textbf{\boldmath $+$3.51} & \cellcolor{abovebg}{\scriptsize [$+$2.81, $+$4.22]} & 630 & 86 & 9.41 \\
Qwen2.5-VL-7B & 76.19 & 81.64 & 85.36 & 242 & 489 & 985 & 79.68 & 324 & 0.174 & \cellcolor{abovebg}\textbf{\boldmath $+$1.68} & \cellcolor{abovebg}{\scriptsize [$+$1.21, $+$2.14]} & 261 & 66 & 8.72 \\
\groupline
\multicolumn{15}{l}{\textbf{\textit{ChartQA}}\quad\textcolor{muted}{$n$ = 1,920}} \\
Qwen3.5-9B & 80.62 & 82.81 & 82.97 & 239 & 423 & 445 & 81.67 & 282 & 0.104 & \cellcolor{abovebg}\textbf{\boldmath $+$0.53} & \cellcolor{abovebg}{\scriptsize [$+$0.02, $+$1.05]} & 29 & 9 & 3.58 \\
Qwen3.5-4B & 77.14 & 79.32 & 79.27 & 239 & 423 & 445 & 78.39 & 295 & 0.135 & \cellcolor{abovebg}\textbf{\boldmath $+$0.59} & \cellcolor{abovebg}{\scriptsize [$+$0.04, $+$1.15]} & 34 & 10 & 4.20 \\
InternVL3.5-8B & 70.83 & 84.22 & 85.62 & 256 & 1,196 & 1,813 & 79.01 & 600 & 0.292 & \cellcolor{abovebg}\textbf{\boldmath $+$3.28} & \cellcolor{abovebg}{\scriptsize [$+$2.28, $+$4.30]} & 178 & 21 & 12.08 \\
Qwen2.5-VL-7B & 66.46 & 78.02 & 83.49 & 146 & 291 & 597 & 71.56 & 194 & 0.183 & \cellcolor{abovebg}\textbf{\boldmath $+$1.26} & \cellcolor{abovebg}{\scriptsize [$+$0.36, $+$2.14]} & 109 & 11 & 10.15 \\
\groupline
\multicolumn{15}{l}{\textbf{\textit{ChartQAPro}}\quad\textcolor{muted}{$n$ = 1,948}} \\
Qwen3.5-9B & 42.87 & 45.05 & 46.24 & 231 & 407 & 643 & 43.93 & 329 & 0.237 & $-$0.16 & {\scriptsize [$-$0.92, $+$0.59]} & 41 & 20 & 6.46 \\
Qwen3.5-4B & 32.55 & 34.49 & 36.14 & 231 & 407 & 643 & 34.07 & 393 & 0.396 & $-$0.26 & {\scriptsize [$-$1.13, $+$0.57]} & 49 & 17 & 5.62 \\
InternVL3.5-8B & 32.48 & 36.63 & 38.98 & 256 & 880 & 2,149 & 36.47 & 844 & 0.674\rlap{$^\dagger$} & $+$0.08 & {\scriptsize [$-$0.60, $+$0.77]} & 164 & 81 & 9.85 \\
Qwen2.5-VL-7B & 35.19 & 38.43 & 39.79 & 527 & 1,037 & 2,021 & 37.02 & 887 & 0.356 & $-$0.46 & {\scriptsize [$-$1.26, $+$0.36]} & 71 & 27 & 8.28 \\
\groupline
\multicolumn{15}{l}{\textbf{\textit{DocVQA val}}\quad\textcolor{muted}{$n$ = 5,349}} \\
Qwen3.5-9B & 85.05 & 92.58 & 95.12 & 245 & 485 & 987 & 89.17 & 330 & 0.176 & \cellcolor{abovebg}\textbf{\boldmath $+$1.44} & \cellcolor{abovebg}{\scriptsize [$+$0.99, $+$1.91]} & 496 & 62 & 4.32 \\
Qwen3.5-4B & 81.14 & 90.47 & 93.45 & 245 & 485 & 987 & 86.83 & 346 & 0.208 & \cellcolor{abovebg}\textbf{\boldmath $+$1.77} & \cellcolor{abovebg}{\scriptsize [$+$1.21, $+$2.31]} & 654 & 93 & 4.21 \\
InternVL3.5-8B & 55.97 & 85.54 & 91.50 & 256 & 1,171 & 3,160 & 82.48 & 1,052 & 0.679\rlap{$^\dagger$} & \cellcolor{abovebg}\textbf{\boldmath $+$0.80} & \cellcolor{abovebg}{\scriptsize [$+$0.25, $+$1.32]} & 2,291 & 137 & 5.17 \\
Qwen2.5-VL-7B & 94.14 & 94.65 & 94.88 & 1,252 & 2,446 & 4,744 & 94.43 & 1,373 & 0.055 & \cellcolor{abovebg}\textbf{\boldmath $+$0.24} & \cellcolor{abovebg}{\scriptsize [$+$0.03, $+$0.46]} & 71 & 28 & 2.07 \\
\groupline
\multicolumn{15}{l}{\textbf{\textit{InfographicVQA val}}\quad\textcolor{muted}{$n$ = 2,801}} \\
Qwen3.5-9B & 56.12 & 71.90 & 79.58 & 239 & 480 & 914 & 65.33 & 396 & 0.327 & \cellcolor{belowbg}$-$1.09 & \cellcolor{belowbg}{\scriptsize [$-$2.11, $-$0.06]} & 400 & 65 & 9.36 \\
Qwen3.5-4B & 50.89 & 65.45 & 76.22 & 239 & 480 & 914 & 60.22 & 422 & 0.380 & \cellcolor{belowbg}$-$1.72 & \cellcolor{belowbg}{\scriptsize [$-$2.71, $-$0.74]} & 420 & 76 & 11.67 \\
InternVL3.5-8B & 36.28 & 63.61 & 72.44 & 256 & 1,076 & 2,074 & 61.04 & 1,075 & 0.742\rlap{$^\dagger$} & \cellcolor{belowbg}$-$2.54 & \cellcolor{belowbg}{\scriptsize [$-$3.46, $-$1.67]} & 981 & 129 & 10.64 \\
Qwen2.5-VL-7B & 70.30 & 77.42 & 81.21 & 1,246 & 2,417 & 4,348 & 73.17 & 1,428 & 0.143 & \cellcolor{abovebg}\textbf{\boldmath $+$1.76} & \cellcolor{abovebg}{\scriptsize [$+$1.13, $+$2.41]} & 142 & 29 & 10.65 \\
\bottomrule
\end{tabular*}
\par\smallskip\parbox{\textwidth}{\scriptsize Intermediate resolutions, accuracy @ tokens. Qwen3.5-9B on TextVQA val, 393,216 px 79.92 @ 360. Qwen3.5-4B on TextVQA val, 393,216 px 78.19 @ 360. InternVL3.5-8B on TextVQA val, 2 tiles 67.08 @ 443 and 6 tiles 76.73 @ 1,668. Qwen2.5-VL-7B on TextVQA val, 75\% 83.81 @ 747. Qwen2.5-VL-7B on ChartQA, 75\% 81.72 @ 444. Qwen2.5-VL-7B on ChartQAPro, 75\% 39.76 @ 1,536. Qwen2.5-VL-7B on DocVQA val, 75\% 95.09 @ 3,585. Qwen2.5-VL-7B on InfographicVQA val, 75\% 79.87 @ 3,416.}

\end{table*}

\paragraph{Deriving \cref{eq:margin}.}
Suppose every query costs \(c_b\) visual tokens at budget \(b\). A cascade evaluates all queries at \(b_0\) and re-evaluates a fraction \(r\) at \(b_1\), achieving mean gain \(\bar{g}\) on the escalated subset. Its mean cost and score are
\begin{equation}
  \bar{c} = c_{b_0} + r\, c_{b_1}, \qquad \bar{s} = s_{b_0} + r\, \bar{g}.
  \label{eq:app_cascade}
\end{equation}
Random mixing routes a fraction \(\lambda\) of queries directly to \(b_1\) and \(1 - \lambda\) to \(b_0\) in a single pass, giving
\begin{equation}
  \bar{c}_\lambda = c_{b_0} + \lambda\, (c_{b_1} - c_{b_0}), \qquad \bar{s}_\lambda = s_{b_0} + \lambda\, \Delta.
  \label{eq:app_mixing}
\end{equation}
Matching costs (\(\bar{c}_\lambda = \bar{c}\)) yields the equal-cost mixing weight
\begin{equation}
  \lambda = \frac{r\, c_{b_1}}{c_{b_1} - c_{b_0}} = \kappa\, r,
  \label{eq:app_weight}
\end{equation}
which lies in \([0, 1]\) whenever \(r \le 1 - c_{b_0}/c_{b_1}\) (equivalently, \(\bar{c} \le c_{b_1}\)). When \(b_0\) and \(b_1\) are adjacent vertices of the upper convex hull, \(H(\bar{c}) = \bar{s}_\lambda\), and the cascade's margin is
\begin{equation}
  M = \bar{s} - \bar{s}_\lambda = r\, \bar{g} - \kappa\, r\, \Delta = r\, (\bar{g} - \kappa \Delta).
  \label{eq:app_margin}
\end{equation}

\paragraph{Cascade routing beats matched-rate random escalation across pairs.}
For any policy whose realized mean cost \(\bar{c}\) lies between neighboring hull vertices \(b_k\) and \(b_{k+1}\), we evaluate the hull reference per question \(x\) as
\begin{equation}
  \begin{aligned}
    h(x) &= (1 - \lambda)\, s_{b_k}(x) + \lambda\, s_{b_{k+1}}(x), \\
    \lambda &= \frac{\bar{c} - c_{b_k}}{c_{b_{k+1}} - c_{b_k}},
  \end{aligned}
  \label{eq:app_empirical}
\end{equation}
clamping to the last hull vertex when \(\bar{c}\) exceeds it. Margin averages the paired per-question differences between policy score and \(h(x)\), with cluster-bootstrap intervals holding \(\lambda\) at its full-sample value. Across all 20 main pairs (\cref{tab:main_full}), our cascade beats a seeded random escalation subset at matched rates by 0.27 to 5.91 points, with 95\% intervals above zero on 17 pairs. It fixes at least twice as many answers as it breaks on every pair and captures 12\% to 42\% of two-resolution oracle headroom across the 13 above-hull pairs.

\phantomsection
\subsection*{C.2.~Statistical, design, and threshold robustness}
\label{sec:app_robust}

\begin{table}[!t]
  \caption{Cascade design ablations on TextVQA val (point differences): escalating to \(b_1\) minus escalating to \(b_{\max}\) at equal tokens, escalating to \(b_{\max}\) minus the hull, adding a second escalation stage minus the one-stage hull, and prepending a 65,536-pixel pass (routed at rate 0.20 by a calibration-fitted logistic head) minus plain \(b_0 \to b_{\max}\) at equal tokens.}
  \label{tab:negative}
  \centering\scriptsize
  \setlength{\tabcolsep}{2.5pt}
  \begin{tabular}{@{}ll>{\columncolor{white}[2pt][3pt]}r@{\extracolsep{0pt}\hspace{3pt}}>{\columncolor{white}[0pt][0pt]}l@{}}
\toprule
Comparison & Model & \multicolumn{2}{c}{Difference (pts)} \\
\cmidrule(lr){3-4}
\midrule
$b_1$ $-$ $b_{\max}$ & Qwen3.5-9B & $-$0.27 & {\scriptsize [$-$0.75, $+$0.21]} \\
 & Qwen3.5-4B & $+$0.05 & {\scriptsize [$-$0.44, $+$0.53]} \\
 & InternVL3.5-8B & \cellcolor{abovebg}$+$3.37 & \cellcolor{abovebg}{\scriptsize [$+$2.57, $+$4.19]} \\
\groupline
$b_{\max}$ $-$ hull & InternVL3.5-8B & $-$0.46 & {\scriptsize [$-$1.27, $+$0.35]} \\
\groupline
Second stage $-$ one-stage hull & Qwen3.5-9B & \cellcolor{belowbg}$-$0.39 & \cellcolor{belowbg}{\scriptsize [$-$0.75, $-$0.04]} \\
 & Qwen3.5-4B & $-$0.06 & {\scriptsize [$-$0.42, $+$0.29]} \\
 & InternVL3.5-8B & \cellcolor{belowbg}$-$0.55 & \cellcolor{belowbg}{\scriptsize [$-$0.89, $-$0.20]} \\
\groupline
65K first pass $-$ $b_0{\to}b_{\max}$ & Qwen3.5-9B & \cellcolor{belowbg}$-$0.67 & \cellcolor{belowbg}{\scriptsize [$-$1.10, $-$0.24]} \\
\bottomrule
\end{tabular}

\end{table}

\begin{table*}[t]
  \caption{Hull margins across the 20 main pairs under three threshold rules: our frozen TextVQA calibration threshold \(\tau\), a label-free quantile matching \(r^\star\) on each benchmark's unlabeled queries, and the per-pair oracle grid rate chosen with reference answers.}
  \label{tab:labelfree}
  \centering\footnotesize
  \begin{tabular}{@{}llc>{\columncolor{white}[2pt][3pt]}r@{\extracolsep{0pt}\hspace{3pt}}>{\columncolor{white}[0pt][2pt]}l@{\hspace{2\tabcolsep}}>{\columncolor{white}[2pt][3pt]}r@{\extracolsep{0pt}\hspace{3pt}}>{\columncolor{white}[0pt][2pt]}l@{\hspace{2\tabcolsep}}c>{\columncolor{white}[2pt][3pt]}r@{\extracolsep{0pt}\hspace{3pt}}>{\columncolor{white}[0pt][0pt]}l@{}}
\toprule
 &  & \multicolumn{3}{c}{Calibration threshold} & \multicolumn{2}{c}{Label-free rate} & \multicolumn{3}{c}{Best rate (with labels)} \\
\cmidrule(lr){3-5} \cmidrule(lr){6-7} \cmidrule(lr){8-10}
Model & Benchmark & rate & \multicolumn{2}{c}{$-$ hull} & \multicolumn{2}{c}{$-$ hull} & rate & \multicolumn{2}{c}{$-$ hull} \\
\midrule
Qwen3.5-9B & TextVQA & 0.151 & \cellcolor{abovebg}$+$1.30 & \cellcolor{abovebg}{\scriptsize [$+$0.73, $+$1.85]} & \cellcolor{abovebg}$+$1.30 & \cellcolor{abovebg}{\scriptsize [$+$0.74, $+$1.86]} & 0.10 & \cellcolor{abovebg}$+$1.34 & \cellcolor{abovebg}{\scriptsize [$+$0.87, $+$1.79]} \\
 & ChartQA & 0.104 & \cellcolor{abovebg}$+$0.53 & \cellcolor{abovebg}{\scriptsize [$+$0.02, $+$1.05]} & $+$0.26 & {\scriptsize [$-$0.30, $+$0.82]} & 0.20 & \cellcolor{abovebg}$+$0.69 & \cellcolor{abovebg}{\scriptsize [$+$0.14, $+$1.26]} \\
 & ChartQAPro & 0.237 & $-$0.16 & {\scriptsize [$-$0.92, $+$0.59]} & $+$0.16 & {\scriptsize [$-$0.45, $+$0.75]} & 0.10 & $+$0.29 & {\scriptsize [$-$0.22, $+$0.79]} \\
 & DocVQA & 0.176 & \cellcolor{abovebg}$+$1.44 & \cellcolor{abovebg}{\scriptsize [$+$0.99, $+$1.91]} & \cellcolor{abovebg}$+$1.52 & \cellcolor{abovebg}{\scriptsize [$+$1.06, $+$2.01]} & 0.15 & \cellcolor{abovebg}$+$1.52 & \cellcolor{abovebg}{\scriptsize [$+$1.06, $+$2.01]} \\
 & InfoVQA & 0.327 & \cellcolor{belowbg}$-$1.09 & \cellcolor{belowbg}{\scriptsize [$-$2.11, $-$0.06]} & $-$0.24 & {\scriptsize [$-$1.06, $+$0.61]} & 0.05 & $-$0.00 & {\scriptsize [$-$0.45, $+$0.49]} \\
\groupline
Qwen3.5-4B & TextVQA & 0.148 & \cellcolor{abovebg}$+$1.34 & \cellcolor{abovebg}{\scriptsize [$+$0.73, $+$1.95]} & \cellcolor{abovebg}$+$1.34 & \cellcolor{abovebg}{\scriptsize [$+$0.72, $+$1.96]} & 0.15 & \cellcolor{abovebg}$+$1.34 & \cellcolor{abovebg}{\scriptsize [$+$0.72, $+$1.96]} \\
 & ChartQA & 0.135 & \cellcolor{abovebg}$+$0.59 & \cellcolor{abovebg}{\scriptsize [$+$0.04, $+$1.15]} & $+$0.41 & {\scriptsize [$-$0.16, $+$0.99]} & 0.35 & \cellcolor{abovebg}$+$0.55 & \cellcolor{abovebg}{\scriptsize [$+$0.15, $+$0.96]} \\
 & ChartQAPro & 0.396 & $-$0.26 & {\scriptsize [$-$1.13, $+$0.57]} & \cellcolor{belowbg}$-$0.53 & \cellcolor{belowbg}{\scriptsize [$-$0.97, $-$0.12]} & 0.05 & \cellcolor{belowbg}$-$0.18 & \cellcolor{belowbg}{\scriptsize [$-$0.34, $-$0.02]} \\
 & DocVQA & 0.208 & \cellcolor{abovebg}$+$1.77 & \cellcolor{abovebg}{\scriptsize [$+$1.21, $+$2.31]} & \cellcolor{abovebg}$+$2.25 & \cellcolor{abovebg}{\scriptsize [$+$1.67, $+$2.82]} & 0.15 & \cellcolor{abovebg}$+$2.25 & \cellcolor{abovebg}{\scriptsize [$+$1.68, $+$2.83]} \\
 & InfoVQA & 0.380 & \cellcolor{belowbg}$-$1.72 & \cellcolor{belowbg}{\scriptsize [$-$2.71, $-$0.74]} & $-$0.53 & {\scriptsize [$-$1.28, $+$0.23]} & 0.05 & $-$0.14 & {\scriptsize [$-$0.57, $+$0.33]} \\
\groupline
InternVL3.5-8B & TextVQA & 0.345 & \cellcolor{abovebg}$+$3.51 & \cellcolor{abovebg}{\scriptsize [$+$2.81, $+$4.22]} & \cellcolor{abovebg}$+$3.28 & \cellcolor{abovebg}{\scriptsize [$+$2.51, $+$4.04]} & 0.40 & \cellcolor{abovebg}$+$3.53 & \cellcolor{abovebg}{\scriptsize [$+$2.87, $+$4.18]} \\
 & ChartQA & 0.292 & \cellcolor{abovebg}$+$3.28 & \cellcolor{abovebg}{\scriptsize [$+$2.28, $+$4.30]} & \cellcolor{abovebg}$+$3.32 & \cellcolor{abovebg}{\scriptsize [$+$2.32, $+$4.36]} & 0.40 & \cellcolor{abovebg}$+$3.44 & \cellcolor{abovebg}{\scriptsize [$+$2.52, $+$4.35]} \\
 & ChartQAPro & 0.674 & $+$0.08 & {\scriptsize [$-$0.60, $+$0.77]} & $+$0.21 & {\scriptsize [$-$0.60, $+$1.01]} & 0.40 & $+$0.83 & {\scriptsize [$-$0.04, $+$1.69]} \\
 & DocVQA & 0.679 & \cellcolor{abovebg}$+$0.80 & \cellcolor{abovebg}{\scriptsize [$+$0.25, $+$1.32]} & \cellcolor{abovebg}$+$4.52 & \cellcolor{abovebg}{\scriptsize [$+$3.60, $+$5.45]} & 0.40 & \cellcolor{abovebg}$+$4.76 & \cellcolor{abovebg}{\scriptsize [$+$3.89, $+$5.63]} \\
 & InfoVQA & 0.742 & \cellcolor{belowbg}$-$2.54 & \cellcolor{belowbg}{\scriptsize [$-$3.46, $-$1.67]} & $-$0.10 & {\scriptsize [$-$1.41, $+$1.29]} & 0.15 & $+$0.35 & {\scriptsize [$-$0.62, $+$1.38]} \\
\groupline
Qwen2.5-VL-7B & TextVQA & 0.174 & \cellcolor{abovebg}$+$1.68 & \cellcolor{abovebg}{\scriptsize [$+$1.21, $+$2.14]} & \cellcolor{abovebg}$+$1.70 & \cellcolor{abovebg}{\scriptsize [$+$1.24, $+$2.17]} & 0.10 & \cellcolor{abovebg}$+$1.72 & \cellcolor{abovebg}{\scriptsize [$+$1.28, $+$2.15]} \\
 & ChartQA & 0.183 & \cellcolor{abovebg}$+$1.26 & \cellcolor{abovebg}{\scriptsize [$+$0.36, $+$2.14]} & \cellcolor{abovebg}$+$1.23 & \cellcolor{abovebg}{\scriptsize [$+$0.38, $+$2.11]} & 0.15 & \cellcolor{abovebg}$+$1.23 & \cellcolor{abovebg}{\scriptsize [$+$0.38, $+$2.11]} \\
 & ChartQAPro & 0.356 & $-$0.46 & {\scriptsize [$-$1.26, $+$0.36]} & $-$0.31 & {\scriptsize [$-$0.82, $+$0.20]} & 0.25 & $-$0.08 & {\scriptsize [$-$0.74, $+$0.60]} \\
 & DocVQA & 0.055 & \cellcolor{abovebg}$+$0.24 & \cellcolor{abovebg}{\scriptsize [$+$0.03, $+$0.46]} & $+$0.16 & {\scriptsize [$-$0.09, $+$0.44]} & 0.10 & \cellcolor{abovebg}$+$0.30 & \cellcolor{abovebg}{\scriptsize [$+$0.06, $+$0.57]} \\
 & InfoVQA & 0.143 & \cellcolor{abovebg}$+$1.76 & \cellcolor{abovebg}{\scriptsize [$+$1.13, $+$2.41]} & \cellcolor{abovebg}$+$1.78 & \cellcolor{abovebg}{\scriptsize [$+$1.13, $+$2.45]} & 0.20 & \cellcolor{abovebg}$+$1.96 & \cellcolor{abovebg}{\scriptsize [$+$1.22, $+$2.70]} \\
\bottomrule
\end{tabular}

\end{table*}

\paragraph{Positive hull margins survive hull resampling and multiplicity checks.}
Our positive hull verdicts do not depend on holding the hull fixed during resampling. Re-estimating fixed-resolution costs, scores, the convex hull, and \(\lambda\) inside every bootstrap draw leaves all 20 verdicts unchanged (13 above, 4 level, 3 below) and keeps the smallest positive margins above zero. Reflected basic intervals on those draws move only Qwen3.5-9B InfographicVQA from below to level. Resampling the 3,000 calibration images across 1,000 draws to re-select \((r^\star, \tau)\) per draw retains 11 of the 13 above-hull verdicts, moving Qwen3.5-4B ChartQA and InternVL3.5-8B DocVQA to level. A 20-pair Holm step-down test on one-sided bootstrap \(p\)-values at \(\alpha = 0.05\) retains 10 of the 13 above-hull pairs, and pooling all five main benchmarks per model under frozen \(\tau\) places every model above its pooled hull.

\paragraph{Multi-stage and ultra-coarse schedules do not beat single-step routing.}
On TextVQA val (\cref{tab:negative}), jumping straight to \(b_{\max}\) matches \(b_1\) at equal tokens on Qwen3.5 and trails \(b_1\) by 3.37 points on InternVL3.5-8B, where 12-tile escalation sits only level with the hull. Appending a second stage \(b_1 \to b_2\) forwards at most 3.5\% of queries and stays level with or below one-stage hulls, while prepending a 65,536-pixel pass trails plain \(b_0 \to b_{\max}\) at rates up to 0.20 and sits level from 0.30 to 0.50. For cross-benchmark transfer, calibration selects \(b_1\) from the three budgets shared across capped benchmarks, while TextVQA val's hull (\cref{tab:main,tab:main_full}) keeps 393,216 pixels and 2 and 6 tiles as stricter baselines. Including them in calibration leaves \((r^\star, \tau)\) unchanged at fixed \(b_1\). Re-selecting \(b_1\) picks 393,216 pixels on Qwen3.5-9B (+1.00 [+0.62, +1.36] on TextVQA val) and Qwen3.5-4B (+1.44 [+1.00, +1.86]), and 2 tiles on InternVL3.5-8B, where the narrower cost step pushes TextVQA val's break-even ratio to 1.02 and leaves the cascade level (+0.14 [$-$0.18, +0.46]).

\paragraph{Threshold drift does not account for capped ChartQAPro or InfographicVQA.}
Because frozen \(\tau\) escalates between 5.5\% and 74\% of queries across tasks, \cref{tab:labelfree} tests whether threshold drift accounts for our non-winning pairs. Escalating the top \(r^\star\) fraction of each benchmark's unlabeled queries lifts the three capped InfographicVQA pairs from below to level and raises InternVL3.5-8B DocVQA from +0.80 to +4.52 points, while downgrading four other pairs by one verdict. Even selecting the best grid rate per pair with reference answers leaves capped InfographicVQA and ChartQAPro at or below the hull, ruling out threshold drift on those pairs.

\phantomsection
\subsection*{C.3.~Wall-clock latency}
\label{sec:app_cost}

\begin{table}[!t]
  \caption{Wall-clock latency in seconds per image for Qwen3.5-9B across the first 512 questions of TextVQA and DocVQA at four batch sizes, each timed and scored in a single session. Right columns compare point-estimate margins over hulls constructed on wall-clock seconds (clock) versus visual tokens (token).}
  \label{tab:clock}
  \centering\footnotesize
  \setlength{\tabcolsep}{2.2pt}
  \begin{tabular}{@{}lrcccc@{}}
\toprule
Benchmark & Batch & \begin{tabular}{@{}c@{}}seconds / img \\ $b_0$ / $b_1$ / $b_{\max}$\end{tabular} & \begin{tabular}{@{}c@{}}cascade s \\ (rate)\end{tabular} & \begin{tabular}{@{}c@{}}clock \\ margin\end{tabular} & \begin{tabular}{@{}c@{}}token \\ margin\end{tabular} \\
\midrule
TextVQA & 1 & 0.362 / 0.406 / 0.455 & 0.428 (0.154) & $-$2.11 & $+$2.20 \\
 & 4 & 0.152 / 0.213 / 0.306 & 0.190 (0.158) & $+$0.88 & $+$2.37 \\
 & 8 & 0.119 / 0.199 / 0.309 & 0.151 (0.152) & $+$1.25 & $+$1.72 \\
 & 16 & 0.110 / 0.189 / 0.319 & 0.138 (0.148) & $+$1.77 & $+$2.10 \\
\groupline
DocVQA & 1 & 0.518 / 0.545 / 0.659 & 0.617 (0.164) & $-$4.92 & $+$1.62 \\
 & 4 & 0.220 / 0.271 / 0.432 & 0.272 (0.170) & $-$3.61 & $+$1.43 \\
 & 8 & 0.163 / 0.231 / 0.400 & 0.205 (0.170) & $-$0.50 & $+$1.55 \\
 & 16 & 0.139 / 0.213 / 0.386 & 0.176 (0.170) & $+$0.21 & $+$1.47 \\
\bottomrule
\end{tabular}

\end{table}

\paragraph{Batching turns token savings into wall-clock speedups.}
At batch size 1, fixed decoding and kernel-launch overhead dominate runtime, so \(b_1\) takes only 5\% to 12\% longer than \(b_0\) and a two-pass cascade runs slower than uniform \(b_1\) (\cref{tab:clock}). Once queries are batched, visual prefill drives the resolution gap, turning latency-hull margins positive from batch size 4 on TextVQA and 16 on DocVQA (+1.77 and +0.21 points at batch size 16). In 2,000-query runs with escalations queued into full batches of 8, Qwen3.5-9B tracks \(t_{b_0} + r\, t_{b_1}\) within 4.1\%. Queued batching cuts mean per-image latency by 19.6\% on TextVQA and 13.0\% on DocVQA relative to uniform \(b_1\).

\paragraph{Wall-clock margins stay stable across repeated timing sweeps.}
Repeating all eight rows of \cref{tab:clock} three additional times (24 runs, with identical greedy answers) keeps per-image latency coefficients of variation at or below 0.81\% across the four sweeps. Every row preserves its latency-margin sign across all four sweeps within a spread of at most 0.31 points.

\section{Error detection, fixability, and break-even}
\label{sec:app_mechanism}

This appendix derives the break-even condition for why the cascade succeeds despite near-chance fixability (\cref{sec:results,tab:mechanism}) and decomposes matched-count gains over random routing (\cref{fig:decomposition,tab:decomposition}). Error detection drives the cascade's advantage across the 20 main pairs, while fixability ranking stays below 0.70 on 18 of 20 pairs under distribution reweighting and remains weak across stricter repair thresholds and 27B model scale (\cref{tab:otherfixes,tab:largermodel,tab:rungs}).

\subsection{Break-even derivation and empirical checks}
\label{sec:app_breakeven}

\begin{table*}[t]
  \caption{Per-pair error detection and fixability metrics behind \cref{fig:split,fig:errorrate} across the 20 main pairs plus ST-VQA and AI2D. Columns report \(b_0\) error rate \(e\), break-even \(1 - c_{b_0}/c_{b_1}\), their ratio, error AUROC, overall fix AUROC across all answers, wrong-answer fixability AUROC, the share of errors fixed by \(b_1\), and cascade margin (\(b_1\) is 50\% pixels on Qwen2.5-VL-7B).}
  \label{tab:mechanism}
  \centering\footnotesize
  \begin{tabular}{@{}llccccccc>{\columncolor{white}[2pt][3pt]}r@{\extracolsep{0pt}\hspace{3pt}}>{\columncolor{white}[0pt][0pt]}l@{}}
\toprule
 &  & \multicolumn{3}{c}{Error rate at $b_0$} & \multicolumn{3}{c}{AUROC of $u$ for an answer} &  & \multicolumn{2}{c}{Margin} \\
\cmidrule(lr){3-5} \cmidrule(lr){6-8} \cmidrule(lr){10-11}
Model & Benchmark & $e$ & break-even & ratio & wrong & fixed & \begin{tabular}{@{}c@{}}fixed among \\ wrong\end{tabular} & \begin{tabular}{@{}c@{}}fixed share \\ of wrong\end{tabular} & \multicolumn{2}{c}{over hull} \\
\midrule
Qwen3.5-9B & TextVQA & 0.30 & 0.51 & 0.60 & 0.819 & 0.821 & 0.609 & 0.30 & \cellcolor{abovebg}\textbf{\boldmath $+$1.30} & \cellcolor{abovebg}{\scriptsize [$+$0.73, $+$1.85]} \\
 & ChartQA & 0.19 & 0.43 & 0.45 & 0.824 & 0.854 & 0.617 & 0.19 & \cellcolor{abovebg}\textbf{\boldmath $+$0.53} & \cellcolor{abovebg}{\scriptsize [$+$0.02, $+$1.05]} \\
 & ChartQAPro & 0.60 & 0.43 & 1.38 & 0.776 & 0.639 & 0.517 & 0.11 & $-$0.16 & {\scriptsize [$-$0.92, $+$0.59]} \\
 & DocVQA & 0.28 & 0.49 & 0.57 & 0.828 & 0.809 & 0.573 & 0.65 & \cellcolor{abovebg}\textbf{\boldmath $+$1.44} & \cellcolor{abovebg}{\scriptsize [$+$0.99, $+$1.91]} \\
 & InfoVQA & 0.53 & 0.50 & 1.05 & 0.866 & 0.725 & 0.475 & 0.50 & \cellcolor{belowbg}$-$1.09 & \cellcolor{belowbg}{\scriptsize [$-$2.11, $-$0.06]} \\
 & ST-VQA & 0.27 & 0.19 & 1.43 & 0.778 & 0.815 & 0.635 & 0.17 & \cellcolor{belowbg}$-$0.40 & \cellcolor{belowbg}{\scriptsize [$-$0.77, $-$0.03]} \\
 & AI2D & 0.14 & 0.29 & 0.48 & 0.763 & 0.834 & 0.633 & 0.11 & $+$0.04 & {\scriptsize [$-$0.15, $+$0.25]} \\
\groupline
Qwen3.5-4B & TextVQA & 0.33 & 0.51 & 0.65 & 0.858 & 0.835 & 0.607 & 0.33 & \cellcolor{abovebg}\textbf{\boldmath $+$1.34} & \cellcolor{abovebg}{\scriptsize [$+$0.73, $+$1.95]} \\
 & ChartQA & 0.23 & 0.43 & 0.53 & 0.835 & 0.823 & 0.537 & 0.20 & \cellcolor{abovebg}\textbf{\boldmath $+$0.59} & \cellcolor{abovebg}{\scriptsize [$+$0.04, $+$1.15]} \\
 & ChartQAPro & 0.70 & 0.43 & 1.62 & 0.827 & 0.557 & 0.431 & 0.08 & $-$0.26 & {\scriptsize [$-$1.13, $+$0.57]} \\
 & DocVQA & 0.33 & 0.49 & 0.66 & 0.851 & 0.829 & 0.581 & 0.69 & \cellcolor{abovebg}\textbf{\boldmath $+$1.77} & \cellcolor{abovebg}{\scriptsize [$+$1.21, $+$2.31]} \\
 & InfoVQA & 0.58 & 0.50 & 1.15 & 0.867 & 0.697 & 0.472 & 0.45 & \cellcolor{belowbg}$-$1.72 & \cellcolor{belowbg}{\scriptsize [$-$2.71, $-$0.74]} \\
 & ST-VQA & 0.29 & 0.19 & 1.57 & 0.817 & 0.797 & 0.583 & 0.16 & $-$0.02 & {\scriptsize [$-$0.37, $+$0.35]} \\
 & AI2D & 0.16 & 0.29 & 0.54 & 0.737 & 0.841 & 0.683 & 0.08 & $+$0.04 & {\scriptsize [$-$0.13, $+$0.21]} \\
\groupline
InternVL3.5-8B & TextVQA & 0.43 & 0.77 & 0.56 & 0.876 & 0.805 & 0.570 & 0.40 & \cellcolor{abovebg}\textbf{\boldmath $+$3.51} & \cellcolor{abovebg}{\scriptsize [$+$2.81, $+$4.22]} \\
 & ChartQA & 0.29 & 0.79 & 0.37 & 0.784 & 0.759 & 0.521 & 0.53 & \cellcolor{abovebg}\textbf{\boldmath $+$3.28} & \cellcolor{abovebg}{\scriptsize [$+$2.28, $+$4.30]} \\
 & ChartQAPro & 0.70 & 0.71 & 0.98 & 0.759 & 0.607 & 0.513 & 0.14 & $+$0.08 & {\scriptsize [$-$0.60, $+$0.77]} \\
 & DocVQA & 0.63 & 0.78 & 0.80 & 0.869 & 0.774 & 0.505 & 0.79 & \cellcolor{abovebg}\textbf{\boldmath $+$0.80} & \cellcolor{abovebg}{\scriptsize [$+$0.25, $+$1.32]} \\
 & InfoVQA & 0.73 & 0.76 & 0.96 & 0.875 & 0.664 & 0.494 & 0.54 & \cellcolor{belowbg}$-$2.54 & \cellcolor{belowbg}{\scriptsize [$-$3.46, $-$1.67]} \\
 & ST-VQA & 0.39 & 0.51 & 0.76 & 0.837 & 0.792 & 0.592 & 0.21 & $-$0.18 & {\scriptsize [$-$0.45, $+$0.09]} \\
 & AI2D & 0.19 & 0.61 & 0.32 & 0.876 & 0.868 & 0.624 & 0.12 & \cellcolor{abovebg}\textbf{\boldmath $+$0.39} & \cellcolor{abovebg}{\scriptsize [$+$0.03, $+$0.77]} \\
\groupline
Qwen2.5-VL-7B & TextVQA & 0.31 & 0.50 & 0.62 & 0.794 & 0.779 & 0.572 & 0.33 & \cellcolor{abovebg}\textbf{\boldmath $+$1.68} & \cellcolor{abovebg}{\scriptsize [$+$1.21, $+$2.14]} \\
 & ChartQA & 0.34 & 0.50 & 0.67 & 0.823 & 0.767 & 0.512 & 0.42 & \cellcolor{abovebg}\textbf{\boldmath $+$1.26} & \cellcolor{abovebg}{\scriptsize [$+$0.36, $+$2.14]} \\
 & ChartQAPro & 0.67 & 0.49 & 1.37 & 0.802 & 0.626 & 0.507 & 0.12 & $-$0.46 & {\scriptsize [$-$1.26, $+$0.36]} \\
 & DocVQA & 0.11 & 0.49 & 0.23 & 0.775 & 0.809 & 0.609 & 0.33 & \cellcolor{abovebg}\textbf{\boldmath $+$0.24} & \cellcolor{abovebg}{\scriptsize [$+$0.03, $+$0.46]} \\
 & InfoVQA & 0.36 & 0.48 & 0.74 & 0.837 & 0.767 & 0.507 & 0.39 & \cellcolor{abovebg}\textbf{\boldmath $+$1.76} & \cellcolor{abovebg}{\scriptsize [$+$1.13, $+$2.41]} \\
\bottomrule
\end{tabular}

\end{table*}

\paragraph{Deriving \cref{eq:breakeven}.}
Let \(e\) denote the fraction of wrong answers at \(b_0\), \(g_w\) the mean score change from \(b_0\) to \(b_1\) on wrong answers, and \(g_r \le 0\) the mean score change on right answers, which already hold full credit \(s_{b_0}(x) = 1\) and can only stay constant or drop. Population gain decomposes as
\begin{equation}
  \Delta = e\, g_w + (1 - e)\, g_r.
  \label{eq:app_gain}
\end{equation}
An idealized error detector that escalates only wrong answers operates at rate \(r = e\) with escalated gain \(\bar{g} = g_w\). Substituting \(e\, g_w = \Delta - (1 - e)\, g_r\) into \cref{eq:margin} gives
\begin{equation}
  \begin{aligned}
    M = e\, (g_w - \kappa \Delta) &= \Delta\, (1 - \kappa e) - (1 - e)\, g_r \\
    &\ge \Delta\, (1 - \kappa e),
  \end{aligned}
  \label{eq:app_breakeven}
\end{equation}
which is strictly positive whenever \(\Delta > 0\) and \(e < 1/\kappa = 1 - c_{b_0}/c_{b_1}\). This bound is sufficient without being necessary. Shielding right \(b_0\) answers from score drops (\(g_r < 0\)) lets an idealized detector beat the hull past break-even, while imperfect error detection, intermediate hull vertices, or per-image cost variation require headroom below it.

\paragraph{The idealized break-even bound holds across per-image costs and partial credit.}
Across all 20 main pairs (\cref{tab:mechanism}), \(b_1\) lies on the upper convex hull, and exact per-image token cost differs from \(c_{b_0} + e\, c_{b_1}\) by at most 9.1\%. The idealized error detector beats the hull on all 20 pairs (by at least 1.53 points on the 15 pairs below break-even), and our cascade beats the hull on 13 of those 15. On percentage-scaled Qwen2.5-VL-7B InfographicVQA (\cref{tab:main_full}), escalations concentrate on smaller native images whose \(b_1\) cost averages roughly half of the 2,417-token benchmark mean, unlike the other four Qwen2.5-VL-7B pairs. Realized cascade cost is 1,428 visual tokens versus 1,592 under uniform \(c_{b_0} + r\, c_{b_1}\). Evaluating its 73.17 score against the hull at 1,592 tokens trims the +1.76 margin to +0.77 points, so cost selection contributes roughly half of that gain while leaving the uniform-cost margin positive. On TextVQA and DocVQA, 24\% to 58\% of wrong \(b_0\) answers carry partial credit, and 72\% to 100\% of fixed answers across the 20 main pairs reach full credit.

\subsection{Gain decomposition and range restriction}
\label{sec:app_decomp}

\begin{figure}[!t]
  \centering
  \includegraphics[width=\columnwidth]{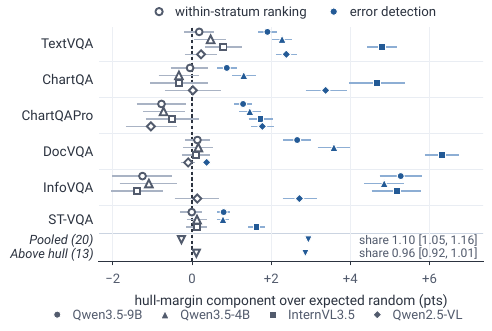}
  \caption{\textbf{Error detection accounts for the confidence cascade's matched-count margin gain over random escalation.} Across all 23 free-form pairs (\cref{tab:decomposition}, four-model markers keyed below, 95\% bootstrap intervals), error detection is positive on every pair (+0.37 to +6.32 points on the 20 main pairs), whereas within-stratum ranking by \(u_{b_0}\) sits near or below zero on most pairs ($-$1.39 to +0.79 points, pooled +2.94 vs.\ $-$0.27 on the 20 main pairs).}
  \label{fig:decomposition}
\end{figure}

\begin{table*}[t]
  \caption{Gain decomposition at escalation count \(K\) (error precision \(K_w / K\)) and range-restriction reweighting across all 23 free-form pairs. Columns split hull-margin gains over expected random escalation into error detection (\(K_w\) random wrong and \(K_r\) random right \(b_0\) answers) and within-stratum ranking, followed by wrong- and right-answer score splits, reweighted fixability AUROC, and pooled means.}
  \label{tab:decomposition}
  \centering\scriptsize
  \setlength{\tabcolsep}{2.5pt}
  \begin{tabular*}{\textwidth}{@{\extracolsep{\fill}}llc>{\columncolor{white}[2pt][3pt]}r@{\extracolsep{0pt}\hspace{3pt}}>{\columncolor{white}[0pt][2pt]}l@{\extracolsep{\fill}\hspace{\tabcolsep}}>{\columncolor{white}[2pt][3pt]}r@{\extracolsep{0pt}\hspace{3pt}}>{\columncolor{white}[0pt][2pt]}l@{\extracolsep{\fill}\hspace{\tabcolsep}}>{\columncolor{white}[2pt][3pt]}r@{\extracolsep{0pt}\hspace{3pt}}>{\columncolor{white}[0pt][2pt]}l@{\extracolsep{\fill}\hspace{\tabcolsep}}c>{\columncolor{white}[2pt][3pt]}r@{\extracolsep{0pt}\hspace{3pt}}>{\columncolor{white}[0pt][0pt]}l@{}}
\toprule
 &  &  & \multicolumn{2}{c}{Cascade $-$ random} & \multicolumn{2}{c}{Error detection} & \multicolumn{2}{c}{Within-stratum} & \begin{tabular}{@{}c@{}}wrong / right \\ (score)\end{tabular} & \multicolumn{2}{c}{Reweighted fix AUROC} \\
\cmidrule(lr){4-5} \cmidrule(lr){6-7} \cmidrule(lr){8-9} \cmidrule(lr){11-12}
Model & Benchmark & $K$ (prec.) & \multicolumn{2}{c}{margin (pts)} & \multicolumn{2}{c}{margin (pts)} & \multicolumn{2}{c}{margin (pts)} & pts & \multicolumn{2}{c}{to all-query $u_{b_0}$} \\
\midrule
Qwen3.5-9B & TextVQA & 753 (0.80) & \cellcolor{abovebg}$+$2.09 & \cellcolor{abovebg}{\scriptsize [$+$1.62, $+$2.55]} & \cellcolor{abovebg}$+$1.91 & \cellcolor{abovebg}{\scriptsize [$+$1.67, $+$2.14]} & $+$0.18 & {\scriptsize [$-$0.20, $+$0.57]} & $+$0.72 / $-$0.54 & 0.686 & {\scriptsize [0.641, 0.729]} \\
 & ChartQA & 199 (0.59) & \cellcolor{abovebg}$+$0.83 & \cellcolor{abovebg}{\scriptsize [$+$0.27, $+$1.39]} & \cellcolor{abovebg}$+$0.88 & \cellcolor{abovebg}{\scriptsize [$+$0.64, $+$1.15]} & $-$0.05 & {\scriptsize [$-$0.53, $+$0.42]} & $+$0.34 / $-$0.39 & 0.764 & {\scriptsize [0.679, 0.844]} \\
 & ChartQAPro & 462 (0.90) & $+$0.52 & {\scriptsize [$-$0.13, $+$1.15]} & \cellcolor{abovebg}$+$1.29 & \cellcolor{abovebg}{\scriptsize [$+$1.07, $+$1.52]} & \cellcolor{belowbg}$-$0.77 & \cellcolor{belowbg}{\scriptsize [$-$1.39, $-$0.15]} & $-$0.18 / $-$0.58 & 0.558 & {\scriptsize [0.501, 0.616]} \\
 & DocVQA & 940 (0.74) & \cellcolor{abovebg}$+$2.79 & \cellcolor{abovebg}{\scriptsize [$+$2.33, $+$3.27]} & \cellcolor{abovebg}$+$2.66 & \cellcolor{abovebg}{\scriptsize [$+$2.30, $+$3.01]} & $+$0.14 & {\scriptsize [$-$0.18, $+$0.46]} & $+$0.33 / $-$0.19 & 0.528 & {\scriptsize [0.459, 0.593]} \\
 & InfoVQA & 915 (0.90) & \cellcolor{abovebg}$+$4.02 & \cellcolor{abovebg}{\scriptsize [$+$3.12, $+$4.92]} & \cellcolor{abovebg}$+$5.27 & \cellcolor{abovebg}{\scriptsize [$+$4.74, $+$5.80]} & \cellcolor{belowbg}$-$1.25 & \cellcolor{belowbg}{\scriptsize [$-$2.01, $-$0.51]} & $-$0.74 / $-$0.49 & 0.497 & {\scriptsize [0.440, 0.556]} \\
 & ST-VQA & 807 (0.66) & \cellcolor{abovebg}$+$0.79 & \cellcolor{abovebg}{\scriptsize [$+$0.44, $+$1.13]} & \cellcolor{abovebg}$+$0.80 & \cellcolor{abovebg}{\scriptsize [$+$0.64, $+$0.97]} & $-$0.01 & {\scriptsize [$-$0.29, $+$0.25]} & $+$0.22 / $-$0.22 & 0.650 & {\scriptsize [0.589, 0.711]} \\
\groupline
Qwen3.5-4B & TextVQA & 741 (0.85) & \cellcolor{abovebg}$+$2.74 & \cellcolor{abovebg}{\scriptsize [$+$2.22, $+$3.23]} & \cellcolor{abovebg}$+$2.27 & \cellcolor{abovebg}{\scriptsize [$+$2.02, $+$2.53]} & \cellcolor{abovebg}$+$0.47 & \cellcolor{abovebg}{\scriptsize [$+$0.05, $+$0.87]} & $+$0.98 / $-$0.51 & 0.696 & {\scriptsize [0.637, 0.749]} \\
 & ChartQA & 259 (0.65) & \cellcolor{abovebg}$+$0.98 & \cellcolor{abovebg}{\scriptsize [$+$0.39, $+$1.59]} & \cellcolor{abovebg}$+$1.31 & \cellcolor{abovebg}{\scriptsize [$+$1.02, $+$1.62]} & $-$0.33 & {\scriptsize [$-$0.84, $+$0.18]} & $+$0.05 / $-$0.38 & 0.765 & {\scriptsize [0.701, 0.820]} \\
 & ChartQAPro & 772 (0.94) & \cellcolor{abovebg}$+$0.74 & \cellcolor{abovebg}{\scriptsize [$+$0.18, $+$1.32]} & \cellcolor{abovebg}$+$1.46 & \cellcolor{abovebg}{\scriptsize [$+$1.19, $+$1.74]} & \cellcolor{belowbg}$-$0.72 & \cellcolor{belowbg}{\scriptsize [$-$1.24, $-$0.18]} & $-$0.30 / $-$0.41 & 0.457 & {\scriptsize [0.367, 0.542]} \\
 & DocVQA & 1,110 (0.80) & \cellcolor{abovebg}$+$3.74 & \cellcolor{abovebg}{\scriptsize [$+$3.16, $+$4.31]} & \cellcolor{abovebg}$+$3.59 & \cellcolor{abovebg}{\scriptsize [$+$3.17, $+$3.99]} & $+$0.16 & {\scriptsize [$-$0.23, $+$0.53]} & $+$0.44 / $-$0.28 & 0.572 & {\scriptsize [0.515, 0.627]} \\
 & InfoVQA & 1,064 (0.90) & \cellcolor{abovebg}$+$3.76 & \cellcolor{abovebg}{\scriptsize [$+$2.85, $+$4.64]} & \cellcolor{abovebg}$+$4.85 & \cellcolor{abovebg}{\scriptsize [$+$4.35, $+$5.36]} & \cellcolor{belowbg}$-$1.09 & \cellcolor{belowbg}{\scriptsize [$-$1.83, $-$0.37]} & $-$0.52 / $-$0.57 & 0.533 & {\scriptsize [0.480, 0.581]} \\
 & ST-VQA & 722 (0.79) & \cellcolor{abovebg}$+$0.91 & \cellcolor{abovebg}{\scriptsize [$+$0.60, $+$1.23]} & \cellcolor{abovebg}$+$0.78 & \cellcolor{abovebg}{\scriptsize [$+$0.63, $+$0.94]} & $+$0.13 & {\scriptsize [$-$0.13, $+$0.38]} & $+$0.21 / $-$0.11 & 0.612 & {\scriptsize [0.551, 0.673]} \\
\groupline
InternVL3.5-8B & TextVQA & 1,724 (0.82) & \cellcolor{abovebg}$+$5.59 & \cellcolor{abovebg}{\scriptsize [$+$4.99, $+$6.17]} & \cellcolor{abovebg}$+$4.79 & \cellcolor{abovebg}{\scriptsize [$+$4.43, $+$5.17]} & \cellcolor{abovebg}$+$0.79 & \cellcolor{abovebg}{\scriptsize [$+$0.33, $+$1.25]} & $+$1.41 / $-$0.62 & 0.668 & {\scriptsize [0.625, 0.706]} \\
 & ChartQA & 561 (0.58) & \cellcolor{abovebg}$+$4.35 & \cellcolor{abovebg}{\scriptsize [$+$3.36, $+$5.34]} & \cellcolor{abovebg}$+$4.67 & \cellcolor{abovebg}{\scriptsize [$+$3.96, $+$5.39]} & $-$0.33 & {\scriptsize [$-$1.06, $+$0.41]} & $+$0.35 / $-$0.73 & 0.624 & {\scriptsize [0.546, 0.697]} \\
 & ChartQAPro & 1,313 (0.80) & \cellcolor{abovebg}$+$1.23 & \cellcolor{abovebg}{\scriptsize [$+$0.53, $+$1.93]} & \cellcolor{abovebg}$+$1.73 & \cellcolor{abovebg}{\scriptsize [$+$1.43, $+$2.05]} & $-$0.50 & {\scriptsize [$-$1.16, $+$0.19]} & $+$0.72 / $-$1.26 & 0.549 & {\scriptsize [0.505, 0.594]} \\
 & DocVQA & 3,634 (0.80) & \cellcolor{abovebg}$+$6.42 & \cellcolor{abovebg}{\scriptsize [$+$5.86, $+$6.98]} & \cellcolor{abovebg}$+$6.32 & \cellcolor{abovebg}{\scriptsize [$+$5.88, $+$6.75]} & $+$0.10 & {\scriptsize [$-$0.25, $+$0.45]} & $+$0.27 / $-$0.20 & 0.508 & {\scriptsize [0.475, 0.544]} \\
 & InfoVQA & 2,078 (0.87) & \cellcolor{abovebg}$+$3.79 & \cellcolor{abovebg}{\scriptsize [$+$2.88, $+$4.67]} & \cellcolor{abovebg}$+$5.17 & \cellcolor{abovebg}{\scriptsize [$+$4.54, $+$5.79]} & \cellcolor{belowbg}$-$1.39 & \cellcolor{belowbg}{\scriptsize [$-$2.04, $-$0.73]} & $-$0.16 / $-$0.88 & 0.504 & {\scriptsize [0.465, 0.545]} \\
 & ST-VQA & 2,046 (0.62) & \cellcolor{abovebg}$+$1.75 & \cellcolor{abovebg}{\scriptsize [$+$1.40, $+$2.12]} & \cellcolor{abovebg}$+$1.63 & \cellcolor{abovebg}{\scriptsize [$+$1.42, $+$1.85]} & $+$0.12 & {\scriptsize [$-$0.14, $+$0.38]} & $+$0.45 / $-$0.32 & 0.636 & {\scriptsize [0.593, 0.681]} \\
\groupline
Qwen2.5-VL-7B & TextVQA & 868 (0.79) & \cellcolor{abovebg}$+$2.61 & \cellcolor{abovebg}{\scriptsize [$+$2.10, $+$3.12]} & \cellcolor{abovebg}$+$2.38 & \cellcolor{abovebg}{\scriptsize [$+$2.12, $+$2.66]} & $+$0.23 & {\scriptsize [$-$0.18, $+$0.63]} & $+$0.69 / $-$0.52 & 0.607 & {\scriptsize [0.563, 0.651]} \\
 & ChartQA & 352 (0.72) & \cellcolor{abovebg}$+$3.39 & \cellcolor{abovebg}{\scriptsize [$+$2.50, $+$4.28]} & \cellcolor{abovebg}$+$3.37 & \cellcolor{abovebg}{\scriptsize [$+$2.87, $+$3.90]} & $+$0.02 & {\scriptsize [$-$0.69, $+$0.73]} & $+$0.15 / $-$0.38 & 0.638 & {\scriptsize [0.552, 0.714]} \\
 & ChartQAPro & 693 (0.92) & \cellcolor{abovebg}$+$0.74 & \cellcolor{abovebg}{\scriptsize [$+$0.10, $+$1.43]} & \cellcolor{abovebg}$+$1.78 & \cellcolor{abovebg}{\scriptsize [$+$1.50, $+$2.07]} & \cellcolor{belowbg}$-$1.04 & \cellcolor{belowbg}{\scriptsize [$-$1.67, $-$0.38]} & $-$0.56 / $-$0.47 & 0.573 & {\scriptsize [0.526, 0.620]} \\
 & DocVQA & 292 (0.53) & \cellcolor{abovebg}$+$0.27 & \cellcolor{abovebg}{\scriptsize [$+$0.05, $+$0.50]} & \cellcolor{abovebg}$+$0.37 & \cellcolor{abovebg}{\scriptsize [$+$0.27, $+$0.48]} & $-$0.10 & {\scriptsize [$-$0.29, $+$0.09]} & $+$0.08 / $-$0.18 & 0.595 & {\scriptsize [0.506, 0.683]} \\
 & InfoVQA & 400 (0.89) & \cellcolor{abovebg}$+$2.85 & \cellcolor{abovebg}{\scriptsize [$+$2.18, $+$3.53]} & \cellcolor{abovebg}$+$2.71 & \cellcolor{abovebg}{\scriptsize [$+$2.29, $+$3.15]} & $+$0.13 & {\scriptsize [$-$0.44, $+$0.68]} & $-$0.28 / $-$0.20 & 0.613 & {\scriptsize [0.545, 0.679]} \\
\groupline
\multicolumn{2}{l}{\textit{Pooled, 20 main pairs}} & -- & $+$2.67 &  & $+$2.94 &  & $-$0.27 &  & \multicolumn{3}{r}{\textcolor{muted}{\scriptsize error-det.\ share:}\ 1.10\ {\scriptsize [1.05, 1.16]}} \\
\multicolumn{2}{l}{\textit{Pooled, 13 above-hull pairs}} & -- & $+$2.97 &  & $+$2.86 &  & $+$0.11 &  & \multicolumn{3}{r}{\textcolor{muted}{\scriptsize error-det.\ share:}\ 0.96\ {\scriptsize [0.92, 1.01]}} \\
\bottomrule
\end{tabular*}

\end{table*}

\paragraph{Error detection drives the cascade's gain over random routing.}
To measure how much of the cascade's advantage comes from finding wrong answers versus ranking fixes within them, \cref{fig:decomposition,tab:decomposition} insert an intermediate selector at escalation count \(K = K_w + K_r\) that draws \(K_w\) wrong and \(K_r\) right \(b_0\) answers uniformly at random without using \(u_{b_0}\) inside either group. Against analytic expected random escalation, the cascade leads on 19 of 20 main pairs and sits level on Qwen3.5-9B ChartQAPro, whereas \cref{sec:app_tables} reports 17 of 20 against a single seeded draw. Error detection is positive on all 20 main pairs, while within-stratum ranking is positive on 2, level on 12, and negative on 6. Pooled across pairs, the +2.67-point margin gain combines +2.94 from error detection and $-$0.27 from ranking, corresponding to an error-detection share of 1.10 (0.96 across the 13 above-hull pairs). Per-image token variation shifts hull-margin gains relative to raw accuracy gains by at most 0.08 points on 17 main pairs and averages +0.04 points overall (+2.63 in pooled accuracy). Among right answers, higher-\(u_{b_0}\) escalations break more often than random right answers on every pair. Among wrong answers, apparent ranking gains on the four TextVQA pairs turn slightly negative once stratified post hoc by initial \(s_{b_0}\) credit level, because \(u_{b_0}\) tracks initial error severity across partial-credit levels instead of fixability within them.

\paragraph{Range restriction does not account for weak fixability ranking.}
Conditioning on wrong answers narrows \(u_{b_0}\) only modestly, retaining 72\% to 95\% of its all-query rank standard deviation across the 20 main pairs. Reweighting wrong answers back to each pair's all-query \(u_{b_0}\) distribution (\cref{tab:decomposition}) clears 0.70 fixability AUROC on only 2 of 20 pairs (both Qwen3.5 ChartQA runs). Moreover, wrong answers in the upper-\(u_{b_0}\) half have lower fixability AUROC than those in the lower half on 12 of 20 pairs (level on 8). Discrimination weakens where uncertainty is highest, ruling out simple range truncation.

\subsection{Stricter fix definitions, 27B model, and rungs}
\label{sec:app_fixdefs}

\begin{table*}[t]
  \caption{Fixability ranking across non-resolution interventions, comparing Qwen3.5-4B's \(b_0\) uncertainty for 9B fixes at \(b_0\) (upper rows) and Qwen3.5-9B's direct uncertainty for ChartQAPro reasoning fixes (bottom row) against \(b_1\) fixes. Columns report wrong-\(b_0\) counts, intervention and \(b_1\) fix counts, fix-set overlap as a share of 9B fixes, wrong-answer fixability AUROCs, and their difference.}
  \label{tab:otherfixes}
  \centering\footnotesize
  \begin{tabular}{@{}llrcc>{\columncolor{white}[2pt][3pt]}r@{\extracolsep{0pt}\hspace{3pt}}>{\columncolor{white}[0pt][2pt]}l@{\hspace{2\tabcolsep}}>{\columncolor{white}[2pt][3pt]}r@{\extracolsep{0pt}\hspace{3pt}}>{\columncolor{white}[0pt][2pt]}l@{\hspace{2\tabcolsep}}>{\columncolor{white}[2pt][3pt]}r@{\extracolsep{0pt}\hspace{3pt}}>{\columncolor{white}[0pt][0pt]}l@{}}
\toprule
 &  &  & \begin{tabular}{@{}c@{}}fixed by \\ interv.\ / $b_1$\end{tabular} &  & \multicolumn{2}{c}{AUROC, interv.} & \multicolumn{2}{c}{AUROC, $b_1$} & \multicolumn{2}{c}{interv.\ $-$ $b_1$} \\
\cmidrule(lr){6-7} \cmidrule(lr){8-9} \cmidrule(lr){10-11}
Intervention & Benchmark & wrong &  & overlap & \multicolumn{2}{c}{among wrong} & \multicolumn{2}{c}{among wrong} & \multicolumn{2}{c}{difference} \\
\midrule
4B $\to$ 9B (at $b_0$) & TextVQA & 1,646 & 545 / 549 & 0.55 & 0.516 & {\scriptsize [0.488, 0.544]} & 0.607 & {\scriptsize [0.579, 0.637]} & \cellcolor{belowbg}$-$0.091 & \cellcolor{belowbg}{\scriptsize [$-$0.125, $-$0.057]} \\
 & ChartQA & 439 & 142 / 86 & 0.43 & 0.476 & {\scriptsize [0.419, 0.534]} & 0.537 & {\scriptsize [0.474, 0.600]} & \cellcolor{belowbg}$-$0.061 & \cellcolor{belowbg}{\scriptsize [$-$0.125, $-$0.001]} \\
 & ChartQAPro & 1,363 & 340 / 103 & 0.12 & 0.529 & {\scriptsize [0.493, 0.566]} & 0.431 & {\scriptsize [0.389, 0.474]} & \cellcolor{abovebg}$+$0.098 & \cellcolor{abovebg}{\scriptsize [$+$0.043, $+$0.154]} \\
 & DocVQA & 1,758 & 901 / 1,208 & 0.82 & 0.513 & {\scriptsize [0.484, 0.544]} & 0.581 & {\scriptsize [0.548, 0.613]} & \cellcolor{belowbg}$-$0.067 & \cellcolor{belowbg}{\scriptsize [$-$0.100, $-$0.034]} \\
 & InfoVQA & 1,620 & 512 / 727 & 0.63 & 0.420 & {\scriptsize [0.388, 0.452]} & 0.472 & {\scriptsize [0.438, 0.506]} & \cellcolor{belowbg}$-$0.052 & \cellcolor{belowbg}{\scriptsize [$-$0.090, $-$0.015]} \\
\groupline
9B direct $\to$ CoT & ChartQAPro & 1,165 & 433 / -- & -- & 0.514 & {\scriptsize [0.479, 0.549]} & 0.517 & {\scriptsize [0.465, 0.569]} & $-$0.003 & {\scriptsize [$-$0.060, $+$0.053]} \\
\bottomrule
\end{tabular}

\end{table*}

\begin{table*}[t]
  \caption{Qwen3.8-27B-FP8 versus Qwen3.5-9B under identical prompts and pixel caps, reporting \(b_0 / b_1\) accuracy, wrong-\(b_0\) counts (with shared errors on \emph{27B~$-$~9B} difference rows), all-answer error AUROC, and wrong-answer fixability AUROC.}
  \label{tab:largermodel}
  \centering\footnotesize
  \begin{tabular}{@{}llcr>{\columncolor{white}[2pt][3pt]}r@{\extracolsep{0pt}\hspace{3pt}}>{\columncolor{white}[0pt][2pt]}l@{\hspace{2\tabcolsep}}>{\columncolor{white}[2pt][3pt]}r@{\extracolsep{0pt}\hspace{3pt}}>{\columncolor{white}[0pt][0pt]}l@{}}
\toprule
 &  & \begin{tabular}{@{}c@{}}accuracy \\ $b_0$ / $b_1$\end{tabular} & \begin{tabular}{@{}c@{}}wrong \\ at $b_0$\end{tabular} & \multicolumn{2}{c}{Error AUROC} & \multicolumn{2}{c}{Fixability AUROC} \\
\cmidrule(lr){5-6} \cmidrule(lr){7-8}
Benchmark & Model &  &  & \multicolumn{2}{c}{all answers} & \multicolumn{2}{c}{among wrong} \\
\midrule
TextVQA & Qwen3.8-27B-FP8 & 75.64 / 81.81 & 1,591 & 0.843 & {\scriptsize [0.831, 0.854]} & 0.589 & {\scriptsize [0.561, 0.617]} \\
 & Qwen3.5-9B & 77.65 / 81.74 & 1,516 & 0.819 & {\scriptsize [0.806, 0.831]} & 0.609 & {\scriptsize [0.579, 0.638]} \\
 & \textcolor{muted}{\hspace{0.6em}\textit{27B $-$ 9B}} & $-$2.01 / $+$0.08 & 1,163 both & \cellcolor{abovebg}$+$0.024 & \cellcolor{abovebg}{\scriptsize [$+$0.011, $+$0.037]} & $-$0.020 & {\scriptsize [$-$0.056, $+$0.016]} \\
\groupline
DocVQA & Qwen3.8-27B-FP8 & 81.77 / 91.79 & 1,789 & 0.851 & {\scriptsize [0.838, 0.862]} & 0.584 & {\scriptsize [0.552, 0.617]} \\
 & Qwen3.5-9B & 85.05 / 92.58 & 1,506 & 0.828 & {\scriptsize [0.813, 0.842]} & 0.573 & {\scriptsize [0.538, 0.606]} \\
 & \textcolor{muted}{\hspace{0.6em}\textit{27B $-$ 9B}} & $-$3.27 / $-$0.80 & 1,099 both & \cellcolor{abovebg}$+$0.023 & \cellcolor{abovebg}{\scriptsize [$+$0.007, $+$0.038]} & $+$0.011 & {\scriptsize [$-$0.028, $+$0.050]} \\
\bottomrule
\end{tabular}

\end{table*}

\begin{table}[!t]
  \caption{Descriptive accuracy of the 0.88 break-even ratio cutoff across our 20 main pairs and 55 other ordered resolution pairs on the four ladders. Predicting none above is right on 33 of 55.}
  \label{tab:rungs}
  \centering\footnotesize
  \setlength{\tabcolsep}{3.5pt}
  \begin{tabular}{@{}llcccc@{}}
\toprule
 &  & \multicolumn{3}{c}{Verdict} &  \\
\cmidrule(lr){3-5}
Pairs of resolutions & Prediction & above & level & below & right \\
\midrule
20 main pairs & above & 13 & 0 & 0 & 20 of 20 \\
 & not above & 0 & 4 & 3 &  \\
\groupline
55 further pairs & above & 20 & 14 & 4 & 35 of 55 \\
 & not above & 2 & 14 & 1 &  \\
\bottomrule
\end{tabular}

\end{table}

\paragraph{Stricter fix definitions and float tolerances leave fixability weak.}
Requiring full repair (\(s_{b_1}(x) = 1\)) keeps fixability AUROC within 0.40--0.62 across the 23 free-form pairs, leaving the 4 binary ChartQA runs unchanged and lowering 16 of the 19 graded-metric pairs by up to 0.10, with 3 level. Requiring a gain of at least 0.5 keeps fixability AUROC within 0.44--0.62 (shifting by $-$0.03 to +0.07), strictly below error AUROC on every pair. Applying a \(10^{-9}\) score-equality tolerance across all 23 pairs changes only four TextVQA fix labels from distinct float representations of 0.9. It shifts fixability AUROCs across \(u_{b_0}\) and the decoding-state probes, regressions, Q-Zoom gate, and self-reports in \cref{sec:app_probes,sec:app_netgain,sec:app_selfreport} by at most 0.0015, while \(u_{b_0}\) ties affect at most 0.0033\% of AUROC comparisons.

\paragraph{Weak fixability persists across non-pixel repairs and 27B scale.}
Uncertainty is equally uninformative for non-pixel interventions (\cref{tab:otherfixes}). Qwen3.5-4B's \(u_{b_0}\) ranks errors fixed by Qwen3.5-9B at 0.42--0.53 AUROC, trailing \(b_1\) fixability on four of five tasks, while Qwen3.5-9B's \(u_{b_0}\) ranks reasoning-mode ChartQAPro fixes at 0.514. Scaling up to Qwen3.8-27B-FP8 \cite{qwen38_2026} on TextVQA and DocVQA (\cref{tab:largermodel}, where model generation and FP8 quantization are confounded with size) lifts error AUROC by roughly 0.02 while leaving fixability AUROC indistinguishable on both own and shared errors.

\paragraph{The 0.88 break-even cutoff captures 20 of 22 above-hull pairs with 18 false positives.}
Main-pair break-even ratios span 0.23--0.80 above the hull versus 0.96--1.62 elsewhere (\cref{tab:mechanism}), with midpoint 0.88. We test this descriptive cutoff under the same calibration rule across all 55 remaining ordered pairs (\cref{tab:rungs}): 2 further shared-budget pairs on each of the 15 capped runs and 5 on each of the 5 Qwen2.5-VL-7B runs. It captures 20 of 22 above-hull pairs and gets 35 of 55 right versus 33 for none above. Fourteen of 18 false positives sit level with the hull, and all four below-hull cases skip an intermediate hull vertex omitted by \cref{eq:breakeven}.

\section{Additional and high-resolution benchmarks}
\label{sec:app_more}

Outside the 20 main pairs (\cref{sec:failures}), this appendix evaluates small-image benchmarks where most inputs fit below the \(b_0\) cap on five of six pairs (\cref{tab:heldout}) and high-resolution multiple-choice suites (\cref{tab:highresfull}). Skipping token-unchanged escalations lifts two ST-VQA pairs above the hull and the third to level, whereas multiple-choice option-text prompts and option-letter entropy never beat the hull.

\begin{table*}[t]
  \caption{ST-VQA and AI2D results under our two-part label-free scope check. Columns report cascade rate and hull margin, question share exceeding the \(b_0\) cap, scope status ($\ge$50\% gaining \(b_1\) tokens), ratio to calibration rate \(r^\star\), the rate test (passed between 5\% and \(1.5 r^\star\)), predicted verdict, cap-exceeding margin, post hoc margin skipping token-unchanged images, and oracle headroom.}
  \label{tab:heldout}
  \centering\scriptsize
  \setlength{\tabcolsep}{3.5pt}
  \begin{tabular*}{\textwidth}{@{\extracolsep{\fill}}llc>{\columncolor{white}[2pt][3pt]}r@{\extracolsep{0pt}\hspace{3pt}}>{\columncolor{white}[0pt][2pt]}l@{\extracolsep{\fill}\hspace{\tabcolsep}}ccccc>{\columncolor{white}[2pt][3pt]}r@{\extracolsep{0pt}\hspace{3pt}}>{\columncolor{white}[0pt][2pt]}l@{\extracolsep{\fill}\hspace{\tabcolsep}}>{\columncolor{white}[2pt][3pt]}r@{\extracolsep{0pt}\hspace{3pt}}>{\columncolor{white}[0pt][2pt]}l@{\extracolsep{\fill}\hspace{\tabcolsep}}c@{}}
\toprule
 &  & \multicolumn{3}{c}{Cascade} & \multicolumn{5}{c}{Label-free criterion} & \multicolumn{2}{c}{Exceeding $b_0$ cap} & \multicolumn{2}{c}{Skip token-unchanged} &  \\
\cmidrule(lr){3-5} \cmidrule(lr){6-10} \cmidrule(lr){11-12} \cmidrule(lr){13-14}
Model & Benchmark & rate & \multicolumn{2}{c}{margin over hull} & \begin{tabular}{@{}c@{}}share \\ $>$ cap\end{tabular} & in scope & \begin{tabular}{@{}c@{}}rate \\ $/\,r^\star$\end{tabular} & rate test & prediction & \multicolumn{2}{c}{margin on subset} & \multicolumn{2}{c}{post hoc margin} & \begin{tabular}{@{}c@{}}oracle \\ $-$ hull\end{tabular} \\
\midrule
Qwen3.5-9B & ST-VQA & 0.194 & \cellcolor{belowbg}$-$0.40 & \cellcolor{belowbg}{\scriptsize [$-$0.77, $-$0.03]} & 0.434 & no & 1.29 & yes & out of scope & $+$0.32 & {\scriptsize [$-$0.33, $+$0.96]} & $+$0.13 & {\scriptsize [$-$0.15, $+$0.40]} & 2.15 \\
 & AI2D & 0.023 & $+$0.04 & {\scriptsize [$-$0.15, $+$0.25]} & 0.442 & no & 0.16 & no & out of scope & $+$0.13 & {\scriptsize [$-$0.32, $+$0.59]} & $+$0.06 & {\scriptsize [$-$0.14, $+$0.26]} & 1.51 \\
\groupline
Qwen3.5-4B & ST-VQA & 0.174 & $-$0.02 & {\scriptsize [$-$0.37, $+$0.35]} & 0.434 & no & 1.16 & yes & out of scope & \cellcolor{abovebg}$+$0.99 & \cellcolor{abovebg}{\scriptsize [$+$0.36, $+$1.62]} & \cellcolor{abovebg}$+$0.42 & \cellcolor{abovebg}{\scriptsize [$+$0.14, $+$0.69]} & 2.18 \\
 & AI2D & 0.012 & $+$0.04 & {\scriptsize [$-$0.13, $+$0.21]} & 0.442 & no & 0.08 & no & out of scope & $+$0.08 & {\scriptsize [$-$0.29, $+$0.46]} & $+$0.04 & {\scriptsize [$-$0.13, $+$0.21]} & 1.30 \\
\groupline
InternVL3.5-8B & ST-VQA & 0.492 & $-$0.18 & {\scriptsize [$-$0.45, $+$0.09]} & 0.441 & no & 1.64 & no & out of scope & \cellcolor{abovebg}$+$2.05 & \cellcolor{abovebg}{\scriptsize [$+$1.44, $+$2.65]} & \cellcolor{abovebg}$+$0.90 & \cellcolor{abovebg}{\scriptsize [$+$0.63, $+$1.18]} & 9.55 \\
 & AI2D & 0.096 & \cellcolor{abovebg}\textbf{\boldmath $+$0.39} & \cellcolor{abovebg}{\scriptsize [$+$0.03, $+$0.77]} & 0.562 & yes & 0.32 & yes & above & \cellcolor{abovebg}$+$0.73 & \cellcolor{abovebg}{\scriptsize [$+$0.07, $+$1.43]} & \cellcolor{abovebg}$+$0.41 & \cellcolor{abovebg}{\scriptsize [$+$0.04, $+$0.79]} & 3.96 \\
\bottomrule
\end{tabular*}

\end{table*}

\begin{table*}[t]
  \caption{High-resolution multiple-choice results on extended ladders (up to 4,194,304 pixels on Qwen3.5 and 24 tiles on InternVL3.5-8B). Columns report accuracy and visual tokens at \(b_0\) and \(b_{\max}\), oracle headroom over the hull, overall fix AUROC of \(u_{b_0}\) for \(b_{\max}\) fixes across all answers, escalation rate at \(\tau\) (0\% on Qwen3.5-9B V*Bench), and hull margins when escalating to \(b_1\) or \(b_{\max}\).}
  \label{tab:highresfull}
  \centering\scriptsize
  \begin{tabular*}{\textwidth}{@{\extracolsep{\fill}}llccrrccc>{\columncolor{white}[2pt][3pt]}r@{\extracolsep{0pt}\hspace{3pt}}>{\columncolor{white}[0pt][2pt]}l@{\extracolsep{\fill}\hspace{\tabcolsep}}>{\columncolor{white}[2pt][3pt]}r@{\extracolsep{0pt}\hspace{3pt}}>{\columncolor{white}[0pt][0pt]}l@{}}
\toprule
 &  & \multicolumn{2}{c}{Accuracy} & \multicolumn{2}{c}{Visual tokens} &  &  &  & \multicolumn{4}{c}{Margin over the hull} \\
\cmidrule(lr){3-4} \cmidrule(lr){5-6} \cmidrule(lr){10-13}
Model & Benchmark & $b_0$ & $b_{\max}$ & $b_0$ & $b_{\max}$ & \begin{tabular}{@{}c@{}}oracle \\ $-$ hull\end{tabular} & AUROC & rate & \multicolumn{2}{c}{cascade} & \multicolumn{2}{c}{escalation to $b_{\max}$} \\
\midrule
Qwen3.5-9B & V*Bench & 60.73 & 85.86 & 245 & 3,328 & 7.80 & 0.655 & 0.000 & $+$0.00 & {\scriptsize [$+$0.00, $+$0.00]} & $+$0.00 & {\scriptsize [$+$0.00, $+$0.00]} \\
 & HR-Bench 4K & 58.88 & 75.88 & 251 & 4,053 & 10.65 & 0.694 & 0.037 & $+$0.69 & {\scriptsize [$-$0.03, $+$1.53]} & $-$1.84 & {\scriptsize [$-$3.87, $+$0.06]} \\
 & HR-Bench 8K & 51.88 & 69.38 & 234 & 4,014 & 11.22 & 0.594 & 0.029 & $+$0.13 & {\scriptsize [$-$0.56, $+$1.03]} & \cellcolor{belowbg}$-$2.92 & \cellcolor{belowbg}{\scriptsize [$-$4.71, $-$1.15]} \\
\groupline
Qwen3.5-4B & V*Bench & 57.59 & 79.06 & 245 & 3,328 & 9.50 & 0.614 & 0.037 & $+$0.10 & {\scriptsize [$-$0.69, $+$1.30]} & $-$2.06 & {\scriptsize [$-$5.17, $+$1.09]} \\
 & HR-Bench 4K & 58.13 & 74.88 & 251 & 4,053 & 11.63 & 0.683 & 0.031 & $-$0.55 & {\scriptsize [$-$1.25, $+$0.01]} & \cellcolor{belowbg}$-$2.11 & \cellcolor{belowbg}{\scriptsize [$-$4.05, $-$0.23]} \\
 & HR-Bench 8K & 49.38 & 69.25 & 234 & 4,014 & 11.79 & 0.597 & 0.048 & $-$0.50 & {\scriptsize [$-$1.09, $+$0.10]} & \cellcolor{belowbg}$-$4.51 & \cellcolor{belowbg}{\scriptsize [$-$7.14, $-$1.77]} \\
\groupline
InternVL3.5-8B & V*Bench & 51.83 & 81.15 & 256 & 5,885 & 13.63 & 0.570 & 0.257 & $+$0.89 & {\scriptsize [$-$2.72, $+$4.48]} & \cellcolor{belowbg}$-$7.91 & \cellcolor{belowbg}{\scriptsize [$-$13.56, $-$2.45]} \\
 & HR-Bench 4K & 50.62 & 68.75 & 256 & 4,498 & 13.58 & 0.656 & 0.306 & $+$1.01 & {\scriptsize [$-$1.09, $+$3.34]} & \cellcolor{belowbg}$-$3.74 & \cellcolor{belowbg}{\scriptsize [$-$7.44, $-$0.07]} \\
 & HR-Bench 8K & 47.38 & 70.00 & 256 & 5,741 & 14.72 & 0.616 & 0.334 & $+$0.43 & {\scriptsize [$-$1.80, $+$2.71]} & \cellcolor{belowbg}$-$5.35 & \cellcolor{belowbg}{\scriptsize [$-$10.43, $-$0.38]} \\
\bottomrule
\end{tabular*}

\end{table*}

\subsection{ST-VQA and AI2D scope and token growth}
\label{sec:app_stvai2d}

\paragraph{Our two-part label-free rule flags out-of-scope small-image tasks.}
Before evaluating ST-VQA and AI2D, we pre-specified a two-part label-free rule (\cref{tab:heldout}). It predicts a positive margin when at least half of a pair's questions gain visual tokens at \(b_1\) and \(\tau\) escalates between 5\% of queries and \(1.5 r^\star\) (read off the 20 main pairs). Only InternVL3.5-8B on AI2D passes both checks, and it is the sole pair above the hull, though six pairs with one in-scope positive cannot statistically validate the rule.

\paragraph{Skipping token-unchanged images lifts ST-VQA verdicts.}
Processor token counts at \(b_1\) are known before encoding, and across all 13,252 token-unchanged instances \(b_0\) and \(b_1\) produce identical scores. Skipping token-unchanged queries post hoc avoids paying twice for identical inputs and leaves all 20 main-pair verdicts unchanged, shifting margins by at most +0.16 points where 83\%--100\% of queries grow at \(b_1\). On ST-VQA, the same rule lifts Qwen3.5-9B to level and the other two models above the hull (\cref{tab:heldout}).

\subsection{High-resolution multiple-choice ablations}
\label{sec:app_hrmc}

\paragraph{Closed option sets cap answer NLL and dilute error precision.}
Queries in \cref{tab:highresfull} offer \(K = 4\) choices on HR-Bench and \(K \in \{2, 4\}\) on V*Bench. Whenever next-token probability concentrates on the \(K\) option letters in a single-letter reply, the modal choice satisfies \(p_{\max} \ge 1/K \ge 0.25\) and \(u_{b_0} \le \ln K \le \ln 4 \approx 1.39\). That upper bound falls below Qwen3.5's free-form calibration thresholds (\(\tau = 1.446\) and \(1.540\)) unless mass leaks to other tokens or longer replies. Random guesses on unreadable \(b_0\) images also receive full credit \(1/K\) of the time (25\% or 50\%) despite flat option probabilities, diluting error precision across fixed escalation rates.

\paragraph{Option-text prompts and option-letter entropy still miss the hull.}
Beyond those baseline runs, neither option-text prompting nor option-letter entropy lifts any high-resolution multiple-choice pair above the hull. Across the six Qwen3.5-9B and InternVL3.5-8B pairs tested, asking for option text still elicits letter-initial replies on most queries, and removing option letters altogether shifts V*Bench accuracy by at most 3.1 points without beating the hull. Across all nine pairs, Shannon entropy over option letters from top-5 first-token probabilities slightly raises \(b_{\max}\)-fix AUROC on seven pairs and exceeds \(u_{b_0}\)'s margin by 1.05 to 1.59 points near the cascade's rate on three pairs (without paired intervals). Even so, neither signal beats the hull at any fixed rate from 5\% to 50\%.

\section{Reasoning mode and question paraphrases}
\label{sec:app_reasoning}

Here we test how enabling chain-of-thought reasoning (\cref{sec:limitations}) and rephrasing input questions affect the cascade. Reasoning shifts answer-length calibration across benchmarks while leaving the cascade on the thinking hull, and question paraphrasing preserves positive cascade margins.

\subsection{Chain-of-thought reasoning mode}
\label{sec:app_cot}

\begin{table*}[t]
  \caption{Upsampled low-resolution image control behind \cref{fig:why}. Columns report accuracy at \(b_0\), native \(b_1\), and the upsampled \(b_0\) image (\(s_{\text{up}}\)), native minus upsampled accuracy, reached gain share \(R = (s_{\text{up}} - s_{b_0}) / (s_{b_1} - s_{b_0})\), the fraction of \(b_1\) fixes reproduced at \(s_{\text{up}}(x) \ge s_{b_1}(x)\), and fixability AUROCs of \(u_{b_0}\) for upsampled versus native \(b_1\) fixes. V*Bench rows substitute \(b_{\max}\) for \(b_1\).}
  \label{tab:pixels}
  \centering\footnotesize
  \setlength{\tabcolsep}{4pt}
  \begin{tabular}{@{}llccc>{\columncolor{white}[2pt][3pt]}r@{\extracolsep{0pt}\hspace{3pt}}>{\columncolor{white}[0pt][2pt]}l@{\hspace{2\tabcolsep}}>{\columncolor{white}[2pt][3pt]}r@{\extracolsep{0pt}\hspace{3pt}}>{\columncolor{white}[0pt][2pt]}l@{\hspace{2\tabcolsep}}ccc@{}}
\toprule
 &  & \multicolumn{3}{c}{Accuracy} & \multicolumn{2}{c}{Native $-$ upsampled} & \multicolumn{2}{c}{Reached share $R$} & \begin{tabular}{@{}c@{}}$b_1$ fixes \\ reproduced\end{tabular} & \multicolumn{2}{c}{Fixability AUROC of $u_{b_0}$} \\
\cmidrule(lr){3-5} \cmidrule(lr){6-7} \cmidrule(lr){8-9} \cmidrule(lr){11-12}
Model & Benchmark & $b_0$ & $b_1$ & upsampled & \multicolumn{2}{c}{points} & \multicolumn{2}{c}{of the gain} &  & upsampled & $b_1$ \\
\midrule
Qwen3.5-9B & TextVQA & 77.65 & 81.74 & 81.51 & $+$0.23 & {\scriptsize [$-$0.37, $+$0.82]} & 0.94 & {\scriptsize [0.81, 1.10]} & 0.76 & 0.597 & 0.609 \\
 & ChartQA & 80.62 & 82.81 & 81.93 & \cellcolor{abovebg}\textbf{\boldmath $+$0.89} & \cellcolor{abovebg}{\scriptsize [$+$0.05, $+$1.71]} & 0.60 & {\scriptsize [0.17, 0.97]} & 0.75 & 0.600 & 0.617 \\
 & DocVQA & 85.05 & 92.58 & 91.75 & \cellcolor{abovebg}\textbf{\boldmath $+$0.84} & \cellcolor{abovebg}{\scriptsize [$+$0.36, $+$1.32]} & 0.89 & {\scriptsize [0.83, 0.95]} & 0.78 & 0.557 & 0.573 \\
 & InfoVQA & 56.12 & 71.90 & 68.75 & \cellcolor{abovebg}\textbf{\boldmath $+$3.15} & \cellcolor{abovebg}{\scriptsize [$+$1.74, $+$4.55]} & 0.80 & {\scriptsize [0.72, 0.88]} & 0.65 & 0.464 & 0.475 \\
 & V*Bench & 60.73 & 85.86 & 76.96 & \cellcolor{abovebg}\textbf{\boldmath $+$8.90} & \cellcolor{abovebg}{\scriptsize [$+$4.19, $+$13.61]} & 0.65 & {\scriptsize [0.47, 0.81]} & 0.69 & -- & -- \\
\groupline
Qwen3.5-4B & TextVQA & 74.62 & 79.86 & 79.34 & $+$0.52 & {\scriptsize [$-$0.10, $+$1.14]} & 0.90 & {\scriptsize [0.79, 1.02]} & 0.74 & 0.596 & 0.607 \\
 & ChartQA & 77.14 & 79.32 & 79.38 & $-$0.05 & {\scriptsize [$-$0.99, $+$0.88]} & 1.02 & {\scriptsize [0.60, 1.66]} & 0.78 & 0.495 & 0.537 \\
 & DocVQA & 81.14 & 90.47 & 89.71 & \cellcolor{abovebg}\textbf{\boldmath $+$0.77} & \cellcolor{abovebg}{\scriptsize [$+$0.15, $+$1.35]} & 0.92 & {\scriptsize [0.86, 0.98]} & 0.75 & 0.552 & 0.581 \\
 & InfoVQA & 50.89 & 65.45 & 63.18 & \cellcolor{abovebg}\textbf{\boldmath $+$2.27} & \cellcolor{abovebg}{\scriptsize [$+$0.94, $+$3.57]} & 0.84 & {\scriptsize [0.77, 0.93]} & 0.63 & 0.456 & 0.472 \\
\groupline
InternVL3.5-8B & TextVQA & 63.29 & 75.33 & 73.06 & \cellcolor{abovebg}\textbf{\boldmath $+$2.26} & \cellcolor{abovebg}{\scriptsize [$+$1.55, $+$3.02]} & 0.81 & {\scriptsize [0.76, 0.87]} & 0.72 & 0.535 & 0.570 \\
 & ChartQA & 70.83 & 84.22 & 83.02 & \cellcolor{abovebg}\textbf{\boldmath $+$1.20} & \cellcolor{abovebg}{\scriptsize [$+$0.36, $+$2.09]} & 0.91 & {\scriptsize [0.85, 0.97]} & 0.90 & 0.501 & 0.521 \\
 & DocVQA & 55.97 & 85.54 & 82.41 & \cellcolor{abovebg}\textbf{\boldmath $+$3.14} & \cellcolor{abovebg}{\scriptsize [$+$2.22, $+$4.10]} & 0.89 & {\scriptsize [0.86, 0.92]} & 0.75 & 0.494 & 0.505 \\
 & InfoVQA & 36.28 & 63.61 & 57.00 & \cellcolor{abovebg}\textbf{\boldmath $+$6.61} & \cellcolor{abovebg}{\scriptsize [$+$4.96, $+$8.31]} & 0.76 & {\scriptsize [0.70, 0.81]} & 0.62 & 0.470 & 0.494 \\
 & V*Bench & 51.83 & 81.15 & 68.59 & \cellcolor{abovebg}\textbf{\boldmath $+$12.57} & \cellcolor{abovebg}{\scriptsize [$+$6.28, $+$18.85]} & 0.57 & {\scriptsize [0.38, 0.76]} & 0.60 & -- & -- \\
\groupline
Qwen2.5-VL-7B & TextVQA & 76.19 & 81.64 & 81.15 & $+$0.48 & {\scriptsize [$-$0.08, $+$1.03]} & 0.91 & {\scriptsize [0.82, 1.01]} & 0.81 & 0.567 & 0.572 \\
 & ChartQA & 66.46 & 78.02 & 74.11 & \cellcolor{abovebg}\textbf{\boldmath $+$3.91} & \cellcolor{abovebg}{\scriptsize [$+$2.70, $+$5.19]} & 0.66 & {\scriptsize [0.56, 0.76]} & 0.74 & 0.497 & 0.512 \\
 & DocVQA & 94.14 & 94.65 & 94.66 & $-$0.00 & {\scriptsize [$-$0.28, $+$0.29]} & 1.01 & {\scriptsize [0.37, 2.29]} & 0.84 & 0.634 & 0.609 \\
 & InfoVQA & 70.30 & 77.42 & 76.70 & $+$0.72 & {\scriptsize [$-$0.08, $+$1.55]} & 0.90 & {\scriptsize [0.80, 1.01]} & 0.75 & 0.504 & 0.507 \\
\bottomrule
\end{tabular}

\end{table*}

\begin{table*}[t]
  \caption{Aspect-squashed upsampled control on InternVL3.5-8B across four text-rich benchmarks (upper rows), built directly from the processor's \(448 \times 448\) single-tile \(b_0\) output and compared against the aspect-preserving control of \cref{tab:pixels} (counting a fix as reproduced when \(s_{\text{up}}(x) \ge s_{b_1}(x)\)). Lower rows stratify InfographicVQA post hoc by original image elongation \(\max(W/H, H/W)\).}
  \label{tab:squashed}
  \centering\footnotesize
  \setlength{\tabcolsep}{3.5pt}
  \begin{tabular}{@{}lcccc>{\columncolor{white}[2pt][3pt]}r@{\extracolsep{0pt}\hspace{3pt}}>{\columncolor{white}[0pt][2pt]}l@{\hspace{2\tabcolsep}}>{\columncolor{white}[2pt][3pt]}r@{\extracolsep{0pt}\hspace{3pt}}>{\columncolor{white}[0pt][2pt]}l@{\hspace{2\tabcolsep}}ccc@{}}
\toprule
 & \multicolumn{4}{c}{Accuracy} & \multicolumn{2}{c}{Squashed $-$ aspect-kept} & \multicolumn{3}{c}{Reached share $R$} & \begin{tabular}{@{}c@{}}$b_1$ fixes \\ reproduced\end{tabular} & \begin{tabular}{@{}c@{}}$u_{b_0}$ fix \\ AUROC\end{tabular} \\
\cmidrule(lr){2-5} \cmidrule(lr){6-7} \cmidrule(lr){8-10}
Benchmark / stratum & $b_0$ & squashed & aspect-kept & $b_1$ & \multicolumn{2}{c}{points} & \multicolumn{2}{c}{squashed} & aspect-kept & sq.\ / asp. & squashed \\
\midrule
TextVQA & 63.29 & 72.64 & 73.06 & 75.33 & $-$0.42 & {\scriptsize [$-$0.95, $+$0.12]} & 0.78 & {\scriptsize [0.72, 0.83]} & 0.81 & 0.69 / 0.72 & 0.539 \\
ChartQA & 70.83 & 83.07 & 83.02 & 84.22 & $+$0.05 & {\scriptsize [$-$0.63, $+$0.74]} & 0.91 & {\scriptsize [0.85, 0.98]} & 0.91 & 0.89 / 0.90 & 0.502 \\
DocVQA & 55.97 & 82.40 & 82.41 & 85.54 & $-$0.01 & {\scriptsize [$-$0.68, $+$0.69]} & 0.89 & {\scriptsize [0.87, 0.92]} & 0.89 & 0.74 / 0.75 & 0.492 \\
InfoVQA & 36.28 & 50.16 & 57.00 & 63.61 & \cellcolor{belowbg}$-$6.84 & \cellcolor{belowbg}{\scriptsize [$-$8.40, $-$5.39]} & 0.51 & {\scriptsize [0.45, 0.57]} & 0.76 & 0.47 / 0.62 & 0.427 \\
\groupline
\multicolumn{12}{l}{\textbf{\textit{InfographicVQA by image elongation $\max(W/H,\,H/W)$ (post hoc, questions / images)}}} \\
1--1.5 (780 / 133) & 47.30 & 59.06 & 60.63 & 64.27 & $-$1.57 & {\scriptsize [$-$3.52, $+$0.29]} & 0.69 & {\scriptsize [0.54, 0.85]} & 0.79 & -- & -- \\
1.5--2 (485 / 89) & 40.13 & 50.01 & 50.38 & 54.92 & $-$0.37 & {\scriptsize [$-$3.09, $+$2.30]} & 0.67 & {\scriptsize [0.46, 0.87]} & 0.69 & -- & -- \\
2--4 (610 / 125) & 35.21 & 55.58 & 61.38 & 66.15 & \cellcolor{belowbg}$-$5.79 & \cellcolor{belowbg}{\scriptsize [$-$8.51, $-$3.18]} & 0.66 & {\scriptsize [0.54, 0.78]} & 0.85 & -- & -- \\
$\ge$4 (926 / 153) & 25.69 & 39.16 & 54.52 & 65.94 & \cellcolor{belowbg}$-$15.37 & \cellcolor{belowbg}{\scriptsize [$-$18.52, $-$12.42]} & 0.33 & {\scriptsize [0.25, 0.41]} & 0.72 & -- & -- \\
\bottomrule
\end{tabular}

\end{table*}

Enabling Qwen3.5-9B thinking mode (up to 1,024 reasoning tokens, averaging roughly 850 per query) raises ChartQAPro accuracy by 15 to 18 points at every resolution while adding generation cost omitted by our visual-token axis. Re-calibrating \(\tau\) on TextVQA reasoning-mode final answers escalates just 1.5\% of ChartQAPro queries because final answers run longer on TextVQA than on ChartQAPro (mean 15.8 vs.\ 3.7 tokens at \(b_0\)). That summed-NLL cascade fixes 7 answers, breaks none, and stays level with the reasoning-mode hull at 0.656 overall fix AUROC. Calibrating mean NLL instead restores escalation to 30.6\% while remaining level with the hull ($-$0.74 [$-$1.63, +0.13]).

\subsection{Question paraphrases}
\label{sec:app_paraphrase}
Rephrasing all TextVQA val questions with Qwen3.5-9B lowers Qwen2.5-VL-7B's fixed-resolution accuracy by 4.1 points at 25\% pixels and 4.9 points at 50\% pixels. Its escalation rate shifts modestly from 17.4\% to 18.6\%, and the cascade preserves a positive margin over the hull of those paraphrased passes (+2.04 points vs.\ +1.68 on the original questions, 95\% interval above zero).

\section{Upsampled and preprocessing controls}
\label{sec:app_pixels}

\begin{table*}[t]
  \caption{Score drops from \(b_0\) to \(b_1\) and illustrative fixability AUROC ceilings across the 20 main pairs, reporting fixed and broken (any score drop) counts, their ratio, equal-count and equal-rate flip ceilings, and observed \(u_{b_0}\) fixability AUROC. On TextVQA, \(b_1\) improves 9\%--17\% of all 5,000 queries, whereas 13\%--23\% improve at some higher budget on the full ladder (\cref{sec:intro}).}
  \label{tab:instability}
  \centering\footnotesize
  \begin{tabular}{@{}llrr>{\columncolor{white}[2pt][3pt]}r@{\extracolsep{0pt}\hspace{3pt}}>{\columncolor{white}[0pt][2pt]}l@{\hspace{2\tabcolsep}}ccc@{}}
\toprule
 &  &  &  & \multicolumn{2}{c}{Broken / fixed} & \multicolumn{2}{c}{Bound under flips} & \begin{tabular}{@{}c@{}}$u_{b_0}$ \\ AUROC\end{tabular} \\
\cmidrule(lr){5-6} \cmidrule(lr){7-8}
Model & Benchmark & fixed & broken & \multicolumn{2}{c}{ratio} & equal count & equal rate &  \\
\midrule
Qwen3.5-9B & TextVQA & 459 & 239 & 0.52 & {\scriptsize [0.44, 0.61]} & 0.74 & 0.92 & 0.609 \\
 & ChartQA & 71 & 29 & 0.41 & {\scriptsize [0.26, 0.61]} & 0.80 & 0.95 & 0.617 \\
 & ChartQAPro & 124 & 83 & 0.67 & {\scriptsize [0.51, 0.88]} & 0.67 & 0.56 & 0.517 \\
 & DocVQA & 985 & 186 & 0.19 & {\scriptsize [0.16, 0.22]} & 0.91 & 0.97 & 0.573 \\
 & InfoVQA & 742 & 176 & 0.24 & {\scriptsize [0.20, 0.28]} & 0.88 & 0.91 & 0.475 \\
\groupline
Qwen3.5-4B & TextVQA & 549 & 262 & 0.48 & {\scriptsize [0.41, 0.55]} & 0.76 & 0.92 & 0.607 \\
 & ChartQA & 86 & 44 & 0.51 & {\scriptsize [0.34, 0.74]} & 0.74 & 0.92 & 0.537 \\
 & ChartQAPro & 103 & 61 & 0.59 & {\scriptsize [0.42, 0.80]} & 0.70 & 0.50 & 0.431 \\
 & DocVQA & 1,208 & 246 & 0.20 & {\scriptsize [0.18, 0.23]} & 0.90 & 0.96 & 0.581 \\
 & InfoVQA & 727 & 182 & 0.25 & {\scriptsize [0.21, 0.30]} & 0.87 & 0.88 & 0.472 \\
\groupline
InternVL3.5-8B & TextVQA & 858 & 189 & 0.22 & {\scriptsize [0.19, 0.26]} & 0.89 & 0.95 & 0.570 \\
 & ChartQA & 297 & 40 & 0.13 & {\scriptsize [0.09, 0.18]} & 0.93 & 0.97 & 0.521 \\
 & ChartQAPro & 193 & 107 & 0.55 & {\scriptsize [0.44, 0.69]} & 0.72 & 0.50 & 0.513 \\
 & DocVQA & 2,631 & 201 & 0.08 & {\scriptsize [0.06, 0.09]} & 0.96 & 0.96 & 0.505 \\
 & InfoVQA & 1,107 & 166 & 0.15 & {\scriptsize [0.13, 0.18]} & 0.93 & 0.88 & 0.494 \\
\groupline
Qwen2.5-VL-7B & TextVQA & 525 & 220 & 0.42 & {\scriptsize [0.36, 0.49]} & 0.79 & 0.94 & 0.572 \\
 & ChartQA & 269 & 47 & 0.17 & {\scriptsize [0.12, 0.24]} & 0.91 & 0.96 & 0.512 \\
 & ChartQAPro & 152 & 83 & 0.55 & {\scriptsize [0.41, 0.71]} & 0.73 & 0.55 & 0.507 \\
 & DocVQA & 195 & 121 & 0.62 & {\scriptsize [0.49, 0.78]} & 0.69 & 0.97 & 0.609 \\
 & InfoVQA & 391 & 126 & 0.32 & {\scriptsize [0.26, 0.39]} & 0.84 & 0.93 & 0.507 \\
\bottomrule
\end{tabular}

\end{table*}

\begin{table*}[t]
  \caption{Same-budget resampling sensitivity at \(b_0\) across 12 text-rich pairs. Columns report second-view and \(b_1\) oracle headroom over \(b_0\) with their ratio, \(b_1\) fix counts and the share that a second \(b_0\) view also improves (\emph{flips}), and \(u_{b_0}\) fixability AUROC on the remaining stable fixes with its difference over flips. The final row uses question paraphrases.}
  \label{tab:nulloracle}
  \centering\scriptsize
  \begin{tabular*}{\textwidth}{@{\extracolsep{\fill}}llcc>{\columncolor{white}[2pt][3pt]}r@{\extracolsep{0pt}\hspace{3pt}}>{\columncolor{white}[0pt][2pt]}l@{\extracolsep{\fill}\hspace{\tabcolsep}}rc>{\columncolor{white}[2pt][3pt]}r@{\extracolsep{0pt}\hspace{3pt}}>{\columncolor{white}[0pt][2pt]}l@{\extracolsep{\fill}\hspace{\tabcolsep}}>{\columncolor{white}[2pt][3pt]}r@{\extracolsep{0pt}\hspace{3pt}}>{\columncolor{white}[0pt][0pt]}l@{}}
\toprule
 &  & \multicolumn{2}{c}{Headroom over $b_0$} & \multicolumn{2}{c}{} &  &  & \multicolumn{2}{c}{Stable fixes} & \multicolumn{2}{c}{Stable $-$ flip} \\
\cmidrule(lr){3-4} \cmidrule(lr){8-9} \cmidrule(lr){10-11}
Model & Benchmark & second view & $b_1$ & \multicolumn{2}{c}{ratio} & fixed & \begin{tabular}{@{}c@{}}flip \\ share\end{tabular} & \multicolumn{2}{c}{AUROC} & \multicolumn{2}{c}{AUROC} \\
\midrule
Qwen3.5-9B & TextVQA & 2.25 & 7.39 & 0.305 & {\scriptsize [0.258, 0.357]} & 459 & 0.25 & 0.606 & {\scriptsize [0.574, 0.639]} & $-$0.011 & {\scriptsize [$-$0.059, $+$0.041]} \\
 & DocVQA & 2.18 & 9.14 & 0.239 & {\scriptsize [0.206, 0.274]} & 985 & 0.24 & 0.552 & {\scriptsize [0.517, 0.587]} & \cellcolor{belowbg}$-$0.085 & \cellcolor{belowbg}{\scriptsize [$-$0.124, $-$0.046]} \\
 & InfoVQA & 3.94 & 20.20 & 0.195 & {\scriptsize [0.161, 0.231]} & 742 & 0.15 & 0.474 & {\scriptsize [0.436, 0.509]} & $-$0.009 & {\scriptsize [$-$0.063, $+$0.043]} \\
\groupline
Qwen3.5-4B & TextVQA & 2.38 & 9.00 & 0.265 & {\scriptsize [0.223, 0.309]} & 549 & 0.19 & 0.608 & {\scriptsize [0.576, 0.639]} & $+$0.002 & {\scriptsize [$-$0.047, $+$0.050]} \\
 & DocVQA & 2.44 & 11.66 & 0.209 & {\scriptsize [0.180, 0.239]} & 1,208 & 0.21 & 0.561 & {\scriptsize [0.527, 0.595]} & \cellcolor{belowbg}$-$0.094 & \cellcolor{belowbg}{\scriptsize [$-$0.134, $-$0.056]} \\
 & InfoVQA & 3.38 & 19.40 & 0.174 & {\scriptsize [0.144, 0.209]} & 727 & 0.14 & 0.466 & {\scriptsize [0.430, 0.501]} & $-$0.046 & {\scriptsize [$-$0.106, $+$0.013]} \\
\groupline
InternVL3.5-8B & TextVQA & 0.99 & 14.69 & 0.067 & {\scriptsize [0.050, 0.086]} & 858 & 0.05 & 0.567 & {\scriptsize [0.541, 0.591]} & $-$0.055 & {\scriptsize [$-$0.112, $+$0.002]} \\
 & DocVQA & 2.14 & 31.82 & 0.067 & {\scriptsize [0.057, 0.078]} & 2,631 & 0.09 & 0.501 & {\scriptsize [0.474, 0.529]} & \cellcolor{belowbg}$-$0.051 & \cellcolor{belowbg}{\scriptsize [$-$0.085, $-$0.018]} \\
 & InfoVQA & 2.15 & 31.63 & 0.068 & {\scriptsize [0.053, 0.084]} & 1,107 & 0.06 & 0.493 & {\scriptsize [0.463, 0.524]} & $-$0.007 & {\scriptsize [$-$0.073, $+$0.056]} \\
\groupline
Qwen2.5-VL-7B & TextVQA & 1.47 & 8.63 & 0.170 & {\scriptsize [0.134, 0.206]} & 525 & 0.14 & 0.569 & {\scriptsize [0.538, 0.600]} & $-$0.024 & {\scriptsize [$-$0.081, $+$0.033]} \\
 & DocVQA & 0.58 & 1.73 & 0.334 & {\scriptsize [0.237, 0.443]} & 195 & 0.21 & 0.582 & {\scriptsize [0.525, 0.641]} & \cellcolor{belowbg}$-$0.128 & \cellcolor{belowbg}{\scriptsize [$-$0.214, $-$0.046]} \\
 & InfoVQA & 1.40 & 10.34 & 0.136 & {\scriptsize [0.099, 0.177]} & 391 & 0.11 & 0.506 & {\scriptsize [0.459, 0.552]} & $-$0.013 & {\scriptsize [$-$0.097, $+$0.068]} \\
\groupline
\textcolor{muted}{\textit{Qwen2.5-VL-7B, paraphrase}} & TextVQA & 2.40 & 8.63 & 0.278 & {\scriptsize [0.234, 0.325]} &  &  &  &  &  &  \\
\bottomrule
\end{tabular*}

\end{table*}

\begin{table*}[t]
  \caption{Fixability AUROCs on Qwen3.5-9B across five stability definitions built from four \(b_0\) views (bicubic, Lanczos, bilinear, and one-pixel crop plus bicubic) and three \(b_1\) views (bicubic, Lanczos, and bilinear) at identical tokens. Columns report wrong-answer counts (with fixes) and fixability AUROCs for \(u_{b_0}\), the layer-16 probe, the factorized policy (\cref{tab:deployable}), and net-gain ridge (\cref{tab:netgain}).}
  \label{tab:multiview}
  \centering\scriptsize
  \setlength{\tabcolsep}{2.5pt}
  \begin{tabular*}{\textwidth}{@{\extracolsep{\fill}}llr>{\columncolor{white}[2pt][3pt]}r@{\extracolsep{0pt}\hspace{3pt}}>{\columncolor{white}[0pt][2pt]}l@{\extracolsep{\fill}\hspace{\tabcolsep}}>{\columncolor{white}[2pt][3pt]}r@{\extracolsep{0pt}\hspace{3pt}}>{\columncolor{white}[0pt][2pt]}l@{\extracolsep{\fill}\hspace{\tabcolsep}}>{\columncolor{white}[2pt][3pt]}r@{\extracolsep{0pt}\hspace{3pt}}>{\columncolor{white}[0pt][2pt]}l@{\extracolsep{\fill}\hspace{\tabcolsep}}>{\columncolor{white}[2pt][3pt]}r@{\extracolsep{0pt}\hspace{3pt}}>{\columncolor{white}[0pt][0pt]}l@{}}
\toprule
 &  &  & \multicolumn{8}{c}{Fixability AUROC} \\
\cmidrule(lr){4-11}
Benchmark & Fix definition & Pop.\ (pos.) & \multicolumn{2}{c}{$u_{b_0}$} & \multicolumn{2}{c}{Layer-16 probe} & \multicolumn{2}{c}{Factorized policy} & \multicolumn{2}{c}{Net-gain ridge} \\
\midrule
TextVQA & Default fix & 1,516 (459) & 0.609 & {\scriptsize [0.579, 0.638]} & 0.687 & {\scriptsize [0.657, 0.716]} & 0.670 & {\scriptsize [0.640, 0.699]} & 0.686 & {\scriptsize [0.656, 0.714]} \\
 & Strictly stable, $4{\times}3$ views & 1,135 (236) & 0.613 & {\scriptsize [0.574, 0.652]} & 0.725 & {\scriptsize [0.690, 0.760]} & 0.686 & {\scriptsize [0.651, 0.723]} & 0.719 & {\scriptsize [0.684, 0.754]} \\
 & Mean $4{\times}3$ gain $> 0$ & 1,516 (540) & 0.610 & {\scriptsize [0.581, 0.638]} & 0.668 & {\scriptsize [0.638, 0.697]} & 0.662 & {\scriptsize [0.633, 0.690]} & 0.677 & {\scriptsize [0.648, 0.705]} \\
 & Mean $4{\times}3$ gain $\ge 0.5$ & 1,516 (310) & 0.621 & {\scriptsize [0.589, 0.654]} & 0.701 & {\scriptsize [0.668, 0.732]} & 0.685 & {\scriptsize [0.655, 0.716]} & 0.726 & {\scriptsize [0.696, 0.755]} \\
 & Single alt. $b_0$ view & 1,403 (346) & 0.606 & {\scriptsize [0.574, 0.639]} & 0.697 & {\scriptsize [0.665, 0.729]} & 0.671 & {\scriptsize [0.639, 0.703]} & 0.699 & {\scriptsize [0.667, 0.731]} \\
\groupline
DocVQA & Default fix & 1,506 (985) & 0.573 & {\scriptsize [0.538, 0.606]} & 0.661 & {\scriptsize [0.628, 0.692]} & 0.619 & {\scriptsize [0.585, 0.652]} & 0.659 & {\scriptsize [0.624, 0.693]} \\
 & Strictly stable, $4{\times}3$ views & 957 (600) & 0.614 & {\scriptsize [0.573, 0.655]} & 0.726 & {\scriptsize [0.689, 0.762]} & 0.676 & {\scriptsize [0.635, 0.715]} & 0.722 & {\scriptsize [0.682, 0.761]} \\
 & Mean $4{\times}3$ gain $> 0$ & 1,506 (1,075) & 0.588 & {\scriptsize [0.551, 0.623]} & 0.683 & {\scriptsize [0.649, 0.716]} & 0.641 & {\scriptsize [0.605, 0.676]} & 0.683 & {\scriptsize [0.647, 0.719]} \\
 & Mean $4{\times}3$ gain $\ge 0.5$ & 1,506 (381) & 0.558 & {\scriptsize [0.520, 0.595]} & 0.597 & {\scriptsize [0.564, 0.630]} & 0.577 & {\scriptsize [0.541, 0.612]} & 0.583 & {\scriptsize [0.548, 0.619]} \\
 & Single alt. $b_0$ view & 1,271 (750) & 0.552 & {\scriptsize [0.517, 0.587]} & 0.656 & {\scriptsize [0.622, 0.689]} & 0.599 & {\scriptsize [0.563, 0.634]} & 0.650 & {\scriptsize [0.613, 0.685]} \\
\bottomrule
\end{tabular*}

\end{table*}

\begin{figure*}[t]
  \centering
  \includegraphics[width=\textwidth]{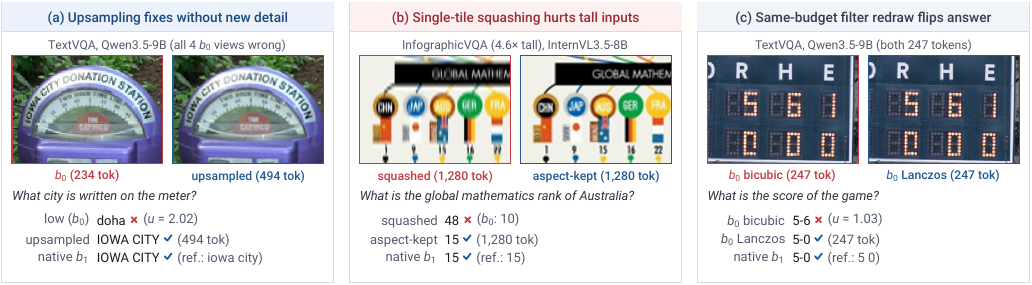}
  \caption{\textbf{Upsampling to \(b_1\) tokens recovers fixes without new native detail, single-tile squashing degrades tall infographics, and filter changes flip \(b_0\) answers.} Each card pairs the failing view (left, red) and recovering view (right, blue). (a)~Bicubic upsampling recovers the \(b_1\) fix after all four \(b_0\) views fail (\cref{tab:pixels}). (b)~InternVL3.5-8B's \(448 \times 448\) squashing crushes a \(4.6\times\)-tall infographic where aspect-preserving upsampling recovers \(b_1\) (\cref{tab:squashed}). (c)~Lanczos resampling flips a TextVQA answer at identical \(b_0\) tokens (\cref{tab:nulloracle}).}
  \label{fig:qual_cases}
\end{figure*}

This appendix tests whether missing native high-frequency detail at \(b_0\) (\cref{tab:pixels,tab:squashed}) or answer instability under re-encoding (\cref{tab:instability,tab:nulloracle,tab:multiview}) accounts for weak fixability ranking (\cref{sec:why,fig:qual_cases}). Across all 16 text-rich pairs, aspect-preserving upsampled \(b_0\) images match native \(b_1\) token counts per query and recover most fixes without new native pixels, yet \(u_{b_0}\) ranks them just as weakly.

\subsection{Aspect-preserving and squashed controls}
\label{sec:app_upsampled}

\paragraph{Upsampling recovers most text-rich fixes without new native pixels.}
To apply a uniform pixel-area rule across backbones, \cref{tab:pixels} downsamples each image to \(b_0\)'s pixel budget while preserving aspect ratio, upsamples bicubically to native size, and runs the \(b_1\) processor (with mean score \(s_{\text{up}}\)). Defining the reached gain share as \(R = (s_{\text{up}} - s_{b_0}) / (s_{b_1} - s_{b_0})\), upsampling reaches \(R = 0.60\) to 1.02 across all 16 text-rich pairs (\cref{fig:why,fig:qual_cases}a) and reproduces \(s_{\text{up}}(x) \ge s_{b_1}(x)\) on 62\% to 90\% of \(b_1\) fixes. Low-resolution uncertainty \(u_{b_0}\) ranks upsampled and native \(b_1\) fixes similarly (0.46--0.63 vs.\ 0.47--0.62 AUROC), so most \(b_1\) fixes require no new native detail. Patch encoding and spatial token merging still map \(b_0\) onto a coarser token grid before decoding, so upsampling rules out missing native pixel detail without ruling out visual-encoding bottlenecks. Because upsampling changes token count, glyph scale, interpolation, and patch alignment together, it also does not isolate token budget alone.

\paragraph{Single-tile aspect squashing hurts only elongated infographics.}
InternVL3.5-8B's single-tile \(b_0\) processor squashes aspect ratio to \(448 \times 448\), so rebuilding its control directly from that squashed tile tests sensitivity to aspect-ratio distortion (\cref{tab:squashed}). On TextVQA, ChartQA, and DocVQA, the squashed control matches \cref{tab:pixels} within 0.42 points (\(R = 0.78\)--0.91). Across those tasks it reproduces 69\%--89\% of \(b_1\) fixes at \(s_{\text{up}}(x) \ge s_{b_1}(x)\), leaving over half of \(b_1\) fixes reproduced on 15 of the 16 text-rich pairs. On InfographicVQA alone, it trails the aspect-preserving control by 6.84 points (\(R = 0.51\) vs.\ 0.76, reproducing 47\% vs.\ 62\% of \(b_1\) fixes). Post hoc elongation stratification (\cref{tab:squashed}, lower rows, and \cref{fig:qual_cases}b) localizes this gap to elongated queries at 2--4 ($-$5.79 points) and especially the 33.1\% of queries with \(\max(W/H, H/W) \ge 4\) ($-$15.37 points, \(R = 0.33\) vs.\ 0.72). Near-square infographics ($<$2) sit level, and \(u_{b_0}\) ranks squashed fixes at 0.43--0.54 AUROC.

\subsection{Flip bounds and same-budget filter redraws}
\label{sec:app_redraws}

\paragraph{Illustrative flip bounds leave wide AUROC headroom on most pairs.}
If a fraction \(\phi\) of observed \(b_1\) fixes come from unpredictable perturbations indistinguishable from unfixed errors, no routing signal can exceed a fixability AUROC of \(1 - \phi/2\). Two illustrative scenarios in \cref{tab:instability} (neither guaranteed to identify or bracket true noise) equate flip count to \(b_0 \to b_1\) score drops (0.67--0.96 ceiling) or wrong-answer flip rate to right-answer drop rate (0.50--0.97 ceiling), leaving substantial headroom above \(u_{b_0}\) on most main pairs except ChartQAPro at equal rates.

\paragraph{Same-budget filter redraws account for a minority of fixes.}
Re-encoding \(b_0\) at identical visual tokens with an alternate resampling filter (bicubic vs.\ Lanczos, \cref{tab:nulloracle,fig:qual_cases}c) reproduces 5\% to 25\% of \(b_1\) fixes across 12 text-rich pairs and captures 6.7\% to 33.4\% of \(\max(s_{b_0}, s_{b_1})\) headroom over \(b_0\). Removing those single-filter flips leaves \(u_{b_0}\) at 0.47--0.61 AUROC on the remaining \(b_1\) fixes, trailing filter flips on all four DocVQA pairs.

\subsection{Multi-perturbation stable fixes}
\label{sec:app_multiview}

\paragraph{Over half of TextVQA and DocVQA fixes stay strictly stable across 12 view pairs.}
To test whether filtering out rendering flips across multiple perturbations uncovers a stronger fixability signal, \cref{tab:multiview} evaluates Qwen3.5-9B on TextVQA and DocVQA across four \(b_0\) views and three \(b_1\) views at identical tokens. Alternate views change normalized lowercase answers on 4.9\% to 16.4\% of queries while leaving accuracy level on nine of ten passes. Among recorded \(b_0\) errors, 51.4\% of TextVQA fixes and 60.9\% of DocVQA fixes stay strictly stable across all 12 view pairs (\(\min s_{b_1} > \max s_{b_0}\)).

\paragraph{Removing flips does not unlock confidence ranking.}
Ranking strictly stable fixes against errors unfixed across all 12 view pairs (\(\max s_{b_1} \le \min s_{b_0}\) on queries wrong across all four \(b_0\) views, \cref{tab:multiview}) gives \(u_{b_0}\) only 0.613 and 0.614 AUROC, so rendering flips are not the main reason confidence struggles to rank fixes. On this subset, the layer-16 probe and net-gain ridge reach 0.719 to 0.726 AUROC, with 95\% lower bounds (0.682--0.690) below the 0.75 reference level of \cref{sec:value}. Defining fixes by mean \(4 \times 3\) gain under \(10^{-9}\) tolerance yields 0.558 to 0.726 AUROC across all four signals.

\section{Simulated fixability value and required gain}
\label{sec:app_fixability}

\begin{table}[!t]
  \caption{Simulated cascade gains from combining \(u_{b_0}\) with a synthetic fixability score calibrated on TextVQA labels, sweeping target AUROC under an equal-spread binormal model (top) and four score shapes at AUROC 0.75 (bottom: equal, half, or twice the spread, plus half of fixes first). Columns report score AUROC, median combined AUROC, pairs gaining $\ge +1$ point, median gain, and pairs above the hull.}
  \label{tab:value}
  \centering\scriptsize
  \setlength{\tabcolsep}{3.5pt}
  \begin{tabular}{@{}lccccc@{}}
\toprule
Score shape & \begin{tabular}{@{}c@{}}score \\ AUROC\end{tabular} & \begin{tabular}{@{}c@{}}combined \\ AUROC\end{tabular} & \begin{tabular}{@{}c@{}}gaining \\ $\geq 1$ pt\end{tabular} & \begin{tabular}{@{}c@{}}median \\ gain\end{tabular} & \begin{tabular}{@{}c@{}}above \\ hull\end{tabular} \\
\midrule
\multicolumn{6}{l}{\textbf{\textit{Binormal (equal spread), by target AUROC}}} \\
equal spread & 0.5 & 0.519 & 0 of 20 & $-$0.00 & 13 of 20 \\
 & 0.6 & 0.545 & 2 of 20 & $+$0.06 & 14 of 20 \\
 & 0.7 & 0.623 & 6 of 20 & $+$0.62 & 17 of 20 \\
 & 0.75 & 0.670 & 12 of 20 & $+$1.03 & 19 of 20 \\
 & 0.8 & 0.727 & 17 of 20 & $+$1.57 & 20 of 20 \\
 & 0.9 & 0.854 & 19 of 20 & $+$3.14 & 20 of 20 \\
 & 0.99 & 0.981 & 20 of 20 & $+$5.42 & 20 of 20 \\
\groupline
\multicolumn{6}{l}{\textbf{\textit{At target AUROC 0.75, by score shape}}} \\
equal spread & 0.750 & -- & 12 of 20 & $+$1.03 & 19 of 20 \\
half spread & 0.750 & -- & 16 of 20 & $+$1.58 & 20 of 20 \\
twice the spread & 0.750 & -- & 19 of 20 & $+$2.01 & 20 of 20 \\
half of fixes first & 0.751 & -- & 19 of 20 & $+$2.49 & 20 of 20 \\
\bottomrule
\end{tabular}

\end{table}

\begin{table*}[t]
  \caption{Per-escalation gain accounting across the 20 main pairs, reporting escalation rate, hull-required gain per escalated query at realized cost (\(\kappa\Delta\) in \cref{eq:margin} under uniform costs), realized cascade gain, fix-first oracle gain, and shares fixed or broken by \(b_1\).}
  \label{tab:required}
  \centering\scriptsize
  \begin{tabular}{@{}llcc>{\columncolor{white}[2pt][3pt]}r@{\extracolsep{0pt}\hspace{3pt}}>{\columncolor{white}[0pt][2pt]}l@{\hspace{2\tabcolsep}}cc@{}}
\toprule
 &  &  & \multicolumn{4}{c}{Gain per escalated question (pts)} & \begin{tabular}{@{}c@{}}fixed / \\ broken\end{tabular} \\
\cmidrule(lr){4-7}
Model & Benchmark & rate & required & \multicolumn{2}{c}{realized} & fix-first & share \\
\midrule
Qwen3.5-9B & TextVQA & 0.151 & 9.32 & 17.94 & {\scriptsize [14.47, 21.41]} & 49.08 & 0.30 / 0.10 \\
 & ChartQA & 0.104 & 4.91 & 10.05 & {\scriptsize [4.19, 16.00]} & 35.68 & 0.15 / 0.05 \\
 & ChartQAPro & 0.237 & 5.13 & 4.46 & {\scriptsize [1.42, 7.48]} & 25.58 & 0.09 / 0.04 \\
 & DocVQA & 0.176 & 15.25 & 23.45 & {\scriptsize [20.70, 26.21]} & 51.88 & 0.53 / 0.07 \\
 & InfoVQA & 0.327 & 31.52 & 28.19 & {\scriptsize [24.48, 32.00]} & 61.82 & 0.44 / 0.07 \\
\groupline
Qwen3.5-4B & TextVQA & 0.148 & 14.72 & 23.78 & {\scriptsize [19.91, 27.34]} & 60.74 & 0.35 / 0.08 \\
 & ChartQA & 0.135 & 4.89 & 9.27 & {\scriptsize [4.41, 14.35]} & 33.20 & 0.13 / 0.04 \\
 & ChartQAPro & 0.396 & 4.50 & 3.84 & {\scriptsize [2.05, 5.68]} & 11.91 & 0.06 / 0.02 \\
 & DocVQA & 0.208 & 18.89 & 27.40 & {\scriptsize [24.26, 30.47]} & 55.79 & 0.59 / 0.08 \\
 & InfoVQA & 0.380 & 29.10 & 24.56 & {\scriptsize [21.10, 27.97]} & 51.06 & 0.39 / 0.07 \\
\groupline
InternVL3.5-8B & TextVQA & 0.345 & 18.04 & 28.23 & {\scriptsize [25.88, 30.59]} & 42.62 & 0.37 / 0.05 \\
 & ChartQA & 0.292 & 16.76 & 27.99 & {\scriptsize [23.61, 32.58]} & 52.94 & 0.32 / 0.04 \\
 & ChartQAPro & 0.674 & 5.81 & 5.93 & {\scriptsize [3.77, 8.14]} & 13.58 & 0.12 / 0.06 \\
 & DocVQA & 0.679 & 37.84 & 39.02 & {\scriptsize [37.18, 40.91]} & 46.83 & 0.63 / 0.04 \\
 & InfoVQA & 0.742 & 36.79 & 33.36 & {\scriptsize [30.39, 36.38]} & 42.64 & 0.47 / 0.06 \\
\groupline
Qwen2.5-VL-7B & TextVQA & 0.174 & 10.43 & 20.10 & {\scriptsize [16.79, 23.34]} & 49.70 & 0.30 / 0.08 \\
 & ChartQA & 0.183 & 20.97 & 27.84 & {\scriptsize [22.32, 33.25]} & 76.42 & 0.31 / 0.03 \\
 & ChartQAPro & 0.356 & 6.42 & 5.14 & {\scriptsize [2.84, 7.59]} & 19.55 & 0.10 / 0.04 \\
 & DocVQA & 0.055 & 0.96 & 5.37 & {\scriptsize [1.22, 9.50]} & 31.65 & 0.24 / 0.10 \\
 & InfoVQA & 0.143 & 7.73 & 20.07 & {\scriptsize [15.41, 24.83]} & 72.41 & 0.35 / 0.07 \\
\bottomrule
\end{tabular}

\end{table*}

\begin{table*}[t]
  \caption{CARES-style frozen SigLIP2 feature router across 19 pairs. Columns report cascade escalation rate and hull margin, router escalation rate, router hull margin (with encoder FLOPs counted, minus the cascade, and with encoder cost ignored), overall fix AUROC for the router (out-of-fold on calibration and on each benchmark) and \(u_{b_0}\), and hull margin when routing by native pixel count.}
  \label{tab:proxyfull}
  \centering\scriptsize
  \setlength{\tabcolsep}{3pt}
  \begin{tabular*}{\textwidth}{@{\extracolsep{\fill}}llcrc>{\columncolor{white}[2pt][3pt]}r@{\extracolsep{0pt}\hspace{3pt}}>{\columncolor{white}[0pt][2pt]}l@{\extracolsep{\fill}\hspace{\tabcolsep}}>{\columncolor{white}[2pt][3pt]}r@{\extracolsep{0pt}\hspace{3pt}}>{\columncolor{white}[0pt][2pt]}l@{\extracolsep{\fill}\hspace{\tabcolsep}}rcccr@{}}
\toprule
 &  & \multicolumn{2}{c}{Cascade} & \multicolumn{6}{c}{CARES-style router} & \multicolumn{3}{c}{AUROC} &  \\
\cmidrule(lr){3-4} \cmidrule(lr){5-10} \cmidrule(lr){11-13}
Model & Benchmark & rate & margin & rate & \multicolumn{2}{c}{margin} & \multicolumn{2}{c}{$-$ cascade} & \begin{tabular}{@{}c@{}}margin, \\ cost ignored\end{tabular} & \begin{tabular}{@{}c@{}}router, \\ calibration\end{tabular} & router & $u_{b_0}$ & \begin{tabular}{@{}c@{}}native \\ pixels\end{tabular} \\
\midrule
Qwen3.5-9B & TextVQA & 0.151 & \cellcolor{abovebg}$+$1.30 & 0.170 & \cellcolor{belowbg}$-$1.34 & \cellcolor{belowbg}{\scriptsize [$-$2.01, $-$0.67]} & \cellcolor{belowbg}$-$2.63 & \cellcolor{belowbg}{\scriptsize [$-$3.35, $-$1.93]} & \cellcolor{abovebg}$+$0.87 & 0.594 & 0.630 & 0.821 & \cellcolor{belowbg}$-$0.38 \\
 & ChartQA & 0.104 & \cellcolor{abovebg}$+$0.53 & 0.005 & \cellcolor{belowbg}$-$1.55 & \cellcolor{belowbg}{\scriptsize [$-$2.28, $-$0.86]} & \cellcolor{belowbg}$-$2.08 & \cellcolor{belowbg}{\scriptsize [$-$3.11, $-$1.13]} & \cellcolor{belowbg}$-$0.01 & 0.594 & 0.572 & 0.854 & $+$0.10 \\
 & ChartQAPro & 0.237 & $-$0.16 & 0.015 & \cellcolor{belowbg}$-$1.47 & \cellcolor{belowbg}{\scriptsize [$-$2.44, $-$0.47]} & \cellcolor{belowbg}$-$1.31 & \cellcolor{belowbg}{\scriptsize [$-$2.19, $-$0.42]} & $+$0.13 & 0.594 & 0.503 & 0.639 & $-$0.16 \\
 & DocVQA & 0.176 & \cellcolor{abovebg}$+$1.44 & 0.001 & \cellcolor{belowbg}$-$4.05 & \cellcolor{belowbg}{\scriptsize [$-$4.55, $-$3.54]} & \cellcolor{belowbg}$-$5.49 & \cellcolor{belowbg}{\scriptsize [$-$6.29, $-$4.72]} & $+$0.01 & 0.594 & 0.523 & 0.809 & \cellcolor{abovebg}$+$0.10 \\
 & InfoVQA & 0.327 & \cellcolor{belowbg}$-$1.09 & 0.001 & \cellcolor{belowbg}$-$8.48 & \cellcolor{belowbg}{\scriptsize [$-$9.61, $-$7.37]} & \cellcolor{belowbg}$-$7.39 & \cellcolor{belowbg}{\scriptsize [$-$8.79, $-$6.09]} & \cellcolor{belowbg}$-$0.02 & 0.594 & 0.511 & 0.725 & \cellcolor{abovebg}$+$0.97 \\
 & ST-VQA & 0.194 & \cellcolor{belowbg}$-$0.40 & 0.209 & \cellcolor{belowbg}$-$0.96 & \cellcolor{belowbg}{\scriptsize [$-$1.45, $-$0.49]} & \cellcolor{belowbg}$-$0.57 & \cellcolor{belowbg}{\scriptsize [$-$0.99, $-$0.15]} & $+$0.19 & 0.594 & 0.620 & 0.815 & \cellcolor{belowbg}$-$0.36 \\
\groupline
Qwen3.5-4B & TextVQA & 0.148 & \cellcolor{abovebg}$+$1.34 & 0.157 & \cellcolor{belowbg}$-$4.39 & \cellcolor{belowbg}{\scriptsize [$-$5.14, $-$3.62]} & \cellcolor{belowbg}$-$5.73 & \cellcolor{belowbg}{\scriptsize [$-$6.68, $-$4.75]} & $+$0.41 & 0.607 & 0.616 & 0.835 & \cellcolor{belowbg}$-$0.62 \\
 & ChartQA & 0.135 & \cellcolor{abovebg}$+$0.59 & 0.049 & \cellcolor{belowbg}$-$1.93 & \cellcolor{belowbg}{\scriptsize [$-$3.11, $-$0.75]} & \cellcolor{belowbg}$-$2.52 & \cellcolor{belowbg}{\scriptsize [$-$3.84, $-$1.24]} & $+$0.09 & 0.607 & 0.573 & 0.823 & $+$0.15 \\
 & ChartQAPro & 0.396 & $-$0.26 & 0.105 & \cellcolor{belowbg}$-$2.38 & \cellcolor{belowbg}{\scriptsize [$-$3.44, $-$1.31]} & \cellcolor{belowbg}$-$2.11 & \cellcolor{belowbg}{\scriptsize [$-$2.98, $-$1.24]} & $+$0.29 & 0.607 & 0.556 & 0.557 & $+$0.00 \\
 & DocVQA & 0.208 & \cellcolor{abovebg}$+$1.77 & 0.006 & \cellcolor{belowbg}$-$9.63 & \cellcolor{belowbg}{\scriptsize [$-$10.71, $-$8.52]} & \cellcolor{belowbg}$-$11.40 & \cellcolor{belowbg}{\scriptsize [$-$12.76, $-$9.99]} & $-$0.04 & 0.607 & 0.482 & 0.829 & \cellcolor{abovebg}$+$0.08 \\
 & InfoVQA & 0.380 & \cellcolor{belowbg}$-$1.72 & 0.042 & \cellcolor{belowbg}$-$15.10 & \cellcolor{belowbg}{\scriptsize [$-$16.97, $-$13.28]} & \cellcolor{belowbg}$-$13.38 & \cellcolor{belowbg}{\scriptsize [$-$15.25, $-$11.53]} & $+$0.33 & 0.607 & 0.507 & 0.697 & $+$0.33 \\
 & ST-VQA & 0.174 & $-$0.02 & 0.149 & \cellcolor{belowbg}$-$0.89 & \cellcolor{belowbg}{\scriptsize [$-$1.38, $-$0.41]} & \cellcolor{belowbg}$-$0.87 & \cellcolor{belowbg}{\scriptsize [$-$1.34, $-$0.44]} & $+$0.23 & 0.607 & 0.618 & 0.797 & \cellcolor{belowbg}$-$0.27 \\
\groupline
InternVL3.5-8B & TextVQA & 0.345 & \cellcolor{abovebg}$+$3.51 & 0.315 & \cellcolor{belowbg}$-$1.15 & \cellcolor{belowbg}{\scriptsize [$-$1.83, $-$0.48]} & \cellcolor{belowbg}$-$4.66 & \cellcolor{belowbg}{\scriptsize [$-$5.51, $-$3.83]} & $+$0.59 & 0.627 & 0.599 & 0.805 & \cellcolor{belowbg}$-$2.05 \\
 & ChartQA & 0.292 & \cellcolor{abovebg}$+$3.28 & 0.119 & \cellcolor{belowbg}$-$1.98 & \cellcolor{belowbg}{\scriptsize [$-$2.66, $-$1.27]} & \cellcolor{belowbg}$-$5.26 & \cellcolor{belowbg}{\scriptsize [$-$6.55, $-$3.99]} & $+$0.09 & 0.627 & 0.548 & 0.759 & \cellcolor{abovebg}$+$0.66 \\
 & ChartQAPro & 0.674 & $+$0.08 & 0.135 & \cellcolor{belowbg}$-$1.01 & \cellcolor{belowbg}{\scriptsize [$-$1.66, $-$0.34]} & \cellcolor{belowbg}$-$1.09 & \cellcolor{belowbg}{\scriptsize [$-$1.90, $-$0.27]} & $-$0.04 & 0.627 & 0.476 & 0.607 & $-$0.11 \\
 & DocVQA & 0.679 & \cellcolor{abovebg}$+$0.80 & 0.045 & \cellcolor{belowbg}$-$4.53 & \cellcolor{belowbg}{\scriptsize [$-$5.00, $-$4.06]} & \cellcolor{belowbg}$-$5.33 & \cellcolor{belowbg}{\scriptsize [$-$6.04, $-$4.64]} & $+$0.16 & 0.627 & 0.520 & 0.774 & \cellcolor{abovebg}$+$0.23 \\
 & InfoVQA & 0.742 & \cellcolor{belowbg}$-$2.54 & 0.034 & \cellcolor{belowbg}$-$4.55 & \cellcolor{belowbg}{\scriptsize [$-$5.27, $-$3.82]} & \cellcolor{belowbg}$-$2.00 & \cellcolor{belowbg}{\scriptsize [$-$3.06, $-$0.94]} & $+$0.30 & 0.627 & 0.520 & 0.664 & $+$0.54 \\
 & ST-VQA & 0.492 & $-$0.18 & 0.354 & \cellcolor{belowbg}$-$1.68 & \cellcolor{belowbg}{\scriptsize [$-$2.18, $-$1.21]} & \cellcolor{belowbg}$-$1.50 & \cellcolor{belowbg}{\scriptsize [$-$1.99, $-$1.04]} & \cellcolor{abovebg}$+$0.55 & 0.627 & 0.568 & 0.792 & $-$0.05 \\
 & AI2D & 0.096 & \cellcolor{abovebg}$+$0.39 & 0.031 & $-$0.25 & {\scriptsize [$-$0.53, $+$0.04]} & \cellcolor{belowbg}$-$0.64 & \cellcolor{belowbg}{\scriptsize [$-$1.20, $-$0.10]} & $-$0.02 & 0.627 & 0.495 & 0.868 & $-$0.11 \\
\bottomrule
\end{tabular*}

\end{table*}

Before evaluating richer routing signals in \cref{sec:learned}, this appendix simulates how strong a wrong-answer fixability score must be to lift cascade margins (\cref{tab:value}) and compares realized per-escalation gains against the hull threshold \(\kappa\Delta\) (\cref{tab:required}). Clearing +1 margin point on a majority of main pairs requires roughly 0.75 fixability AUROC under our conservative binormal simulation, while a matched-count oracle exceeds \(\kappa\Delta\) on all 20 pairs.

\subsection{Synthetic fixability simulation}
\label{sec:app_simval}
For each target fixability AUROC \(A\), we draw \(z = \mu f + \epsilon\) with \(f = \mathbb{I}[s_{b_1}(x) > s_{b_0}(x)]\), \(\epsilon \sim \mathcal{N}(0, 1)\), and \(\mu = \sqrt{2}\,\Phi^{-1}(A)\). We map \(z\) to its analytic log-likelihood ratio alongside logistic-calibrated \(u_{b_0}\) on the calibration set and average re-selected escalation policies across 20 seeds (\cref{tab:value}). Because this what-if simulation conditions on binary oracle \(f\) independently of \(u_{b_0}\) and omits partial-gain magnitudes and right-answer drops, real signals at AUROC \(A\) may gain more or less. Among the four tested score shapes at \(A = 0.75\), equal-spread binormal is the most conservative, yielding +1.03 median margin gain with 12 of 20 pairs clearing +1 point (\cref{tab:value}).

\subsection{Per-escalation gain accounting}
\label{sec:app_reqgain}
Across the 20 main pairs (\cref{tab:required}), \(b_1\) fixes 6\% to 63\% of cascade escalations while lowering scores on 2\% to 10\%. Routing the same number of escalations to the largest true gains exceeds the hull-required gain at realized cost on every pair.

\section{Image cues, routers, probes, and self-reports}
\label{sec:app_learned}

\begin{table*}[t]
  \caption{Fixability AUROC among wrong answers and paired differences over \(u_{b_0}\) on TextVQA val and DocVQA val for Qwen3.5-9B signals (\cref{fig:signals}a), covering \(u_{b_0}\), our SigLIP2 patch head (3,000--20,000 TextVQA items), output-logit and length scalars, hidden-state linear probe and LoRA head (20,000 items), and second-turn verbalized self-reports.}
  \label{tab:learned}
  \label{tab:ownstates}
  \label{tab:selfreport}
  \centering\footnotesize
  \begin{tabular}{@{}l>{\columncolor{white}[2pt][3pt]}r@{\extracolsep{0pt}\hspace{3pt}}>{\columncolor{white}[0pt][2pt]}l@{\hspace{2\tabcolsep}}>{\columncolor{white}[2pt][3pt]}r@{\extracolsep{0pt}\hspace{3pt}}>{\columncolor{white}[0pt][2pt]}l@{\hspace{2\tabcolsep}}>{\columncolor{white}[2pt][3pt]}r@{\extracolsep{0pt}\hspace{3pt}}>{\columncolor{white}[0pt][2pt]}l@{\hspace{2\tabcolsep}}>{\columncolor{white}[2pt][3pt]}r@{\extracolsep{0pt}\hspace{3pt}}>{\columncolor{white}[0pt][0pt]}l@{}}
\toprule
 & \multicolumn{4}{c}{TextVQA val} & \multicolumn{4}{c}{DocVQA val} \\
\cmidrule(lr){2-5} \cmidrule(lr){6-9}
Signal & \multicolumn{2}{c}{AUROC} & \multicolumn{2}{c}{$-$ $u_{b_0}$} & \multicolumn{2}{c}{AUROC} & \multicolumn{2}{c}{$-$ $u_{b_0}$} \\
\midrule
uncertainty ($u_{b_0}$) & 0.609 & {\scriptsize [0.579, 0.638]} &  &  & 0.573 & {\scriptsize [0.538, 0.606]} &  &  \\
\groupline
image-patch head, 3,000 images & 0.619 & {\scriptsize [0.588, 0.651]} & $+$0.011 & {\scriptsize [$-$0.019, $+$0.040]} &  &  &  &  \\
image-patch head, 10,000 images & 0.631 & {\scriptsize [0.599, 0.661]} & $+$0.022 & {\scriptsize [$-$0.006, $+$0.049]} &  &  &  &  \\
image-patch head, 20,000 images & 0.632 & {\scriptsize [0.601, 0.663]} & $+$0.024 & {\scriptsize [$-$0.001, $+$0.048]} &  &  &  &  \\
\groupline
output-logit and length scalars & 0.659 & {\scriptsize [0.630, 0.689]} & \cellcolor{abovebg}$+$0.051 & \cellcolor{abovebg}{\scriptsize [$+$0.025, $+$0.076]} & 0.582 & {\scriptsize [0.549, 0.615]} & $+$0.009 & {\scriptsize [$-$0.024, $+$0.043]} \\
hidden states, linear probe & 0.687 & {\scriptsize [0.657, 0.716]} & \cellcolor{abovebg}$+$0.078 & \cellcolor{abovebg}{\scriptsize [$+$0.042, $+$0.115]} & 0.661 & {\scriptsize [0.628, 0.693]} & \cellcolor{abovebg}$+$0.089 & \cellcolor{abovebg}{\scriptsize [$+$0.049, $+$0.128]} \\
hidden states, LoRA head & 0.698 & {\scriptsize [0.670, 0.726]} & \cellcolor{abovebg}$+$0.090 & \cellcolor{abovebg}{\scriptsize [$+$0.055, $+$0.124]} & 0.650 & {\scriptsize [0.616, 0.684]} & \cellcolor{abovebg}$+$0.078 & \cellcolor{abovebg}{\scriptsize [$+$0.040, $+$0.117]} \\
\groupline
verbal self-report, log-odds of yes & 0.539 & {\scriptsize [0.506, 0.570]} & \cellcolor{belowbg}$-$0.070 & \cellcolor{belowbg}{\scriptsize [$-$0.107, $-$0.032]} & 0.478 & {\scriptsize [0.442, 0.515]} & \cellcolor{belowbg}$-$0.095 & \cellcolor{belowbg}{\scriptsize [$-$0.135, $-$0.052]} \\
\bottomrule
\end{tabular}

\end{table*}

\begin{table*}[t]
  \caption{Live decoding-time hidden-state probe policies across Qwen3.5-9B (five benchmarks) and InternVL3.5-8B (two benchmarks), thresholded on the calibration set at \(r^\star\). Columns report cascade rate and hull margin, probe rate and margin differences over the cascade (calibrated threshold and same count) and over output-logit scalars, and probe fixability AUROC with its difference over \(u_{b_0}\).}
  \label{tab:deployable}
  \centering\scriptsize
  \setlength{\tabcolsep}{1.5pt}
  \begin{tabular*}{\textwidth}{@{\extracolsep{\fill}}llc>{\columncolor{white}[2pt][3pt]}r@{\extracolsep{0pt}\hspace{3pt}}>{\columncolor{white}[0pt][2pt]}l@{\extracolsep{\fill}\hspace{\tabcolsep}}c>{\columncolor{white}[2pt][3pt]}r@{\extracolsep{0pt}\hspace{3pt}}>{\columncolor{white}[0pt][2pt]}l@{\extracolsep{\fill}\hspace{\tabcolsep}}>{\columncolor{white}[2pt][3pt]}r@{\extracolsep{0pt}\hspace{3pt}}>{\columncolor{white}[0pt][2pt]}l@{\extracolsep{\fill}\hspace{\tabcolsep}}>{\columncolor{white}[2pt][3pt]}r@{\extracolsep{0pt}\hspace{3pt}}>{\columncolor{white}[0pt][2pt]}l@{\extracolsep{\fill}\hspace{\tabcolsep}}c>{\columncolor{white}[2pt][3pt]}r@{\extracolsep{0pt}\hspace{3pt}}>{\columncolor{white}[0pt][0pt]}l@{}}
\toprule
 &  & \multicolumn{3}{c}{Cascade} & \multicolumn{7}{c}{Probe policy} & \multicolumn{3}{c}{Fixability AUROC} \\
\cmidrule(lr){3-5} \cmidrule(lr){6-12} \cmidrule(lr){13-15}
Model & Benchmark & rate & \multicolumn{2}{c}{$-$ hull} & rate & \multicolumn{2}{c}{$-$ cascade} & \multicolumn{2}{c}{\begin{tabular}{@{}c@{}}$-$ cascade, \\ same count\end{tabular}} & \multicolumn{2}{c}{\begin{tabular}{@{}c@{}}probe $-$ \\ logit scalars\end{tabular}} & probe & \multicolumn{2}{c}{$-$ $u_{b_0}$} \\
\midrule
Qwen3.5-9B & TextVQA & 0.151 & \cellcolor{abovebg}$+$1.30 & \cellcolor{abovebg}{\scriptsize [$+$0.73, $+$1.85]} & 0.149 & \cellcolor{abovebg}$+$0.60 & \cellcolor{abovebg}{\scriptsize [$+$0.30, $+$0.92]} & \cellcolor{abovebg}$+$0.57 & \cellcolor{abovebg}{\scriptsize [$+$0.26, $+$0.89]} & \cellcolor{abovebg}$+$0.50 & \cellcolor{abovebg}{\scriptsize [$+$0.17, $+$0.84]} & 0.687 & \cellcolor{abovebg}$+$0.078 & \cellcolor{abovebg}{\scriptsize [$+$0.041, $+$0.115]} \\
 & ChartQA & 0.104 & \cellcolor{abovebg}$+$0.53 & \cellcolor{abovebg}{\scriptsize [$+$0.02, $+$1.05]} & 0.087 & $-$0.18 & {\scriptsize [$-$0.48, $+$0.11]} & $-$0.21 & {\scriptsize [$-$0.57, $+$0.15]} & $-$0.11 & {\scriptsize [$-$0.53, $+$0.29]} & 0.532 & $-$0.085 & {\scriptsize [$-$0.187, $+$0.017]} \\
 & ChartQAPro & 0.237 & $-$0.16 & {\scriptsize [$-$0.92, $+$0.59]} & 0.246 & $+$0.24 & {\scriptsize [$-$0.11, $+$0.63]} & $+$0.24 & {\scriptsize [$-$0.12, $+$0.63]} & $+$0.68 & {\scriptsize [$-$0.09, $+$1.47]} & 0.566 & $+$0.049 & {\scriptsize [$-$0.030, $+$0.128]} \\
 & DocVQA & 0.176 & \cellcolor{abovebg}$+$1.44 & \cellcolor{abovebg}{\scriptsize [$+$0.99, $+$1.91]} & 0.219 & $+$0.25 & {\scriptsize [$-$0.03, $+$0.54]} & \cellcolor{abovebg}$+$0.46 & \cellcolor{abovebg}{\scriptsize [$+$0.20, $+$0.73]} & $+$0.07 & {\scriptsize [$-$0.25, $+$0.39]} & 0.661 & \cellcolor{abovebg}$+$0.088 & \cellcolor{abovebg}{\scriptsize [$+$0.049, $+$0.128]} \\
 & InfoVQA & 0.327 & \cellcolor{belowbg}$-$1.09 & \cellcolor{belowbg}{\scriptsize [$-$2.11, $-$0.06]} & 0.393 & \cellcolor{belowbg}$-$1.16 & \cellcolor{belowbg}{\scriptsize [$-$1.78, $-$0.55]} & $-$0.33 & {\scriptsize [$-$0.93, $+$0.27]} & $+$0.03 & {\scriptsize [$-$0.67, $+$0.78]} & 0.542 & \cellcolor{abovebg}$+$0.067 & \cellcolor{abovebg}{\scriptsize [$+$0.020, $+$0.112]} \\
\groupline
InternVL3.5-8B & TextVQA & 0.345 & \cellcolor{abovebg}$+$3.51 & \cellcolor{abovebg}{\scriptsize [$+$2.81, $+$4.22]} & 0.340 & \cellcolor{abovebg}$+$0.57 & \cellcolor{abovebg}{\scriptsize [$+$0.23, $+$0.92]} & \cellcolor{abovebg}$+$0.60 & \cellcolor{abovebg}{\scriptsize [$+$0.27, $+$0.94]} & \cellcolor{abovebg}$+$0.60 & \cellcolor{abovebg}{\scriptsize [$+$0.27, $+$0.96]} & 0.663 & \cellcolor{abovebg}$+$0.093 & \cellcolor{abovebg}{\scriptsize [$+$0.064, $+$0.122]} \\
 & DocVQA & 0.679 & \cellcolor{abovebg}$+$0.80 & \cellcolor{abovebg}{\scriptsize [$+$0.25, $+$1.32]} & 0.743 & \cellcolor{belowbg}$-$1.06 & \cellcolor{belowbg}{\scriptsize [$-$1.38, $-$0.72]} & $+$0.24 & {\scriptsize [$-$0.00, $+$0.50]} & \cellcolor{belowbg}$-$1.05 & \cellcolor{belowbg}{\scriptsize [$-$1.39, $-$0.71]} & 0.625 & \cellcolor{abovebg}$+$0.120 & \cellcolor{abovebg}{\scriptsize [$+$0.084, $+$0.154]} \\
\bottomrule
\end{tabular*}

\end{table*}

This appendix tests whether external visual cues, feature routers, VLM hidden states, or verbalized self-reports yield a deployable fixability signal beyond \(u_{b_0}\) (\cref{sec:probes}). At matched counts, scale and patch cues, Q-Zoom's gate, and self-reports add under 1 point over the cascade, while feature routers trail it on all 19 pairs in \cref{tab:proxyfull} once encoder compute is counted. TextVQA-trained hidden-state predictors lift TextVQA and DocVQA modestly at matched budgets and sit level on charts and infographics, clearing our +1-point bar only with single-stage ridge on in-domain Qwen3.5-9B TextVQA (\cref{tab:netgain}) and staying below +1 point outside TextVQA under frozen thresholds.

\subsection{Scale cues and CARES-style feature router}
\label{sec:app_proxy}

\begin{table*}[t]
  \caption{Single-stage hidden-state ridge regressions fitted across all 20,000 TextVQA training items (\(\alpha = 10^5\), five-fold cluster cross-validation) over the decoding-time states of \cref{tab:deployable} plus \(u\) and \(\log(1 + u)\). Columns report calibrated rate, margin differences over the cascade for direct net-gain regression \(g(x) = s_{b_1}(x) - s_{b_0}(x)\) (calibrated threshold, same count, and same tokens) and binary-target ridge \(\mathbb{I}[g(x) > 0]\) (calibrated threshold and same count), gain-per-token regression at same count, and fixability AUROC.}
  \label{tab:netgain}
  \centering\scriptsize
  \setlength{\tabcolsep}{2.5pt}
  \begin{tabular*}{\textwidth}{@{\extracolsep{\fill}}llc>{\columncolor{white}[2pt][3pt]}r@{\extracolsep{0pt}\hspace{3pt}}>{\columncolor{white}[0pt][2pt]}l@{\extracolsep{\fill}\hspace{\tabcolsep}}>{\columncolor{white}[2pt][3pt]}r@{\extracolsep{0pt}\hspace{3pt}}>{\columncolor{white}[0pt][2pt]}l@{\extracolsep{\fill}\hspace{\tabcolsep}}c>{\columncolor{white}[2pt][3pt]}r@{\extracolsep{0pt}\hspace{3pt}}>{\columncolor{white}[0pt][2pt]}l@{\extracolsep{\fill}\hspace{\tabcolsep}}>{\columncolor{white}[2pt][3pt]}r@{\extracolsep{0pt}\hspace{3pt}}>{\columncolor{white}[0pt][2pt]}l@{\extracolsep{\fill}\hspace{\tabcolsep}}cc@{}}
\toprule
 &  & \multicolumn{6}{c}{Net-gain ridge $-$ cascade} & \multicolumn{4}{c}{Binary-target ridge $-$ cascade} &  &  \\
\cmidrule(lr){3-8} \cmidrule(lr){9-12}
Model & Benchmark & rate & \multicolumn{2}{c}{cal.\ thresh.} & \multicolumn{2}{c}{same count} & \begin{tabular}{@{}c@{}}same \\ tokens\end{tabular} & \multicolumn{2}{c}{cal.\ thresh.} & \multicolumn{2}{c}{same count} & \begin{tabular}{@{}c@{}}gain/tok., \\ same count\end{tabular} & \begin{tabular}{@{}c@{}}fix. \\ AUROC\end{tabular} \\
\midrule
Qwen3.5-9B & TextVQA & 0.155 & \cellcolor{abovebg}$+$1.09 & \cellcolor{abovebg}{\scriptsize [$+$0.66, $+$1.53]} & \cellcolor{abovebg}$+$1.12 & \cellcolor{abovebg}{\scriptsize [$+$0.69, $+$1.58]} & \cellcolor{abovebg}$+$1.13 & \cellcolor{abovebg}$+$1.06 & \cellcolor{abovebg}{\scriptsize [$+$0.66, $+$1.46]} & \cellcolor{abovebg}$+$1.02 & \cellcolor{abovebg}{\scriptsize [$+$0.62, $+$1.42]} & $+$1.11 & 0.686 \\
 & ChartQA & 0.106 & $+$0.14 & {\scriptsize [$-$0.18, $+$0.49]} & $+$0.20 & {\scriptsize [$-$0.11, $+$0.53]} & $+$0.16 & $+$0.19 & {\scriptsize [$-$0.13, $+$0.52]} & $+$0.15 & {\scriptsize [$-$0.21, $+$0.51]} & $+$0.20 & 0.642 \\
 & ChartQAPro & 0.277 & $+$0.02 & {\scriptsize [$-$0.43, $+$0.47]} & $+$0.17 & {\scriptsize [$-$0.24, $+$0.60]} & $+$0.18 & $+$0.14 & {\scriptsize [$-$0.22, $+$0.52]} & $+$0.07 & {\scriptsize [$-$0.28, $+$0.45]} & $+$0.12 & 0.525 \\
 & DocVQA & 0.253 & $+$0.20 & {\scriptsize [$-$0.18, $+$0.58]} & \cellcolor{abovebg}$+$0.60 & \cellcolor{abovebg}{\scriptsize [$+$0.21, $+$0.99]} & \cellcolor{abovebg}$+$0.60 & \cellcolor{abovebg}$+$0.62 & \cellcolor{abovebg}{\scriptsize [$+$0.26, $+$1.01]} & \cellcolor{abovebg}$+$0.65 & \cellcolor{abovebg}{\scriptsize [$+$0.28, $+$1.03]} & $+$0.60 & 0.659 \\
 & InfoVQA & 0.429 & \cellcolor{belowbg}$-$0.98 & \cellcolor{belowbg}{\scriptsize [$-$1.78, $-$0.20]} & $+$0.57 & {\scriptsize [$-$0.18, $+$1.30]} & $+$0.57 & $-$0.18 & {\scriptsize [$-$0.91, $+$0.54]} & $+$0.46 & {\scriptsize [$-$0.24, $+$1.15]} & $+$0.57 & 0.511 \\
\groupline
InternVL3.5-8B & TextVQA & 0.341 & \cellcolor{abovebg}$+$0.83 & \cellcolor{abovebg}{\scriptsize [$+$0.46, $+$1.22]} & \cellcolor{abovebg}$+$0.83 & \cellcolor{abovebg}{\scriptsize [$+$0.45, $+$1.22]} & \cellcolor{abovebg}$+$0.84 & \cellcolor{abovebg}$+$0.66 & \cellcolor{abovebg}{\scriptsize [$+$0.31, $+$1.02]} & \cellcolor{abovebg}$+$0.65 & \cellcolor{abovebg}{\scriptsize [$+$0.30, $+$1.01]} & $+$0.81 & 0.644 \\
 & DocVQA & 0.728 & \cellcolor{belowbg}$-$0.76 & \cellcolor{belowbg}{\scriptsize [$-$1.16, $-$0.34]} & \cellcolor{abovebg}$+$0.45 & \cellcolor{abovebg}{\scriptsize [$+$0.07, $+$0.84]} & \cellcolor{abovebg}$+$0.48 & \cellcolor{belowbg}$-$0.84 & \cellcolor{belowbg}{\scriptsize [$-$1.30, $-$0.39]} & $-$0.03 & {\scriptsize [$-$0.47, $+$0.41]} & $+$0.49 & 0.564 \\
\bottomrule
\end{tabular*}

\end{table*}

\paragraph{Oracle target boxes and patch cross-attention add little fixability signal.}
Even with ground-truth target boxes, target scale provides weak fixability ranking (\cref{fig:signals}a). On TextVQA, a logistic score from OCR box height reaches 0.55--0.61 AUROC on located errors with no cascade gain. On V*Bench, the negative log area of the smallest target reaches 0.37--0.56 for \(b_1\) fixes and 0.34--0.40 for \(b_{\max}\) fixes, matching or trailing \(u_{b_0}\). A cross-attention head attending from SigLIP2-SO400M question features over native-image patches alongside \(u_{b_0}\) (\cref{tab:learned}) reaches 0.632 wrong-answer fixability AUROC at 20,000 TextVQA training items (+0.024 over \(u_{b_0}\)). At matched counts it adds at most +0.34 margin points, with 95\% intervals spanning zero across all training sizes.

\paragraph{External feature routers fail once encoder compute is charged.}
Across the 18 capped free-form pairs and in-scope InternVL3.5-8B AI2D (\cref{tab:heldout,tab:proxyfull}), our CARES-style router \cite{cares2026} predicts \(b_1\) fixes from frozen SigLIP2-SO400M image-question features before running the VLM, trading an upfront encoder pass for skipping \(b_0\) on escalated queries. Scaling its 1,024 patch tokens by router and VLM parameter counts \(N_{\text{proxy}}\) and \(N_{\text{target}}\) charges \(1{,}024 \times N_{\text{proxy}} / N_{\text{target}}\) (129 to 291) equivalent visual tokens across backbones, and that encoder tax outweighs its weak fix ranking. The router falls below the hull on 18 of 19 pairs and trails the cascade on all 19. Unimodal, MLP, and 20K-label variants fare no better, and routing by native pixel count alone (\cref{tab:proxyfull}, last column) fails on all three TextVQA pairs. Across three lighter nonzero cost models down to vision-tower-only accounting (45 to 145 tokens), the router never beats the hull on any pair and beats the cascade only on InternVL3.5-8B InfographicVQA under vision-tower-only cost. Ignoring encoder cost lifts it above the hull at calibrated thresholds on just 2 of 19 pairs. Routing without an external encoder from Qwen3.5-9B's own final prefill token state (\cref{sec:app_signals}) sits level with the cascade on TextVQA ($-$0.47 calibrated, $-$0.44 matched count) and ChartQAPro. Relatedly, the 0.81 compression-failure AUC reported by Han et al.\ \cite{foveated2026} is an all-answer metric where, by our decomposition, error detection dominates.

\subsection{Factorized hidden-state probes}
\label{sec:app_probes}

\paragraph{Why hidden-state probes must pair with \(u_{b_0}\).}
Mid-layer answer-token states carry genuine wrong-answer fixability signal on TextVQA, reaching 0.687 AUROC with a layer-16 linear probe and 0.698 with a rank-16 LoRA head versus 0.609 for \(u_{b_0}\) (\cref{tab:learned}). Routing directly on a wrong-answer probe adds no gain over the cascade, however, because right answers receive mid-range scores and get escalated unnecessarily ($-$0.02 margin points over the cascade for raw LoRA). \Cref{tab:deployable} therefore combines uncertainty and hidden states via the factorized product \(\hat{P}(\text{wrong} \mid u_{b_0}) \cdot \hat{P}(\text{fixed} \mid \text{wrong}, u_{b_0}, \text{probe})\), fitted across 20,000 TextVQA training items.

\paragraph{Factorized decoding probes stay under one point and drift across tasks.}
Both linear probes average answer-token states at the layer selected by five-fold cross-validation on TextVQA training errors (layer 16 of 32 on Qwen3.5-9B and layer 18 of 36 on InternVL3.5-8B). Qwen3.5-9B's grid spans logistic inverse regularization \(C \in [10^{-3}, 1]\) plus an MLP, while InternVL3.5-8B's extends down to \(10^{-5}\) with a mass-mean probe and selects \(C = 10^{-4}\). Extending Qwen3.5-9B's grid post hoc likewise selects \(C = 10^{-4}\) and lifts teacher-forced TextVQA fixability AUROC from 0.687 to 0.705, though our tables and routing runs retain the original probe. Reading those states during live greedy decoding reproduces recorded answers with zero argmax mismatches. At matched counts (\cref{tab:deployable}), factorized probes add +0.46 to +0.60 points on three TextVQA and DocVQA pairs and stay below +1 point on all seven. Under calibrated thresholds, escalation-rate drift costs over 1 point on Qwen3.5-9B InfographicVQA ($-$1.16) and InternVL3.5-8B DocVQA ($-$1.06). Under full repair (\cref{sec:app_fixdefs}), linear probes beat \(u_{b_0}\) on all four TextVQA and DocVQA pairs. Under $\ge$0.5 ANLS gains, post hoc stratification explains an unstratified drop on InternVL3.5-8B DocVQA ($-$0.094): $\ge$0.5 jumps occur only on zero-credit errors, whereas the probe scores partial-credit errors higher. Within zero-credit errors, the probe leads \(u_{b_0}\) by +0.102, and by +0.067 on partial-credit \(g > 0\) fixes.

\subsection{Net-gain regression and threshold transfer}
\label{sec:app_netgain}

\paragraph{Net-gain regression lifts TextVQA and DocVQA before threshold drift.}
To separate two-stage estimation in \cref{tab:deployable} from limits of the hidden states themselves, we fit a single ridge regression directly to signed gain \(g(x) = s_{b_1}(x) - s_{b_0}(x)\) across all 20,000 TextVQA training items (\cref{tab:netgain}). At matched counts and equal visual tokens, net-gain ridge beats the cascade on all four TextVQA and DocVQA pairs, clearing our +1-point bar on in-domain Qwen3.5-9B TextVQA (point estimates +1.12 matched count, +1.13 equal tokens). It stays below +1 point on DocVQA and sits level on ChartQA, ChartQAPro, and InfographicVQA. Under frozen TextVQA thresholds, however, escalation-rate drift erases both DocVQA improvements, leaving significant gains over the cascade only on the two in-domain TextVQA pairs (+1.09 and +0.83, or +0.80 on InternVL3.5-8B when refitted without the calibration images). With training restricted to TextVQA, net-gain ridge transfers only modestly to DocVQA before rate drift, and whether multi-benchmark training stabilizes frozen thresholds across domains remains open.

\paragraph{Single-stage all-query fitting matters more than a continuous target.}
Across all seven pairs (\cref{tab:netgain}), net-gain ridge stays significantly positive at both calibrated and count-matched operating points on two pairs and clears +1 point on one. Fitting the identical single-stage ridge estimator to binary positive gain \(\mathbb{I}[g(x) > 0]\) (\emph{binary-target ridge} in \cref{tab:netgain}) stays positive at both operating points on both TextVQA runs and Qwen3.5-9B DocVQA, reaching +1.02 at matched count (+1.06 calibrated) on Qwen3.5-9B TextVQA. Because net-gain ridge beats \cref{tab:deployable}'s factorized policy on three pairs yet beats binary-target ridge on only one, its TextVQA improvement comes from single-stage all-query estimation rather than the continuous target.

\paragraph{Cost weighting and exact token matching add no further cascade gains.}
Regressing gain per extra token tracks net-gain ridge closely (\cref{tab:netgain}). Escalating when \(\hat{g}(x) - \lambda_{\text{cal}} c_{b_1}(x) > 0\), where \(c_{b_1}(x)\) is query \(x\)'s \(b_1\) token cost and \(\lambda_{\text{cal}} = (s_{b_1} - s_{b_0}) / (c_{b_1} - c_{b_0})\) is the calibration-set gain per added token, beats the cascade only on the two in-domain TextVQA pairs. Matching exact visual tokens instead of escalation counts shifts margins by at most 0.05 points across the factorized probe policy, net-gain ridge, and gain-per-token ridge on the seven pairs. In a post hoc all-query check, net-gain ridge trails \(u_{b_0}\) in error AUROC on five of seven pairs while matching the layer-16 probe in wrong-answer fixability AUROC (0.686 vs.\ 0.687 on Qwen3.5-9B TextVQA).

\subsection{Q-Zoom gate and verbalized self-reports}
\label{sec:app_selfreport}

\begin{table*}[t]
  \caption{Comparison of Q-Zoom's released hidden-state gate against answer uncertainty \(u\) when routing between Q-Zoom's own coarse and zoomed passes on TextVQA val and DocVQA val. Evaluations run at matched escalation counts (Q-Zoom's designed rate and fixed rate 0.15) with gate and region-proposal compute left uncharged across both benchmarks.}
  \label{tab:qzoom}
  \centering\footnotesize
  \begin{tabular}{@{}l>{\columncolor{white}[2pt][3pt]}r@{\extracolsep{0pt}\hspace{3pt}}>{\columncolor{white}[0pt][2pt]}l@{\hspace{2\tabcolsep}}>{\columncolor{white}[2pt][3pt]}r@{\extracolsep{0pt}\hspace{3pt}}>{\columncolor{white}[0pt][0pt]}l@{}}
\toprule
Quantity & \multicolumn{2}{c}{TextVQA val} & \multicolumn{2}{c}{DocVQA val} \\
\cmidrule(lr){2-3} \cmidrule(lr){4-5}
\midrule
coarse / zoom accuracy & 81.16 / 83.53 &  & 91.83 / 94.25 &  \\
coarse / zoom visual tokens & 556 / 848 &  & 557 / 986 &  \\
designed escalation rate & 0.297 &  & 0.408 &  \\
fixability AUROC, gate & 0.592 & {\scriptsize [0.556, 0.627]} & 0.706 & {\scriptsize [0.664, 0.744]} \\
fixability AUROC, uncertainty ($u$) & 0.599 & {\scriptsize [0.563, 0.634]} & 0.578 & {\scriptsize [0.536, 0.619]} \\
gate $-$ $u$ & $-$0.006 & {\scriptsize [$-$0.052, $+$0.039]} & \cellcolor{abovebg}$+$0.128 & \cellcolor{abovebg}{\scriptsize [$+$0.077, $+$0.178]} \\
error AUROC, gate / $u$ & 0.753 / 0.814 &  & 0.745 / 0.807 &  \\
gate $-$ hull, designed rate & \cellcolor{abovebg}$+$1.43 & \cellcolor{abovebg}{\scriptsize [$+$0.99, $+$1.86]} & \cellcolor{abovebg}$+$1.22 & \cellcolor{abovebg}{\scriptsize [$+$0.90, $+$1.55]} \\
$u$ $-$ hull, designed rate & \cellcolor{abovebg}$+$1.57 & \cellcolor{abovebg}{\scriptsize [$+$1.14, $+$2.01]} & \cellcolor{abovebg}$+$1.02 & \cellcolor{abovebg}{\scriptsize [$+$0.71, $+$1.33]} \\
gate $-$ $u$, designed rate & $-$0.15 & {\scriptsize [$-$0.60, $+$0.31]} & $+$0.20 & {\scriptsize [$-$0.11, $+$0.51]} \\
gate $-$ $u$, rate 0.15 & $-$0.33 & {\scriptsize [$-$0.79, $+$0.12]} & \cellcolor{abovebg}$+$0.47 & \cellcolor{abovebg}{\scriptsize [$+$0.12, $+$0.82]} \\
\bottomrule
\end{tabular}

\end{table*}

\begin{table*}[t]
  \caption{Verbalized self-reports on Qwen3.5-9B across TextVQA val and DocVQA val, elicited in a second user turn after the recorded \(b_0\) answer (thinking disabled). For each prompt, \emph{Modal reply (mass)} lists the most frequent first token (case-sensitive), its query count, and in parentheses the median probability mass on valid option tokens. Remaining columns report error AUROC, wrong-answer fixability AUROC and its difference over \(u_{b_0}\), and matched-count margin differences over the cascade alone or combined with \(u_{b_0}\).}
  \label{tab:selfreport_multi}
  \centering\scriptsize
  \setlength{\tabcolsep}{2.2pt}
  \begin{tabular*}{\textwidth}{@{\extracolsep{\fill}}lllc>{\columncolor{white}[2pt][3pt]}r@{\extracolsep{0pt}\hspace{3pt}}>{\columncolor{white}[0pt][2pt]}l@{\extracolsep{\fill}\hspace{\tabcolsep}}>{\columncolor{white}[2pt][3pt]}r@{\extracolsep{0pt}\hspace{3pt}}>{\columncolor{white}[0pt][2pt]}l@{\extracolsep{\fill}\hspace{\tabcolsep}}>{\columncolor{white}[2pt][3pt]}r@{\extracolsep{0pt}\hspace{3pt}}>{\columncolor{white}[0pt][2pt]}l@{\extracolsep{\fill}\hspace{\tabcolsep}}>{\columncolor{white}[2pt][3pt]}r@{\extracolsep{0pt}\hspace{3pt}}>{\columncolor{white}[0pt][0pt]}l@{}}
\toprule
 &  &  &  & \multicolumn{2}{c}{Fixability AUROC} & \multicolumn{2}{c}{Prompt $-$ $u_{b_0}$} & \multicolumn{4}{c}{Margin $-$ cascade, same count} \\
\cmidrule(lr){5-6} \cmidrule(lr){7-8} \cmidrule(lr){9-12}
Benchmark & Signal & Modal reply (mass) & \begin{tabular}{@{}c@{}}error \\ AUROC\end{tabular} & \multicolumn{2}{c}{among wrong} & \multicolumn{2}{c}{AUROC} & \multicolumn{2}{c}{standalone} & \multicolumn{2}{c}{with $u_{b_0}$} \\
\midrule
TextVQA & $u_{b_0}$ & -- & 0.819 & 0.609 & {\scriptsize [0.579, 0.638]} & -- &  & -- &  & -- &  \\
 & P0 (change?) & \texttt{no} 4,896 (0.999) & 0.670 & 0.539 & {\scriptsize [0.506, 0.570]} & \cellcolor{belowbg}$-$0.070 & \cellcolor{belowbg}{\scriptsize [$-$0.107, $-$0.032]} & \cellcolor{belowbg}$-$1.22 & \cellcolor{belowbg}{\scriptsize [$-$1.77, $-$0.65]} & $+$0.01 & {\scriptsize [$-$0.04, $+$0.07]} \\
 & P1 (blurry?) & \texttt{no} 4,723 (0.999) & 0.661 & 0.513 & {\scriptsize [0.481, 0.544]} & \cellcolor{belowbg}$-$0.096 & \cellcolor{belowbg}{\scriptsize [$-$0.136, $-$0.057]} & \cellcolor{belowbg}$-$1.32 & \cellcolor{belowbg}{\scriptsize [$-$1.87, $-$0.76]} & \cellcolor{abovebg}$+$0.19 & \cellcolor{abovebg}{\scriptsize [$+$0.04, $+$0.36]} \\
 & P2 (A/B action) & \texttt{A} 4,988 (0.986) & 0.681 & 0.486 & {\scriptsize [0.455, 0.517]} & \cellcolor{belowbg}$-$0.123 & \cellcolor{belowbg}{\scriptsize [$-$0.164, $-$0.082]} & \cellcolor{belowbg}$-$1.44 & \cellcolor{belowbg}{\scriptsize [$-$2.00, $-$0.90]} & $+$0.06 & {\scriptsize [$-$0.05, $+$0.18]} \\
 & P3 (1--5 rating) & \texttt{1} 4,475 (0.999) & 0.570 & 0.550 & {\scriptsize [0.518, 0.583]} & \cellcolor{belowbg}$-$0.058 & \cellcolor{belowbg}{\scriptsize [$-$0.096, $-$0.020]} & \cellcolor{belowbg}$-$1.46 & \cellcolor{belowbg}{\scriptsize [$-$1.99, $-$0.92]} & $+$0.17 & {\scriptsize [$-$0.00, $+$0.35]} \\
\groupline
DocVQA & $u_{b_0}$ & -- & 0.828 & 0.573 & {\scriptsize [0.538, 0.606]} & -- &  & -- &  & -- &  \\
 & P0 (change?) & \texttt{No} 3,791 (0.997) & 0.575 & 0.478 & {\scriptsize [0.442, 0.515]} & \cellcolor{belowbg}$-$0.095 & \cellcolor{belowbg}{\scriptsize [$-$0.135, $-$0.052]} & \cellcolor{belowbg}$-$1.86 & \cellcolor{belowbg}{\scriptsize [$-$2.45, $-$1.28]} & $-$0.04 & {\scriptsize [$-$0.10, $-$0.00]} \\
 & P1 (blurry?) & \texttt{No} 4,552 (0.998) & 0.598 & 0.553 & {\scriptsize [0.515, 0.591]} & $-$0.020 & {\scriptsize [$-$0.061, $+$0.021]} & \cellcolor{belowbg}$-$1.53 & \cellcolor{belowbg}{\scriptsize [$-$2.10, $-$0.95]} & $+$0.07 & {\scriptsize [$-$0.02, $+$0.17]} \\
 & P2 (A/B action) & \texttt{A} 5,330 (0.941) & 0.623 & 0.494 & {\scriptsize [0.455, 0.532]} & \cellcolor{belowbg}$-$0.079 & \cellcolor{belowbg}{\scriptsize [$-$0.119, $-$0.037]} & \cellcolor{belowbg}$-$1.35 & \cellcolor{belowbg}{\scriptsize [$-$1.99, $-$0.74]} & $-$0.06 & {\scriptsize [$-$0.16, $+$0.03]} \\
 & P3 (1--5 rating) & \texttt{1} 5,293 (0.990) & 0.559 & 0.488 & {\scriptsize [0.453, 0.523]} & \cellcolor{belowbg}$-$0.084 & \cellcolor{belowbg}{\scriptsize [$-$0.126, $-$0.041]} & \cellcolor{belowbg}$-$2.30 & \cellcolor{belowbg}{\scriptsize [$-$2.99, $-$1.63]} & $+$0.09 & {\scriptsize [$-$0.10, $+$0.28]} \\
\bottomrule
\end{tabular*}

\end{table*}

\paragraph{Q-Zoom's learned gate matches uncertainty routing on its own passes.}
Evaluating Q-Zoom's \cite{qzoom2026} released Qwen2.5-VL-7B checkpoint reproduces 83.27 end-to-end TextVQA accuracy versus 83.5 reported. Even with gate and region-proposal compute left uncharged (\cref{tab:qzoom}), its gate stays within 1 point of \(u\) on Q-Zoom's own coarse and zoomed passes at its designed rate and under exact equal visual tokens. Sweeping ten equal-token budgets from 5\% to 50\% of the coarse-to-zoom gap keeps differences within $-$0.50 to +0.47 points. It lifts fixability AUROC over \(u\) only on DocVQA (+0.128), which belongs to Q-Zoom's training mix alongside TextVQA, ChartQA, and InfographicVQA \cite{qzoom2026}. No validation pages appear in its training annotations, and validation documents sharing other pages with training match unshared documents in AUROC lead. Because coarse accuracy already reaches 81.16 and 91.83 here, whether regional-zoom gates gain more on unsaturated suites such as V*Bench or HR-Bench remains open.

\paragraph{Second-turn verbalized self-reports trail uncertainty across four prompts.}
Prompting Qwen3.5-9B after its \(b_0\) answer fails to elicit useful fixability signal regardless of wording (\cref{tab:selfreport,tab:selfreport_multi}). We test four verbatim second-turn prompts:\par\smallskip
{\small
\noindent\hangindent=1.7em\textbf{P0}\enspace ``Would a higher-resolution version of this image change your answer? Answer yes or no.''\par
\noindent\hangindent=1.7em\textbf{P1}\enspace ``Is the relevant text or detail in this image too blurry or small to read reliably without zooming in? Answer yes or no.''\par
\noindent\hangindent=1.7em\textbf{P2}\enspace ``Choose which action is needed to answer accurately: (A) keep the current image, or (B) request a higher-resolution image. Answer A or B.''\par
\noindent\hangindent=1.7em\textbf{P3}\enspace ``Rate from 1 to 5 how much a higher-resolution image would help verify or improve your answer (1 = not at all, 5 = essential). Answer with a single digit.''\par}\smallskip\noindent
Prompt P0 returns ``no'' or ``No'' on all 10,349 TextVQA and DocVQA queries. Across all four prompts, valid option tokens hold 0.941--0.999 median probability mass, yet continuous scores trail \(u_{b_0}\) in fixability AUROC on seven of eight prompt-task cells (level only for P1 on DocVQA) and in error AUROC on all eight. Standalone routing loses 1.22 to 2.30 points to the cascade at matched counts, and combining with \(u_{b_0}\) shifts margins by at most +0.19 points.

\section{Comparisons with VisionThink}
\label{sec:app_official}
\label{sec:visionthink}

VisionThink-Efficient \cite{visionthink2025} fine-tunes its base model, Qwen2.5-VL-7B-Instruct, with RL to inspect a 25\%-pixel image and optionally request the 100\%-pixel image (\cref{sec:rl}). Across the four subsections below (\cref{tab:headtohead,tab:decisions,tab:sameweights,tab:requests,tab:vt_equaltokens,tab:secondlook,tab:basetool}), format-tolerant scoring removes most of VisionThink's apparent base-hull deficit, while its recorded pixel requests add at most +0.16 official (+0.30 tolerant) margin points over \(u_{b_0}\) on the frozen base model. On VisionThink's own weights, request-selection gains clear +1 point only on InfographicVQA. Without RL fine-tuning, off-the-shelf Qwen2.5-VL-7B and Qwen3.5-9B repeat 70\% to 98\% of escalated \(b_0\) answers, and Qwen2.5-VL-7B breaks tool syntax on 14.1\% and 70.2\% of queries.

\subsection{Base-hull scores and request replay}
\label{sec:app_vt_base}

\begin{table}[!t]
  \caption{VisionThink versus our confidence cascade against the Qwen2.5-VL-7B-Instruct base hull under official and format-tolerant scoring (\emph{tolerant} rows credit whole-word reference matches in longer replies and strip thousands separators).}
  \label{tab:headtohead}
  \centering\scriptsize
  \setlength{\tabcolsep}{2pt}
  \begin{tabular}{@{}lc>{\columncolor{white}[2pt][3pt]}r@{\extracolsep{0pt}\hspace{3pt}}>{\columncolor{white}[0pt][2pt]}l@{\hspace{2\tabcolsep}}>{\columncolor{white}[2pt][3pt]}r@{\extracolsep{0pt}\hspace{3pt}}>{\columncolor{white}[0pt][0pt]}l@{}}
\toprule
 & \multicolumn{3}{c}{VisionThink} & \multicolumn{2}{c}{Cascade} \\
\cmidrule(lr){2-4} \cmidrule(lr){5-6}
Benchmark & acc. & \multicolumn{2}{c}{margin} & \multicolumn{2}{c}{margin} \\
\midrule
TextVQA val & 63.31 & \cellcolor{belowbg}$-$18.57 & \cellcolor{belowbg}{\scriptsize [$-$19.86, $-$17.26]} & \cellcolor{abovebg}$+$1.68 & \cellcolor{abovebg}{\scriptsize [$+$1.21, $+$2.14]} \\
\textcolor{muted}{\hspace{0.8em}\textit{tolerant}} & 81.92 & \cellcolor{belowbg}$-$2.07 & \cellcolor{belowbg}{\scriptsize [$-$2.96, $-$1.16]} & \cellcolor{abovebg}$+$1.56 & \cellcolor{abovebg}{\scriptsize [$+$1.09, $+$2.01]} \\
\groupline
ChartQA & 72.86 & \cellcolor{belowbg}$-$10.62 & \cellcolor{belowbg}{\scriptsize [$-$12.58, $-$8.65]} & \cellcolor{abovebg}$+$1.26 & \cellcolor{abovebg}{\scriptsize [$+$0.36, $+$2.14]} \\
\textcolor{muted}{\hspace{0.8em}\textit{tolerant}} & 82.50 & \cellcolor{belowbg}$-$2.86 & \cellcolor{belowbg}{\scriptsize [$-$4.16, $-$1.56]} & \cellcolor{abovebg}$+$1.69 & \cellcolor{abovebg}{\scriptsize [$+$0.86, $+$2.53]} \\
\groupline
ChartQAPro & 42.86 & \cellcolor{abovebg}$+$3.07 & \cellcolor{abovebg}{\scriptsize [$+$0.76, $+$5.39]} & $-$0.46 & {\scriptsize [$-$1.26, $+$0.36]} \\
\textcolor{muted}{\hspace{0.8em}\textit{tolerant}} & 43.40 & \cellcolor{abovebg}$+$2.89 & \cellcolor{abovebg}{\scriptsize [$+$0.58, $+$5.19]} & $-$0.55 & {\scriptsize [$-$1.37, $+$0.29]} \\
\groupline
DocVQA val & 76.08 & \cellcolor{belowbg}$-$18.17 & \cellcolor{belowbg}{\scriptsize [$-$19.64, $-$16.77]} & \cellcolor{abovebg}$+$0.24 & \cellcolor{abovebg}{\scriptsize [$+$0.03, $+$0.46]} \\
\textcolor{muted}{\hspace{0.8em}\textit{tolerant}} & 92.89 & \cellcolor{belowbg}$-$2.19 & \cellcolor{belowbg}{\scriptsize [$-$2.85, $-$1.54]} & $+$0.13 & {\scriptsize [$-$0.09, $+$0.34]} \\
\groupline
InfographicVQA val & 73.60 & \cellcolor{belowbg}$-$4.44 & \cellcolor{belowbg}{\scriptsize [$-$6.02, $-$2.86]} & \cellcolor{abovebg}$+$1.76 & \cellcolor{abovebg}{\scriptsize [$+$1.13, $+$2.41]} \\
\textcolor{muted}{\hspace{0.8em}\textit{tolerant}} & 77.37 & $-$1.44 & {\scriptsize [$-$3.07, $+$0.17]} & \cellcolor{abovebg}$+$1.78 & \cellcolor{abovebg}{\scriptsize [$+$1.13, $+$2.44]} \\
\bottomrule
\end{tabular}

\end{table}

\begin{table*}[t]
  \caption{Request-replay transfer onto Qwen2.5-VL-7B-Instruct's 25\% and 100\% passes at VisionThink's request rate (\emph{tolerant} rows use format-tolerant scoring), reporting VisionThink requests minus base \(u\) in accuracy and hull margin alongside 100\%-fix precision and recall.}
  \label{tab:decisions}
  \centering\scriptsize
  \begin{tabular}{@{}lc>{\columncolor{white}[2pt][3pt]}r@{\extracolsep{0pt}\hspace{3pt}}>{\columncolor{white}[0pt][2pt]}l@{\hspace{2\tabcolsep}}>{\columncolor{white}[2pt][3pt]}r@{\extracolsep{0pt}\hspace{3pt}}>{\columncolor{white}[0pt][2pt]}l@{\hspace{2\tabcolsep}}cccc@{}}
\toprule
 &  & \multicolumn{4}{c}{Request $-$ $u$} & \multicolumn{2}{c}{Precision} & \multicolumn{2}{c}{Recall} \\
\cmidrule(lr){3-6} \cmidrule(lr){7-8} \cmidrule(lr){9-10}
Benchmark & Rate & \multicolumn{2}{c}{score} & \multicolumn{2}{c}{margin} & request & $u$ & request & $u$ \\
\midrule
TextVQA val & 0.285 & $-$0.40 & {\scriptsize [$-$1.06, $+$0.25]} & $-$0.40 & {\scriptsize [$-$1.07, $+$0.24]} & 0.307 & 0.336 & 0.607 & 0.664 \\
\textcolor{muted}{\hspace{0.8em}\textit{tolerant}} &  & $+$0.12 & {\scriptsize [$-$0.53, $+$0.73]} & $+$0.11 & {\scriptsize [$-$0.53, $+$0.73]} & 0.316 & 0.324 & 0.638 & 0.655 \\
\groupline
ChartQA & 0.797 & \cellcolor{belowbg}$-$1.56 & \cellcolor{belowbg}{\scriptsize [$-$2.24, $-$0.94]} & \cellcolor{belowbg}$-$1.56 & \cellcolor{belowbg}{\scriptsize [$-$2.24, $-$0.94]} & 0.209 & 0.230 & 0.901 & 0.992 \\
\textcolor{muted}{\hspace{0.8em}\textit{tolerant}} &  & \cellcolor{belowbg}$-$0.89 & \cellcolor{belowbg}{\scriptsize [$-$1.37, $-$0.42]} & \cellcolor{belowbg}$-$0.89 & \cellcolor{belowbg}{\scriptsize [$-$1.37, $-$0.42]} & 0.180 & 0.193 & 0.926 & 0.990 \\
\groupline
ChartQAPro & 0.958 & $-$0.05 & {\scriptsize [$-$0.36, $+$0.26]} & $-$0.05 & {\scriptsize [$-$0.36, $+$0.26]} & 0.103 & 0.105 & 0.975 & 0.995 \\
\textcolor{muted}{\hspace{0.8em}\textit{tolerant}} &  & $-$0.10 & {\scriptsize [$-$0.41, $+$0.21]} & $-$0.10 & {\scriptsize [$-$0.41, $+$0.21]} & 0.102 & 0.105 & 0.970 & 0.995 \\
\groupline
DocVQA val & 0.066 & $+$0.16 & {\scriptsize [$-$0.13, $+$0.45]} & $+$0.16 & {\scriptsize [$-$0.13, $+$0.46]} & 0.170 & 0.227 & 0.267 & 0.356 \\
\textcolor{muted}{\hspace{0.8em}\textit{tolerant}} &  & \cellcolor{abovebg}$+$0.30 & \cellcolor{abovebg}{\scriptsize [$+$0.02, $+$0.59]} & \cellcolor{abovebg}$+$0.30 & \cellcolor{abovebg}{\scriptsize [$+$0.03, $+$0.60]} & 0.162 & 0.179 & 0.303 & 0.335 \\
\groupline
InfographicVQA val & 0.462 & $-$0.80 & {\scriptsize [$-$1.66, $+$0.00]} & $-$0.26 & {\scriptsize [$-$1.20, $+$0.65]} & 0.277 & 0.317 & 0.708 & 0.810 \\
\textcolor{muted}{\hspace{0.8em}\textit{tolerant}} &  & \cellcolor{belowbg}$-$0.86 & \cellcolor{belowbg}{\scriptsize [$-$1.70, $-$0.05]} & $-$0.32 & {\scriptsize [$-$1.24, $+$0.58]} & 0.274 & 0.312 & 0.715 & 0.814 \\
\bottomrule
\end{tabular}

\end{table*}

\begin{table*}[t]
  \caption{VisionThink's own checkpoint under official and format-tolerant (\emph{tolerant}) metrics, where the fixed low-resolution run returns a tool-error message on pixel requests. Columns report request rate and realized cascade rate at the calibration-set quantile of each benchmark's request rate, cascade minus VisionThink score at that calibration threshold and at exact rate, low-resolution no-answer share, and margin over VisionThink's own hull (between its fixed low- and high-resolution runs).}
  \label{tab:sameweights}
  \centering\scriptsize
  \setlength{\tabcolsep}{4pt}
  \begin{tabular}{@{}lcc>{\columncolor{white}[2pt][3pt]}r@{\extracolsep{0pt}\hspace{3pt}}>{\columncolor{white}[0pt][2pt]}l@{\hspace{2\tabcolsep}}>{\columncolor{white}[2pt][3pt]}r@{\extracolsep{0pt}\hspace{3pt}}>{\columncolor{white}[0pt][2pt]}l@{\hspace{2\tabcolsep}}c>{\columncolor{white}[2pt][3pt]}r@{\extracolsep{0pt}\hspace{3pt}}>{\columncolor{white}[0pt][0pt]}l@{}}
\toprule
 & \multicolumn{2}{c}{Rate} & \multicolumn{4}{c}{Cascade $-$ VisionThink} &  &  \\
\cmidrule(lr){2-3} \cmidrule(lr){4-7}
Benchmark & request & realized & \multicolumn{2}{c}{calibration threshold} & \multicolumn{2}{c}{exact rate} & \begin{tabular}{@{}c@{}}no answer \\ (\%)\end{tabular} & \multicolumn{2}{c}{VisionThink $-$ own hull} \\
\midrule
TextVQA val & 0.285 & 0.300 & \cellcolor{belowbg}$-$3.85 & \cellcolor{belowbg}{\scriptsize [$-$4.69, $-$3.03]} & \cellcolor{belowbg}$-$3.91 & \cellcolor{belowbg}{\scriptsize [$-$4.74, $-$3.10]} & 9.3 & \cellcolor{abovebg}$+$8.64 & \cellcolor{abovebg}{\scriptsize [$+$7.88, $+$9.42]} \\
\textcolor{muted}{\hspace{0.8em}\textit{tolerant}} &  &  & \cellcolor{belowbg}$-$1.33 & \cellcolor{belowbg}{\scriptsize [$-$2.00, $-$0.65]} & \cellcolor{belowbg}$-$1.41 & \cellcolor{belowbg}{\scriptsize [$-$2.08, $-$0.73]} &  & \cellcolor{abovebg}$+$6.31 & \cellcolor{abovebg}{\scriptsize [$+$5.63, $+$6.99]} \\
\groupline
ChartQA & 0.797 & 0.560 & \cellcolor{belowbg}$-$2.34 & \cellcolor{belowbg}{\scriptsize [$-$3.68, $-$0.98]} & $-$1.15 & {\scriptsize [$-$2.41, $+$0.20]} & 14.6 & \cellcolor{abovebg}$+$5.94 & \cellcolor{abovebg}{\scriptsize [$+$4.74, $+$7.11]} \\
\textcolor{muted}{\hspace{0.8em}\textit{tolerant}} &  &  & \cellcolor{belowbg}$-$2.40 & \cellcolor{belowbg}{\scriptsize [$-$3.64, $-$1.14]} & $-$1.04 & {\scriptsize [$-$2.23, $+$0.16]} &  & \cellcolor{abovebg}$+$6.77 & \cellcolor{abovebg}{\scriptsize [$+$5.65, $+$7.89]} \\
\groupline
ChartQAPro & 0.958 & 0.952 & $+$1.15 & {\scriptsize [$-$0.51, $+$2.78]} & $+$1.10 & {\scriptsize [$-$0.55, $+$2.74]} & 69.0 & \cellcolor{abovebg}$+$11.62 & \cellcolor{abovebg}{\scriptsize [$+$10.16, $+$13.14]} \\
\textcolor{muted}{\hspace{0.8em}\textit{tolerant}} &  &  & $+$1.14 & {\scriptsize [$-$0.51, $+$2.79]} & $+$1.09 & {\scriptsize [$-$0.58, $+$2.74]} &  & \cellcolor{abovebg}$+$11.72 & \cellcolor{abovebg}{\scriptsize [$+$10.25, $+$13.22]} \\
\groupline
DocVQA val & 0.066 & 0.007 & \cellcolor{belowbg}$-$1.35 & \cellcolor{belowbg}{\scriptsize [$-$1.72, $-$0.96]} & $+$0.36 & {\scriptsize [$-$0.09, $+$0.82]} & 1.2 & \cellcolor{abovebg}$+$1.21 & \cellcolor{abovebg}{\scriptsize [$+$0.80, $+$1.63]} \\
\textcolor{muted}{\hspace{0.8em}\textit{tolerant}} &  &  & \cellcolor{belowbg}$-$1.04 & \cellcolor{belowbg}{\scriptsize [$-$1.36, $-$0.73]} & $-$0.32 & {\scriptsize [$-$0.65, $+$0.00]} &  & \cellcolor{abovebg}$+$1.30 & \cellcolor{abovebg}{\scriptsize [$+$0.96, $+$1.65]} \\
\groupline
InfographicVQA val & 0.462 & 0.334 & \cellcolor{belowbg}$-$2.85 & \cellcolor{belowbg}{\scriptsize [$-$4.12, $-$1.53]} & \cellcolor{belowbg}$-$1.37 & \cellcolor{belowbg}{\scriptsize [$-$2.67, $-$0.08]} & 7.7 & \cellcolor{abovebg}$+$6.40 & \cellcolor{abovebg}{\scriptsize [$+$5.19, $+$7.60]} \\
\textcolor{muted}{\hspace{0.8em}\textit{tolerant}} &  &  & \cellcolor{belowbg}$-$3.22 & \cellcolor{belowbg}{\scriptsize [$-$4.60, $-$1.90]} & \cellcolor{belowbg}$-$1.50 & \cellcolor{belowbg}{\scriptsize [$-$2.76, $-$0.26]} &  & \cellcolor{abovebg}$+$6.38 & \cellcolor{abovebg}{\scriptsize [$+$5.13, $+$7.69]} \\
\bottomrule
\end{tabular}

\end{table*}

\paragraph{Answer formatting accounts for large official-metric deficits.}
Trained with an LLM judge \cite{visionthink2025}, VisionThink frequently replies in full sentences or writes thousands separators that exact-match scorers penalize, putting it far below its Qwen2.5-VL-7B base hull on four benchmarks under official metrics (\cref{tab:headtohead}). Format-tolerant whole-word containment scoring (\emph{tolerant} rows) shrinks its largest base-hull deficit to 2.86 points, narrows the cascade's margin lead from 11.9--20.2 to 2.3--4.6 points across TextVQA, ChartQA, and DocVQA, and keeps VisionThink above the base hull on ChartQAPro.

\paragraph{Recorded requests stay within +0.30 points of \(u_{b_0}\) on the base model.}
Replaying VisionThink's recorded requests (\emph{VT requests} in \cref{fig:signals}b) against \(u_{b_0}\) onto Qwen2.5-VL-7B's own 25\%- and 100\%-pixel passes at matched request rates (\cref{tab:decisions}, a cross-model test favoring \(u_{b_0}\)) yields at most +0.16 official and +0.30 format-tolerant margin points across all five benchmarks. VisionThink's requests never beat \(u_{b_0}\) in 100\%-fix precision or recall and reach at most +0.15 official and +0.30 tolerant under exact equal visual tokens (\cref{tab:vt_equaltokens}), staying well below our +1-point bar on frozen base passes.

\subsection{Two-pass gains on VisionThink's checkpoint}
\label{sec:app_vt_own}

\begin{table*}[t]
  \caption{Matched-count request-routing decomposition on VisionThink's checkpoint under official and format-tolerant (\emph{tolerant}) metrics. Columns report request count, two-image re-answering gain (\emph{second look}, defined as two-pass score minus routing requests between fixed-resolution runs), requests minus \(u\) in score and hull margin on fixed-resolution runs, visual tokens per query, fix precision and recall on VisionThink's runs, and error AUROC of \(u\) on answered queries (VisionThink vs.\ base model).}
  \label{tab:requests}
  \centering\scriptsize
  \setlength{\tabcolsep}{4pt}
  \begin{tabular*}{\textwidth}{@{\extracolsep{\fill}}lc>{\columncolor{white}[2pt][3pt]}r@{\extracolsep{0pt}\hspace{3pt}}>{\columncolor{white}[0pt][2pt]}l@{\extracolsep{\fill}\hspace{\tabcolsep}}>{\columncolor{white}[2pt][3pt]}r@{\extracolsep{0pt}\hspace{3pt}}>{\columncolor{white}[0pt][2pt]}l@{\extracolsep{\fill}\hspace{\tabcolsep}}>{\columncolor{white}[2pt][3pt]}r@{\extracolsep{0pt}\hspace{3pt}}>{\columncolor{white}[0pt][2pt]}l@{\extracolsep{\fill}\hspace{\tabcolsep}}cccc@{}}
\toprule
 &  &  &  & \multicolumn{4}{c}{Request $-$ $u$} &  & \multicolumn{2}{c}{Precision / recall} &  \\
\cmidrule(lr){5-8} \cmidrule(lr){10-11}
Benchmark & requests & \multicolumn{2}{c}{second look} & \multicolumn{2}{c}{score} & \multicolumn{2}{c}{margin} & \begin{tabular}{@{}c@{}}tokens, request \\ / $u$\end{tabular} & request & $u$ & \begin{tabular}{@{}c@{}}error AUROC, \\ VisionThink / base\end{tabular} \\
\midrule
TextVQA val & 1,426 & \cellcolor{abovebg}$+$3.40 & \cellcolor{abovebg}{\scriptsize [$+$2.75, $+$4.07]} & $+$0.51 & {\scriptsize [$-$0.19, $+$1.25]} & $+$0.10 & {\scriptsize [$-$0.59, $+$0.84]} & 634 / 587 & 0.37 / 0.67 & 0.34 / 0.61 & 0.728 / 0.773 \\
\textcolor{muted}{\hspace{0.8em}\textit{tolerant}} &  & $+$0.21 & {\scriptsize [$-$0.26, $+$0.67]} & \cellcolor{abovebg}$+$1.20 & \cellcolor{abovebg}{\scriptsize [$+$0.58, $+$1.85]} & $+$0.57 & {\scriptsize [$-$0.05, $+$1.20]} & 634 / 587 & 0.43 / 0.72 & 0.38 / 0.64 & 0.616 / 0.754 \\
\groupline
ChartQA & 1,530 & $-$0.21 & {\scriptsize [$-$1.31, $+$0.87]} & \cellcolor{abovebg}$+$1.35 & \cellcolor{abovebg}{\scriptsize [$+$0.46, $+$2.23]} & $+$0.20 & {\scriptsize [$-$0.69, $+$1.06]} & 943 / 879 & 0.24 / 0.95 & 0.22 / 0.87 & 0.595 / 0.816 \\
\textcolor{muted}{\hspace{0.8em}\textit{tolerant}} &  & $-$0.62 & {\scriptsize [$-$1.63, $+$0.36]} & \cellcolor{abovebg}$+$1.67 & \cellcolor{abovebg}{\scriptsize [$+$0.78, $+$2.55]} & $+$0.27 & {\scriptsize [$-$0.60, $+$1.14]} & 943 / 879 & 0.27 / 0.96 & 0.25 / 0.87 & 0.565 / 0.808 \\
\groupline
ChartQAPro & 1,866 & $-$1.41 & {\scriptsize [$-$3.01, $+$0.22]} & $+$0.31 & {\scriptsize [$-$0.10, $+$0.73]} & $+$0.31 & {\scriptsize [$-$0.10, $+$0.73]} & 4,214 / 4,169 & 0.36 / 1.00 & 0.36 / 0.99 & 0.519 / 0.796 \\
\textcolor{muted}{\hspace{0.8em}\textit{tolerant}} &  & $-$1.40 & {\scriptsize [$-$3.04, $+$0.25]} & $+$0.31 & {\scriptsize [$-$0.10, $+$0.73]} & $+$0.31 & {\scriptsize [$-$0.10, $+$0.73]} & 4,214 / 4,169 & 0.36 / 1.00 & 0.36 / 0.99 & 0.507 / 0.782 \\
\groupline
DocVQA val & 352 & $+$0.21 & {\scriptsize [$-$0.06, $+$0.49]} & \cellcolor{belowbg}$-$0.57 & \cellcolor{belowbg}{\scriptsize [$-$1.00, $-$0.14]} & \cellcolor{belowbg}$-$0.71 & \cellcolor{belowbg}{\scriptsize [$-$1.15, $-$0.29]} & 1,674 / 1,594 & 0.33 / 0.19 & 0.42 / 0.24 & 0.774 / 0.769 \\
\textcolor{muted}{\hspace{0.8em}\textit{tolerant}} &  & $+$0.14 & {\scriptsize [$-$0.09, $+$0.39]} & $+$0.18 & {\scriptsize [$-$0.14, $+$0.51]} & $+$0.13 & {\scriptsize [$-$0.18, $+$0.46]} & 1,674 / 1,594 & 0.28 / 0.38 & 0.25 / 0.34 & 0.649 / 0.743 \\
\groupline
InfographicVQA val & 1,293 & $-$0.89 & {\scriptsize [$-$1.81, $+$0.06]} & \cellcolor{abovebg}$+$2.26 & \cellcolor{abovebg}{\scriptsize [$+$1.01, $+$3.50]} & \cellcolor{abovebg}$+$3.40 & \cellcolor{abovebg}{\scriptsize [$+$2.09, $+$4.71]} & 3,461 / 3,754 & 0.37 / 0.77 & 0.31 / 0.64 & 0.626 / 0.831 \\
\textcolor{muted}{\hspace{0.8em}\textit{tolerant}} &  & \cellcolor{belowbg}$-$1.20 & \cellcolor{belowbg}{\scriptsize [$-$2.08, $-$0.29]} & \cellcolor{abovebg}$+$2.71 & \cellcolor{abovebg}{\scriptsize [$+$1.45, $+$3.94]} & \cellcolor{abovebg}$+$3.88 & \cellcolor{abovebg}{\scriptsize [$+$2.56, $+$5.19]} & 3,461 / 3,754 & 0.37 / 0.79 & 0.29 / 0.62 & 0.569 / 0.832 \\
\bottomrule
\end{tabular*}

\end{table*}

\begin{table*}[t]
  \caption{VisionThink request-replay comparisons at exact equal visual tokens (\emph{tolerant} rows use format-tolerant scoring), where \(u\) escalates along its ranking with a fractional final query to match the mean visual tokens of VisionThink's requests. Columns report per-query tokens at matched count, requests minus \(u\) at equal tokens and its shift \(\Delta\) relative to matched count on VisionThink's tool-prompt runs, and equal-token differences without the zoom tool (\emph{no-tool prompt}) and on base-model passes.}
  \label{tab:vt_equaltokens}
  \centering\scriptsize
  \setlength{\tabcolsep}{3pt}
  \begin{tabular*}{\textwidth}{@{\extracolsep{\fill}}lc>{\columncolor{white}[2pt][3pt]}r@{\extracolsep{0pt}\hspace{3pt}}>{\columncolor{white}[0pt][2pt]}l@{\extracolsep{\fill}\hspace{\tabcolsep}}>{\columncolor{white}[2pt][3pt]}r@{\extracolsep{0pt}\hspace{3pt}}>{\columncolor{white}[0pt][2pt]}l@{\extracolsep{\fill}\hspace{\tabcolsep}}>{\columncolor{white}[2pt][3pt]}r@{\extracolsep{0pt}\hspace{3pt}}>{\columncolor{white}[0pt][2pt]}l@{\extracolsep{\fill}\hspace{\tabcolsep}}>{\columncolor{white}[2pt][3pt]}r@{\extracolsep{0pt}\hspace{3pt}}>{\columncolor{white}[0pt][0pt]}l@{}}
\toprule
 &  & \multicolumn{4}{c}{Own weights (tool prompt)} & \multicolumn{4}{c}{Controls at same tokens} \\
\cmidrule(lr){3-6} \cmidrule(lr){7-10}
Benchmark & \begin{tabular}{@{}c@{}}tokens, req.\ / $u$ \\ (same count)\end{tabular} & \multicolumn{2}{c}{same tokens} & \multicolumn{2}{c}{$-$ same count ($\Delta$)} & \multicolumn{2}{c}{no-tool prompt} & \multicolumn{2}{c}{base-model passes} \\
\midrule
TextVQA val & 634 / 587 & $+$0.42 & {\scriptsize [$-$0.32, $+$1.15]} & \cellcolor{abovebg}$+$0.32 & \cellcolor{abovebg}{\scriptsize [$+$0.04, $+$0.58]} & \cellcolor{belowbg}$-$0.51 & \cellcolor{belowbg}{\scriptsize [$-$1.00, $-$0.02]} & $-$0.40 & {\scriptsize [$-$1.06, $+$0.25]} \\
\textcolor{muted}{\hspace{0.8em}\textit{tolerant}} &  & \cellcolor{abovebg}$+$0.95 & \cellcolor{abovebg}{\scriptsize [$+$0.34, $+$1.57]} & \cellcolor{abovebg}$+$0.38 & \cellcolor{abovebg}{\scriptsize [$+$0.21, $+$0.55]} & $-$0.39 & {\scriptsize [$-$0.83, $+$0.04]} & $+$0.12 & {\scriptsize [$-$0.53, $+$0.73]} \\
\groupline
ChartQA & 943 / 879 & $+$0.52 & {\scriptsize [$-$0.21, $+$1.27]} & $+$0.33 & {\scriptsize [$-$0.14, $+$0.77]} & \cellcolor{belowbg}$-$1.61 & \cellcolor{belowbg}{\scriptsize [$-$2.41, $-$0.83]} & \cellcolor{belowbg}$-$1.51 & \cellcolor{belowbg}{\scriptsize [$-$2.20, $-$0.89]} \\
\textcolor{muted}{\hspace{0.8em}\textit{tolerant}} &  & $+$0.68 & {\scriptsize [$-$0.05, $+$1.41]} & $+$0.41 & {\scriptsize [$-$0.09, $+$0.86]} & \cellcolor{belowbg}$-$1.51 & \cellcolor{belowbg}{\scriptsize [$-$2.26, $-$0.79]} & \cellcolor{belowbg}$-$0.83 & \cellcolor{belowbg}{\scriptsize [$-$1.32, $-$0.37]} \\
\groupline
ChartQAPro & 4,214 / 4,169 & $+$0.21 & {\scriptsize [$-$0.21, $+$0.61]} & $-$0.10 & {\scriptsize [$-$0.26, $+$0.00]} & $-$0.41 & {\scriptsize [$-$0.87, $+$0.05]} & $-$0.05 & {\scriptsize [$-$0.36, $+$0.26]} \\
\textcolor{muted}{\hspace{0.8em}\textit{tolerant}} &  & $+$0.21 & {\scriptsize [$-$0.21, $+$0.61]} & $-$0.10 & {\scriptsize [$-$0.26, $+$0.00]} & $-$0.46 & {\scriptsize [$-$0.93, $+$0.00]} & $-$0.10 & {\scriptsize [$-$0.41, $+$0.21]} \\
\groupline
DocVQA val & 1,674 / 1,594 & \cellcolor{belowbg}$-$0.84 & \cellcolor{belowbg}{\scriptsize [$-$1.30, $-$0.39]} & $-$0.13 & {\scriptsize [$-$0.30, $+$0.02]} & \cellcolor{belowbg}$-$0.80 & \cellcolor{belowbg}{\scriptsize [$-$1.16, $-$0.45]} & $+$0.15 & {\scriptsize [$-$0.13, $+$0.45]} \\
\textcolor{muted}{\hspace{0.8em}\textit{tolerant}} &  & $+$0.17 & {\scriptsize [$-$0.14, $+$0.48]} & $+$0.03 & {\scriptsize [$-$0.05, $+$0.13]} & \cellcolor{belowbg}$-$0.46 & \cellcolor{belowbg}{\scriptsize [$-$0.74, $-$0.20]} & \cellcolor{abovebg}$+$0.30 & \cellcolor{abovebg}{\scriptsize [$+$0.02, $+$0.59]} \\
\groupline
InfographicVQA val & 3,461 / 3,754 & \cellcolor{abovebg}$+$2.90 & \cellcolor{abovebg}{\scriptsize [$+$1.64, $+$4.15]} & \cellcolor{belowbg}$-$0.50 & \cellcolor{belowbg}{\scriptsize [$-$0.83, $-$0.16]} & $-$0.18 & {\scriptsize [$-$0.93, $+$0.60]} & $-$0.62 & {\scriptsize [$-$1.48, $+$0.20]} \\
\textcolor{muted}{\hspace{0.8em}\textit{tolerant}} &  & \cellcolor{abovebg}$+$3.42 & \cellcolor{abovebg}{\scriptsize [$+$2.11, $+$4.71]} & \cellcolor{belowbg}$-$0.46 & \cellcolor{belowbg}{\scriptsize [$-$0.81, $-$0.08]} & $-$0.14 & {\scriptsize [$-$0.96, $+$0.67]} & $-$0.64 & {\scriptsize [$-$1.51, $+$0.19]} \\
\bottomrule
\end{tabular*}

\end{table*}

\paragraph{Two-pass gains split between two-image re-answering and image selection.}
On VisionThink's own checkpoint, fixed low-resolution runs return a tool-error turn on pixel requests, leaving 1.2\% to 69\% of queries unanswered so own-hull margins partly reflect abstention (\cref{tab:sameweights}), while fixed high-resolution runs resend the full image and double visual tokens. For VisionThink's cascade, \(u\) sums token NLLs within the final response's \texttt{<answer>} span, falling back to the full final response when that tag is absent or encloses no complete token. Across four benchmarks, VisionThink's two-pass protocol beats that calibrated cascade on the same weights by 1.35 to 3.85 official points and sits level on ChartQAPro. Matching exact escalation counts closes the DocVQA gap while preserving leads on TextVQA and InfographicVQA. Decomposing those matched-count differences post hoc (\cref{tab:requests}) attributes 3.40 of the 3.91-point official TextVQA lead to two-image re-answering, while image selection drives the ChartQA and InfographicVQA differences.

\subsection{Equal-token replay and tool-disabled controls}
\label{sec:app_vt_tokens}

\begin{table*}[t]
  \caption{Two-image re-answering on off-the-shelf Qwen2.5-VL-7B and Qwen3.5-9B at calibrated \(\tau\), reporting escalation rate, score differences against the single-image \(b_1\) cascade, escalated counts beating or trailing \(b_1\), and \(b_0\)-answer repetition rates (all and escalated).}
  \label{tab:secondlook}
  \centering\scriptsize
  \begin{tabular}{@{}llc>{\columncolor{white}[2pt][3pt]}r@{\extracolsep{0pt}\hspace{3pt}}>{\columncolor{white}[0pt][2pt]}l@{\hspace{2\tabcolsep}}cc@{}}
\toprule
 &  &  & \multicolumn{2}{c}{Two-image $-$ cascade} & \begin{tabular}{@{}c@{}}escalated \\ better / worse\end{tabular} & \begin{tabular}{@{}c@{}}repeats first \\ answer\end{tabular} \\
\cmidrule(lr){4-5}
Model & Benchmark & rate & \multicolumn{2}{c}{points} & than $b_1$ & all / escalated \\
\midrule
Qwen2.5-VL-7B & TextVQA & 0.174 & \cellcolor{belowbg}$-$3.30 & \cellcolor{belowbg}{\scriptsize [$-$3.91, $-$2.69]} & 67 / 251 & 0.99 / 0.98 \\
 & ChartQA & 0.183 & \cellcolor{belowbg}$-$4.11 & \cellcolor{belowbg}{\scriptsize [$-$5.21, $-$3.02]} & 16 / 95 & 0.93 / 0.87 \\
 & ChartQAPro & 0.356 & $-$0.34 & {\scriptsize [$-$1.24, $+$0.52]} & 48 / 57 & 0.84 / 0.70 \\
 & DocVQA & 0.055 & \cellcolor{belowbg}$-$0.27 & \cellcolor{belowbg}{\scriptsize [$-$0.51, $-$0.05]} & 28 / 68 & 1.00 / 0.98 \\
 & InfoVQA & 0.143 & \cellcolor{belowbg}$-$2.65 & \cellcolor{belowbg}{\scriptsize [$-$3.39, $-$1.97]} & 29 / 135 & 0.99 / 0.96 \\
\groupline
Qwen3.5-9B & TextVQA & 0.151 & \cellcolor{belowbg}$-$1.78 & \cellcolor{belowbg}{\scriptsize [$-$2.28, $-$1.30]} & 78 / 173 & 0.95 / 0.88 \\
 & DocVQA & 0.176 & \cellcolor{belowbg}$-$1.96 & \cellcolor{belowbg}{\scriptsize [$-$2.45, $-$1.52]} & 80 / 346 & 0.92 / 0.75 \\
\bottomrule
\end{tabular}

\end{table*}

\begin{table*}[t]
  \caption{Off-the-shelf Qwen2.5-VL-7B-Instruct prompted with VisionThink's tool protocol under official metrics. Columns report accuracy, visual tokens, request rate, format-failure rate, VisionThink minus base-model accuracy, and 100\%-fix precision and recall on base passes for base tool requests, VisionThink's requests (own rate), and base \(u\) (at the base request rate).}
  \label{tab:basetool}
  \centering\scriptsize
  \setlength{\tabcolsep}{4pt}
  \begin{tabular}{@{}lcrcc>{\columncolor{white}[2pt][3pt]}r@{\extracolsep{0pt}\hspace{3pt}}>{\columncolor{white}[0pt][2pt]}l@{\hspace{2\tabcolsep}}ccc@{}}
\toprule
 & \multicolumn{4}{c}{Base model under the tool protocol} & \multicolumn{2}{c}{} & \multicolumn{3}{c}{Decision on base answers, prec.\ / rec.} \\
\cmidrule(lr){2-5} \cmidrule(lr){8-10}
Benchmark & acc. & tokens & request rate & \begin{tabular}{@{}c@{}}format \\ failures (\%)\end{tabular} & \multicolumn{2}{c}{VisionThink $-$ base} & base request & VisionThink & base $u$ \\
\midrule
TextVQA val & 42.61 & 623 & 0.434 & 14.1 & \cellcolor{abovebg}$+$20.70 & \cellcolor{abovebg}{\scriptsize [$+$19.13, $+$22.35]} & 0.164 / 0.494 & 0.307 / 0.607 & 0.265 / 0.798 \\
DocVQA val & 18.33 & 1,982 & 0.210 & 70.2 & \cellcolor{abovebg}$+$57.76 & \cellcolor{abovebg}{\scriptsize [$+$55.80, $+$59.71]} & 0.056 / 0.280 & 0.170 / 0.267 & 0.125 / 0.622 \\
\bottomrule
\end{tabular}

\end{table*}

\paragraph{InfographicVQA request gains survive equal-token matching.}
Routed between VisionThink's fixed low- and high-resolution runs at matched counts (\cref{tab:requests}), VisionThink's requests clear our +1-point bar on InfographicVQA alone (+3.40 official and +3.88 format-tolerant). Because VisionThink's requested InfographicVQA images average fewer visual tokens than those escalated by \(u\), matching exact visual tokens (\cref{tab:vt_equaltokens}) trims this lead by \(\Delta = -\)0.50 official and $-$0.46 tolerant. Even so, its requests still clear +1 point at +2.90 official and +3.42 tolerant while staying under +1 point elsewhere, though VisionThink's released training data \cite{visionthink2025} do not specify source benchmarks and may overlap our evaluation splits. On ChartQA, a +1.35 score lead shrinks to +0.20 matched-count and +0.52 equal-token margin because the request policy spends 7.3\% more tokens per query.

\paragraph{Answered-only and tool-disabled prompt controls.}
VisionThink's InfographicVQA lead holds on answered queries alone and against whole-first-response uncertainty, though requested queries undergo an error turn on the low-resolution run and VisionThink's answered-query error AUROC drops to 0.626 versus 0.831 on the base model. Replaying the same requests onto VisionThink runs with the zoom tool removed from the prompt (\cref{tab:vt_equaltokens}) puts \(u\) ahead under official metrics on four tasks at matched counts (three at equal tokens) and level on InfographicVQA. That control modifies the prompt, however, and 49\% to 80\% of requested queries remain unanswered on that tool-free low-resolution run.

\subsection{Off-the-shelf prompting and parity}
\label{sec:app_vtprotocol}

\paragraph{Off-the-shelf VLMs repeat \(b_0\) answers and break tool syntax.}
Giving off-the-shelf Qwen2.5-VL-7B and Qwen3.5-9B both \(b_0\) and \(b_1\) images alongside their \(b_0\) answer in a second turn leads them to repeat their \(b_0\) answer on 70\% to 98\% of escalated queries (\cref{tab:secondlook}). The two-image cascade consequently trails the single-image cascade on six of seven pairs, and without caching it falls below the hull on four Qwen2.5-VL-7B tasks and both Qwen3.5-9B pairs. Prompting off-the-shelf Qwen2.5-VL-7B-Instruct with VisionThink's tool template likewise violates protocol on up to 70.2\% of queries and produces imprecise requests (\cref{tab:basetool}).

\paragraph{ChartQAPro requests co-occur with longer text reasoning.}
On ChartQAPro, VisionThink requests full resolution on 96\% of queries while generating 169 output tokens per query versus 50 to 130 elsewhere, confounding selective text reasoning \cite{switchreasoner2026} and tool-scaffolded reasoning \cite{toolsnotpixels2026} with image access. Our Transformers run decodes in batches of up to 8, stops degenerate 64-token loops of at most two distinct tokens on fixed-resolution runs, and caps generation at 1,024 tokens versus 8,192 in vLLM. That cap truncates at most one two-pass answer per benchmark and matches 8,192-token outputs across 200 TextVQA items. Meanwhile, our base Qwen2.5-VL-7B DocVQA runs match VisionThink's reported 25\% and 100\% scores within 0.3 ANLS points.

\section{Reproducibility}
\label{sec:app_repro}

Evaluation code and per-question numeric outputs reproducing all 34 tables and \cref{fig:hull,fig:split,fig:errorrate,fig:why,fig:signals,fig:decomposition} will be released publicly. Experiments ran in bfloat16 under Python 3.12, PyTorch 2.10, and Hugging Face Transformers 5.16.1 on a single 48 GiB NVIDIA RTX 6000 Ada GPU (roughly 190 GPU-hours in total). Qwen3.8-27B-FP8 ran in its released dynamic-FP8 configuration, and Q-Zoom ran in its official PyTorch 2.4.0 and Transformers 4.51.3 environment. Visual-token counts follow each model's image processor: Qwen3.5 and Qwen3.8-27B-FP8 merge \(2 \times 2\) blocks of \(16 \times 16\) patches (1,024 pixels per token, minimum 65,536 pixels), Qwen2.5-VL-7B-Instruct merges \(2 \times 2\) blocks of \(14 \times 14\) patches (784 pixels per token), and InternVL3.5-8B encodes 256 tokens per \(448 \times 448\) tile plus a 256-token thumbnail on multi-tile inputs. Confidence intervals use 5,000 cluster-bootstrap draws with a fixed random seed.

\fi

\end{document}